\pdfoutput=1
\def\ARXIV{}
\author{%
	Mario Michael Krell \qquad Ellen Ma \qquad Sebastian Zuba \qquad Marcus Yearwood \\
	DoorDash \\
	\texttt{ai\_research\_papers@doordash.com}
}

\documentclass{article}

\usepackage{iclr2027_conference,times}
\ifdefined\ARXIV\iclrfinalcopy\fi

\usepackage[utf8]{inputenc}
\usepackage[T1]{fontenc}
\usepackage{amsmath}
\usepackage{array}
\usepackage{booktabs}
\usepackage{fvextra}
\usepackage{longtable}
\usepackage{microtype}
\usepackage{graphicx}
\usepackage{xcolor}
\usepackage{hyperref}

\newcommand{\psTaskCount}{2{,}156}
\newcommand{\psAnswerableCount}{1{,}931}
\newcommand{\psUnanswerableCount}{225}
\newcommand{\psAbsRaw}{93.8}
\newcommand{\psAbsSql}{88.0}
\newcommand{\psAbsMemRetr}{98.2}
\newcommand{\psComplexN}{611}
\newcommand{\psTemporalN}{293}
\newcommand{\psAggregateN}{391}
\newcommand{\psSliceCount}{48}
\newcommand{\psTemporalRange}{22--55}
\newcommand{\psAggregateRange}{40--73}
\newcommand{\psReaderModel}{Claude Sonnet~4.5}
\newcommand{\psRevSelected}{253}
\newcommand{\psRevN}{247}
\newcommand{\psRevExcluded}{6}
\newcommand{\psRevAnsRaw}{71.7}
\newcommand{\psRevAnsSql}{79.8}

\newcommand{\csAbsRangePrivate}{52.8--88.9}
\newcommand{\csComplexN}{616}
\newcommand{\csTemporalN}{229}
\newcommand{\csAggregateN}{293}
\newcommand{\csSliceCount}{49}
\newcommand{\csCtxRawK}{46.6k}
\newcommand{\csCtxAOrdersK}{138.2k}
\newcommand{\csCtxStandaloneMaxK}{3.4k}
\newcommand{\csLatencyStandaloneMax}{3.8}
\newcommand{\csLatencyOrdersMin}{8.6}
\newcommand{\csTemporalStandaloneRange}{0.09--0.11}
\newcommand{\csAggregateStandaloneRange}{0.23--0.28}
\newcommand{\csSimpleRawAns}{0.83}
\newcommand{\csComplexRawAns}{0.63}
\newcommand{\csLocPooledN}{200}
\newcommand{\csLocPooledBest}{0.79}
\newcommand{\csLocPooledStandaloneRange}{0.03--0.04}

\newcommand{\dhFamilyCount}{three}
\newcommand{\dhSampledSlots}{4{,}000}
\newcommand{\dhRunCount}{six}
\newcommand{\dhFamilyList}{Claude Opus~5, GPT-5.6, and Gemini~3.5~Flash}
\newcommand{\dhLowEffortFamilies}{Gemini~3.5~Flash}
\newcommand{\dhDefaultEffortFamilies}{Claude Opus~5 and GPT-5.6}
\newcommand{\dhSupportedValues}{125}
\newcommand{\dhExportApsSubsample}{40}
\newcommand{\dhExportVendiSubsample}{40}
\newcommand{\dhExportResamples}{25}
\newcommand{\dhPrivateExportVendiFree}{7.6}
\newcommand{\dhPrivateExportVendiMin}{12.4}
\newcommand{\dhPrivateExportVendiMax}{15.5}
\newcommand{\dhAnchorExportVendiFree}{7.6}
\newcommand{\dhAnchorExportVendiMin}{12.2}
\newcommand{\dhAnchorExportVendiMax}{14.8}
\newcommand{\dhYieldMin}{38.9\%}
\newcommand{\dhYieldMax}{66.8\%}
\newcommand{\dhYieldMinAll}{38.9\%}
\newcommand{\dhYieldMaxAll}{66.8\%}
\newcommand{\dhMatchMin}{98.8\%}
\newcommand{\dhMatchMax}{99.6\%}
\newcommand{\dhMatchMinAll}{98.8\%}
\newcommand{\dhPairMin}{72.0\%}
\newcommand{\dhPairMax}{83.8\%}
\newcommand{\dhPairSampleable}{2{,}264}
\newcommand{\dhPrivatePairSampleable}{2{,}342}
\newcommand{\dhValidationWorstFamily}{Gemini~3.5~Flash}
\newcommand{\dhValidationWorstUnobserved}{99}
\newcommand{\dhValidationWorstWrongField}{84}
\newcommand{\dhAnswerValidationWorstFamily}{Claude Opus~5}
\newcommand{\dhAnswerValidationWorstUnsupported}{31}
\newcommand{\dhRepetitiveFamily}{GPT-5.6}
\newcommand{\dhRepetitiveDuplicates}{58}
\newcommand{\dhRepetitivePatternCap}{81}
\newcommand{\dhTopDraftNoEvidenceCount}{1{,}451}
\newcommand{\dhTopDraftNoEvidencePct}{37.5\%}
\newcommand{\dhOtherDraftNoEvidenceMin}{12.5\%}
\newcommand{\dhOtherDraftNoEvidenceMax}{13.4\%}
\newcommand{\dhOtherFamilyCount}{two}
\newcommand{\dhTopDraftNoEvidenceExportedPct}{16.2\%}
\newcommand{\dhTopExportNoEvidenceFamily}{Gemini~3.5~Flash}
\newcommand{\dhTopExportNoEvidencePct}{22.2\%}
\newcommand{\dhTopExportAbstentionsKeptPct}{90\%}
\newcommand{\dhTopExportGroundedKeptPct}{39\%}
\newcommand{\dhNumericAuditLossMin}{237}
\newcommand{\dhNumericAuditLossMinFamily}{Gemini~3.5~Flash}
\newcommand{\dhNumericAuditLossMax}{335}
\newcommand{\dhNumericAuditLossMaxFamily}{Claude Opus~5}
\newcommand{\dhJudgeKinFamilies}{Claude Opus~5 and GPT-5.6}
\newcommand{\dhJudgeOtherFamilies}{Gemini~3.5~Flash}
\newcommand{\dhJudgeKinCount}{two}
\newcommand{\dhJudgeOtherCount}{one}
\newcommand{\dhMaxDisagreementFamily}{Gemini~3.5~Flash}
\newcommand{\dhMaxDisagreementSharePct}{50\%}
\newcommand{\dhJudgeHarderKinFamily}{Claude Opus~5}
\newcommand{\dhJudgeEasierKinFamily}{GPT-5.6}
\newcommand{\dhJudgeOwnFamilyPts}{$+0.1$}
\newcommand{\dhJudgeOwnFamilyLo}{$-0.9$}
\newcommand{\dhJudgeOwnFamilyHi}{$+1.2$}
\newcommand{\dhFreeApsMin}{0.482}
\newcommand{\dhFreeApsMinFamily}{Gemini~3.5~Flash}
\newcommand{\dhFreeApsMax}{0.578}
\newcommand{\dhFreeApsMaxFamily}{GPT-5.6}
\newcommand{\dhFreeApsSpread}{0.096}
\newcommand{\dhConstrainedSpreadMax}{0.033}
\newcommand{\dhLowestApsFamily}{Gemini~3.5~Flash}
\newcommand{\dhMaxFreeApsIngf}{327}
\newcommand{\dhOtherIngfList}{629 and 691}
\newcommand{\dhOtherIngfFamilies}{Claude Opus~5 and Gemini~3.5~Flash}
\newcommand{\dhExampleSlotSpec}{memory demand \texttt{connect}, predicate \texttt{is\_go\_to\_choice}, target \texttt{restaurant}, and ordering condition \texttt{cuisine}, with the memory function left free}
\newcommand{\dhExampleAgreeingFamilies}{Claude Opus~5 and GPT-5.6}
\newcommand{\dhExampleDivergingFamily}{Gemini~3.5~Flash}
\newcommand{\dhDeepestFamily}{Gemini~3.5~Flash}
\newcommand{\dhYesNoFamilies}{Gemini~3.5~Flash}
\newcommand{\dhLongAnswerFamilies}{Claude Opus~5}
\newcommand{\dhShortAnswerFamilies}{GPT-5.6 and Gemini~3.5~Flash}

\title{Diversity Is Measured, Not Assumed: \\ Generating Memory Evaluations \\ from Real Order Histories}
\ifdefined\ARXIV\else\author{}\fi

\begin{document}

\maketitle
\ifdefined\ARXIV\lhead{Preprint}\fi

\begin{abstract}
	Personalization is crucial to the agentic commerce experience, and is in turn dependent on consumer memory.
	Most benchmarks for memory in this space evaluate an agent downstream of memory, confounding memory quality with agent behavior and harness.
	We present PantryBenchGen, a pipeline that generates consumer memory benchmarks at scale from order histories, and we run it on the public Delivery Hero Recommendation Dataset (DHRD).
	Each question is drafted by an LLM constrained by up to five semantic axes (memory type, lookup type, verb, noun, situation).
	LLM judges then evaluate the question-answer pair against evidence in the consumer's order history.
	Questions deemed unsupported then become abstention questions to test for hallucination.
	A deterministic parser check with Stanza, an open-source NLP tool, confirms that each question matches the intent of its fixed semantic axes.
	Our pipeline makes question diversity measurable as variety (Vendi count over embeddings), coverage (over category pairs within semantic axes), and complexity (lookup type, and number and selection of constrained semantic axes).
	We find that without constraints from semantic axes, we observe diversity collapse in question-drafting which replicates in both a private cohort and DHRD.
	On the Stockholm cohort, a Vendi count over sentence embeddings finds \dhAnchorExportVendiFree{} distinct questions per \dhExportVendiSubsample{} exported free draws, against \dhAnchorExportVendiMin{} to \dhAnchorExportVendiMax{} for constrained questions.
	Our variety and coverage findings replicate across \dhFamilyCount{} LLM families (\dhFamilyList) and all three cities in DHRD.
	We release PantryBenchGen for teams to generate benchmarks from their own data, with the DHRD run and its Mem0 and Letta artifacts as a reference.
\end{abstract}

\section{Introduction}
\label{sec:intro}

A successful commerce agent adapts to user preferences.
Evaluating personalization is difficult because latent user preferences cannot be observed.
We cannot see whether a user was satisfied with their last order, developed a distaste for certain foods, or changed their dietary goals.
However, we do observe their ordering history.
Most memory benchmarks focus on chat history (\S\ref{sec:related}).
Further, most memory-for-personalization benchmarks test behavior downstream of memory, such as recommendations, reviews, or held-out interactions \citep{salemi2024lamp,zhang2026memorycd}.
Such tests mix the ability of the backend LLM and its harness with memory quality.
Instead, we ask what a fixed reader can answer from the stored content to isolate memory quality from agent behavior.

We present PantryBenchGen, a pipeline that generates memory evaluation tasks at scale, where tasks are grounded in user order history (\S\ref{sec:framework}).
For each task, the pipeline samples up to five semantic axes: memory type, lookup type, verb, noun, and situation.
It then prompts an LLM to draft a question under these constraints.
LLM judges verify the resulting question-answer pair against the order history.
If a pair is unsupported by the order history, the question becomes an abstention question that tests for hallucination (Appendix~\ref{app:answerability}).

Because the axes are fixed for each question before drafting, we can measure the diversity of the resulting corpus (\S\ref{sec:results}).
We operationalize diversity as three properties.
Variety is the Vendi count over sentence embeddings \citep{friedman2023vendi}.
Coverage is the share of realized category pairs within the semantic axes.
Complexity is the number and type of constrained axes and the values they take.
We find that unconstrained drafting, with zero fixed semantic axes, collapses and shows much lower diversity.
On the Stockholm cohort, a Vendi count over sentence embeddings finds \dhAnchorExportVendiFree{} distinct questions per \dhExportVendiSubsample{} exported free draws, against \dhAnchorExportVendiMin{} to \dhAnchorExportVendiMax{} for constrained questions.
This finding replicates across a private cohort and the public DHRD, \dhFamilyCount{} LLM authoring families, and three cities (\S\ref{sec:results}).

We ran PantryBenchGen on DHRD and release the run as a reference (\S\ref{sec:experiments-setup}).
DHRD contains 4.4 million food-delivery orders across Stockholm, Singapore, and Taipei, spanning thousands of vendors and over a million customers \citep{assylbekov2023dhrd}.
We also release the pipeline, per-run statistics, prompts, and evaluation artifacts from Mem0 \citep{chhikara2025mem0} and Letta, formerly MemGPT \citep{packer2023memgpt} (\S\ref{sec:publicsystems}).
Because the right questions depend on the data and on the memory a product needs, we expect other teams to regenerate questions from their own histories and taxonomy.

\textbf{Contributions.}
(1)~PantryBenchGen, a pipeline that generates memory evaluation tasks at scale, where tasks are grounded in order history and constrained by semantic axes (\S\ref{sec:framework}).
(2)~Diversity operationalized as three properties: variety, coverage, and complexity.
We observe diversity collapse when question drafting is unconstrained by semantic axes (\S\ref{sec:results}).
(3)~A reference run of PantryBenchGen on DHRD, released with the pipeline code, run statistics, prompts, and artifacts from evaluating Mem0 and Letta (\S\ref{sec:experiments-setup}, \S\ref{sec:publicsystems}).

\section{Related work}
\label{sec:related}

\textbf{Commerce benchmarks.}
PACEShop \citep{lyu2026paceshop} evaluates controlled shopping responses with injected defects rather than questions derived from observed account histories.
UQABench \citep{liu2025uqabench} asks personalized questions over real Taobao logs, but it scores user-embedding compression, and its questions are not evidence-bound or verified.
Shopping Companion \citep{yu2026shoppingcompanion} tests cross-session preference memory over 1.2M real products, but through task success rather than questions about the memory.
APeB \citep{yang2026apeb} builds personalized product-search tasks from real action logs, but it scores task outcomes.
MemSim \citep{zhang2025memsim} constructs reliable, diverse questions for memory evaluation, but from simulated users.
To our knowledge, no existing work combines real order histories with specified, evidence-bound, verified questions for memory-system evaluation with scored abstention.

\textbf{Existing memory benchmarks.}
Some benchmarks evaluate downstream personalization on real user histories (LaMP, \citealp{salemi2024lamp}, and MemoryCD, \citealp{zhang2026memorycd}) and others ask questions based on synthetic conversations \citep{maharana2024locomo,wu2025longmemeval,zhao2025prefeval,jiang2025personamem,jiang2025personamemv2,jiayang2026amemgym}.
We address four open gaps: separating memory assessment from agent assessment, deriving a large unanswerable class from real histories, covering commerce histories, and measuring question diversity.
AMemGym comes closest on the first gap, because it scores each assistant against an upper bound that receives the true user states \citep{jiayang2026amemgym}.
Its assistants still answer from their own memory, while a fixed reader answers our questions from the exported content.
Scored abstention follows the negative-rejection class of RGB \citep{chen2024rgb}, the missing-answer class of CRAG \citep{yang2024crag}, and AbstentionBench \citep{kirichenko2025abstentionbench}.
LongMemEval \citep{wu2025longmemeval} and LoCoMo \citep{maharana2024locomo} score abstention separately, but on 30 rewritten false-premise questions and on authored adversarial questions, and two follow-up studies drop the latter for lacking gold answers \citep{chhikara2025mem0,zheng2025goaldirected}.
Appendix~\ref{app:related} surveys the landscape in detail (Table~\ref{tab:landscape}).

\textbf{Specify a question before drafting it.}
DataMorgana \citep{filice2025datamorgana} generates retrieval-augmented generation (RAG) questions from declared category distributions over corpus documents.
Its user categories are personas that shape phrasing, and its evidence is a sampled corpus document rather than one account's history.
It has no negative class.
It filters generated questions for category adherence, but it reports no adherence rate and no realized category distribution.
HieraRAG \citep{fensore2026finegrained} also generates RAG questions from web documents along question complexity, answer type, and linguistic variation, and it studies how finely to split each dimension.
The same idea predates RAG.
Competency questions \citep{gruninger1995competency} and behavioral testing \citep{ribeiro2020checklist} both declare what a question tests before anyone writes it.
Our grammar applies that discipline to per-account memory evidence and adds a measurement loop.
Four established instruments measure the resulting questions: mean pairwise embedding similarity, the Vendi score \citep{friedman2023vendi}, n-gram statistics, and parse-derived labels (Appendix~\ref{app:instruments}).

\textbf{Compression via memory is lossy.}
Letta \citep{packer2023memgpt} and Mem0 \citep{chhikara2025mem0} extract memories at write time and serve them through retrieval.
MemoryAgentBench finds that long-context models perform best on test-time learning and long-range understanding \citep{hu2025memoryagentbench}.
Other studies find advantages for search over uncompressed history \citep{zheng2025goaldirected} and for verbatim chunks over extracted facts \citep{an2026fidelity}.
The latter also finds that the verbatim store abstains worse, because it surfaces the trap fact and the answerer asserts it.
HaluMem finds that errors introduced during extraction and updates propagate to later answers, and it reports hallucination and omission as separate rates at each stage \citep{chen2025halumem}.
Raw-context accuracy can also degrade as histories grow longer \citep{modarressi2025nolima}.
We add evidence from real commerce histories at two densities, with abstention scored separately (\S\ref{sec:publicsystems}).

\section{Framework}
\label{sec:framework}

\textbf{Evaluation boundary.}
The memory system under test is a black box.
Each memory approach receives the same input, the complete order-item history, and may store, index, compress, or summarize it in any way.
The evaluation supplies a question and scores the answer against the exported content.
Downstream tasks (recommendation, prediction) are out of scope, as are live catalogue lookups.

\textbf{Semantic axes.}
Every question originates as a specification over five axes.
\emph{Memory function} (memory type) is episodic or semantic recall, following \citet{tulving1972episodic}.
\emph{Memory demand} (lookup type) is one of \texttt{retrieve}, \texttt{aggregate}, \texttt{compare}, \texttt{connect}, \texttt{temporal}, \texttt{infer}, or \texttt{assess}.
\emph{Predicate} (verb) is one of 42 behavioral claims such as \texttt{reorders}, \texttt{avoids}, or \texttt{explores}.
\emph{Target} (noun) is one of 82 subjects such as \texttt{cuisine}, \texttt{protein}, or \texttt{delivery\_location}.
\emph{Ordering condition} (situation) is one of 9 conditioning contexts such as \texttt{cuisine}, \texttt{meal\_period}, or \texttt{store\_type}.
Compatibility rules reject impossible combinations.
For example, pairing the predicate \texttt{reorders} with the target \texttt{spice\_level} is rejected because an account reorders dishes or vendors, not a spice level.
Appendix~\ref{app:framework} walks through a full specification.
Each axis has a sampling \emph{liberty}, the probability of leaving it unconstrained.
This lets us attribute omission and quality effects to a specific axis.
About 6\% of specifications remain fully unconstrained as an unsteered control.
Within an axis, draws are weighted toward categories which were less sampled for that account, so coverage is encouraged without being forced.

\textbf{Diversity as three measured properties.}
We separate diversity into three properties, each with its own mechanism and its own reported measurement (\S\ref{sec:results}).
\emph{Variety}: The questions differ in wording and form.
The diversification stage caps repeated surface patterns and removes near-duplicates.
A deterministic syntactic audit of all exported questions measures the realized distribution of question forms (Appendix~\ref{app:syntactic-audit}).
\emph{Coverage}: Over all axes, we report which enabled categories appear in at least one exported question.
Coverage of category combinations across axes is smaller and is reported separately (Appendix~\ref{app:combination-coverage}).
\emph{Complexity}: The memory demand sets most of the difficulty.
It ranges from recalling a single fact to inferring a pattern the history never states.
The categories of the other axes also differ in how much evidence they need.
Every exported question carries its demand and its constrained semantic axes, so complexity is read off the specification.

\textbf{Grounding and unanswerable questions.}
Questions are grounded in order history.
A vendor-specific question, for example, is asked only about a vendor the account has ordered from, and a deterministic check rejects any value the history does not contain.
Two independent LLM judges then confirm that the history supports each gold answer.
A plausible question that cannot be supported by the history becomes an \emph{unanswerable question} whose gold answer is ``There is no evidence to answer this question''.
Answering such a question would be a hallucination, and the benchmark scores it as a missed abstention.
Table~\ref{tab:dhrd-contract-examples} shows five exported contracts from the public DHRD run (\S\ref{sec:experiments-setup}).
They span five memory demands and all three evidence regimes, including required abstention (P5).
Appendix~\ref{app:contract-examples} shows a de-identified counterpart from the private export.

\begin{table}[t]
	\centering
	\caption{Representative exported contracts from the public DHRD Stockholm run (\S\ref{sec:experiments-setup}).
		The sampled specification lists memory function, memory demand, predicate, target, and ordering condition, in that order.
		``Free $\rightarrow$'' marks an unconstrained axis and the category the classification flywheel realized for it.
		Prices, and therefore the spend figures, are rescaled DHRD catalog values (Appendix~\ref{app:dhrd-adapter}).
	}
	\label{tab:dhrd-contract-examples}
	\scriptsize
	\setlength{\tabcolsep}{3pt}
	\begin{tabular}{@{}p{0.5cm}p{3.6cm}p{4.7cm}p{3.3cm}@{}}
	\toprule
	ID & Sampled specification & Question & Gold contract \\
	\midrule
	P1 & \texttt{free $\rightarrow$ semantic; aggregate; free; day\_of\_week; free} & Which day of the week do I place the most orders on? & Thursday.
	Significant evidence.
	\\ P2 & \texttt{free $\rightarrow$ semantic; compare; varies\_by; order\_spend; store\_type} & For my restaurant orders, how does what I spend vary between weekdays and weekends? & Weekend orders run about \$2.20 higher per order (roughly 18\% more).
	Significant evidence.
	\\ P3 & \texttt{episodic; free $\rightarrow$ retrieve; free $\rightarrow$ orders; free $\rightarrow$ item; free} & What did I order on the very first order in my history? & Pommes frites and a Raml\"osa citrus 33 cl, from Vendor 013758f5.
	Some evidence.
	\\ P4 & \texttt{free $\rightarrow$ semantic; infer; includes\_dessert; dessert\_behavior; meal\_period} & On my breakfast orders, what role do desserts seem to play? & A treat alongside the meal, not a substitute for it.
	Some evidence.
	\\ P5 & \texttt{semantic; assess; owns; pet\_ownership; free} & What do my past purchases suggest about whether I keep a pet at home? & Abstain.
	No evidence.
	\\ \bottomrule\end{tabular} \end{table}

\begin{figure}[t]
	\centering
	\includegraphics[width=\linewidth]{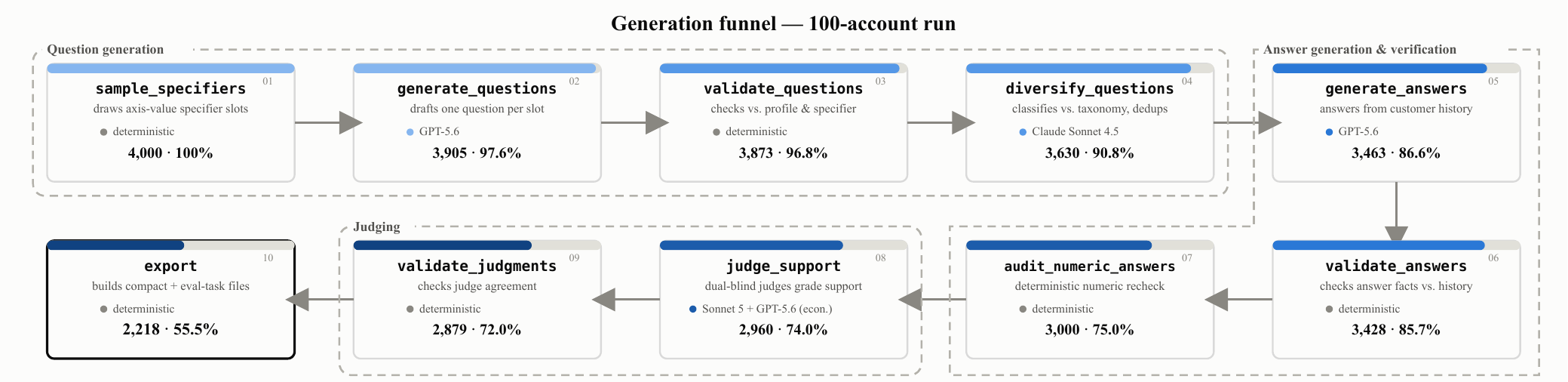}
	\caption{The generation pipeline as run on the private 100-account cohort (\S\ref{sec:experiments-setup}), laid out in the code's own module order.
		Each box names the deterministic check or LLM that produced its data, and the top bar shows retention relative to the 4{,}000 sampled slots.
		The numbers match Table~\ref{tab:funnel}.
	}
	\label{fig:pipeline}
\end{figure}

\textbf{Question generation pipeline.}
Figure~\ref{fig:pipeline} shows the selectable, checkpointed modules.
First, we sample the specifications for the questions based on the five semantic axes.
Then, for each account, we use a single LLM call to generate a set of questions, with a prompt that provides, for example, relevant vendors and order items.
In the next stage, we remove clear duplicates for each account, and a separate classifier model, not the drafter, labels the axis values each question actually expresses.
We use these labels to measure axis adherence to the specification and to define new taxonomy entries and compatibility rules (classification flywheel).
Next, we generate answers using the full order history.
Answers are requested to be succinct and separate from reasoning.
To simplify audit and encourage grounding, each answer comes with up to six supporting facts as grounding evidence.
We apply cost-saving measures such as prompt-cache warm-up, a lossless compact encoding of the order history that keeps every row, and batched requests.
Where possible, a deterministic audit recomputes count, superlative, and comparison claims from the complete history.
Last, two independent judges look at each question, answer, reasoning, supporting evidence, and order history, assess correctness, and propose changes where needed.
If both judges agree, questions are exported for further review or evaluation (details in Figure~\ref{fig:benchmark-flow} and Appendix~\ref{app:overview}).

\textbf{Memory system scoring.}
Candidate answers are graded separately by an LLM judge on answer correctness, and agreement with the expected evidence level (significant, some, or none).
We categorize errors into different types such as \texttt{SHOULD\_ABSTAIN}, \texttt{UNWARRANTED\_ABSTENTION}, and \texttt{WRONG\_SCOPE}.

\section{Experiments}
\label{sec:results-private}

\subsection{Data and settings}
\label{sec:experiments-setup}

\textbf{Private cohort.}
The private study uses a randomly sampled cohort of 100 accounts from a production food and grocery delivery platform.
Their histories hold 112{,}941 order-item rows in 36{,}516 orders, a median of 214 orders per account, and a median of two item rows per order.
The history keeps all 27 audited columns of the source table.
These are three identifiers, seven order-timing fields, six merchant fields, four delivery-location fields, and seven item fields for names, categories, quantities, selected options, charged prices, and ratings.
The taxonomy enabled 137 category values across the five axes, and every value is groundable in this source.
The histories cannot be released.

\textbf{Public cohort.}
The public run applies the unchanged framework to the Delivery Hero Recommendation Dataset (DHRD), an MIT-licensed release of roughly 9.4 million food-delivery order-item rows from Singapore, Stockholm, and Taipei over about 90 days \citep{assylbekov2023dhrd}.
From each city we randomly select 100 customers with at least 20 orders.
The Stockholm cohort has roughly $23\times$ fewer order-item rows than the private cohort.
DHRD lacks eight of the private cohort's 24 behavioral fields, such as item options, group-order status, item category, ratings, and location details.
The missing item options and group-order context leave 125 of the 142 enabled category values\footnote{Five values were added to the taxonomy after the private run, which drew from 137.
} groundable, and the remaining 17 are excluded from sampling before any model call.
The cohort builder translates field names and values into the private data format.
For example, relative day offsets become calendar timestamps from a fixed epoch, normalized prices become rescaled dollar values, vendor identifiers become pseudonymous vendor labels, and the order geohash serves as the delivery location (Appendix~\ref{app:dhrd-adapter}).
From the Stockholm questions we also selected \psRevSelected{} by hand for clear wording, consistent grading, and power to separate memory systems.
Because the selection was not blinded and not random, it does not estimate how often the judges err.

\textbf{Question generation pipeline settings.}
For each of the 100 accounts, we sample 40 specifications.
The current registry has 127 compatibility rules that leave 26{,}058 maximally specified combinations of the roughly 434{,}000 nominal ones.
GPT-5.6 drafts questions and gold answers on the private cohort.
On DHRD, we use Claude Opus~5 in all three cities, and on the Stockholm cohort we additionally use GPT-5.6 and Gemini 3.5 Flash.
The three Stockholm runs share the cohort, the run seed, and byte-identical sampled specifications, so they differ only in the authoring model (Appendix~\ref{app:dhrd-models}).
Singapore and Taipei rerun the Stockholm profile unchanged.
The diversification classifier (Claude Sonnet~4.5) and the two blind judges (Claude Sonnet~5 and a GPT-5.6 economy tier) are fixed across all runs.

\textbf{Memory system settings.}
Two snapshot studies use the exported questions.
The evaluator scores the evidence level as an exact match, so the DHRD study uses only questions on which both support judges agreed on that level.
On the Stockholm export this leaves \psTaskCount{} questions: all \psUnanswerableCount{} unanswerable ones and \psAnswerableCount{} answerable ones.
The other exported questions carry an answer consensus but no evidence-level consensus, and they stay out of the DHRD task file.
The private study keeps all exported questions, including those with a disputed evidence label (Appendix~\ref{app:results}).
On DHRD, we compare six public configurations: raw history, a SQL agent, Letta core memory \citep{packer2023memgpt}, and three Mem0 variants \citep{chhikara2025mem0} (\S\ref{sec:publicsystems}).
The Mem0 variants are a default extraction store, the same store under Mem0's pattern-steering instructions, and the store read through its top-10 retrieval path.
For ingesting the data into the memory systems, we use a template that maps all fields of an event into a first-person sentence, and then we add the events one by one.
We then export each store and read it as static text.
Letta's archival paging and tool calls at query time are therefore not exercised, and Mem0 is read either as its full store or through its top-10 retrieval path.
To isolate the stored representations, we use a single reading adapter (\psReaderModel{}) that answers every question from the exported content, followed by a fixed judge of the same model that scores the answers.
We could not route Letta through a GPT-family reader for technical reasons.
We expect within-family grading bias to be small, because the answers are objective and the rubrics are strict.
The SQL agent is the one public configuration that reads no exported text.
It receives the question and the schema of one customer-bound SQLite table whose rows are the raw order items with their delivery fields.
It issues read-only SELECT statements through a tool within a fixed call budget, receives query errors as tool results, and answers only after a successful query.
A valid empty result counts as negative evidence, and the same reader model drives the agent.
On the private cohort, seven configurations answer through a shared GPT-5.6 reader and are scored by Claude Sonnet~4.5 (Appendix~\ref{sec:evaluation}).
These are three anonymized memory systems (Systems~A--C), each alone and each combined with the raw order history, plus the raw history alone.

\subsection{Question generation pipeline results}
\label{sec:results}

\begin{figure}[t]
	\centering
	\includegraphics[width=\linewidth]{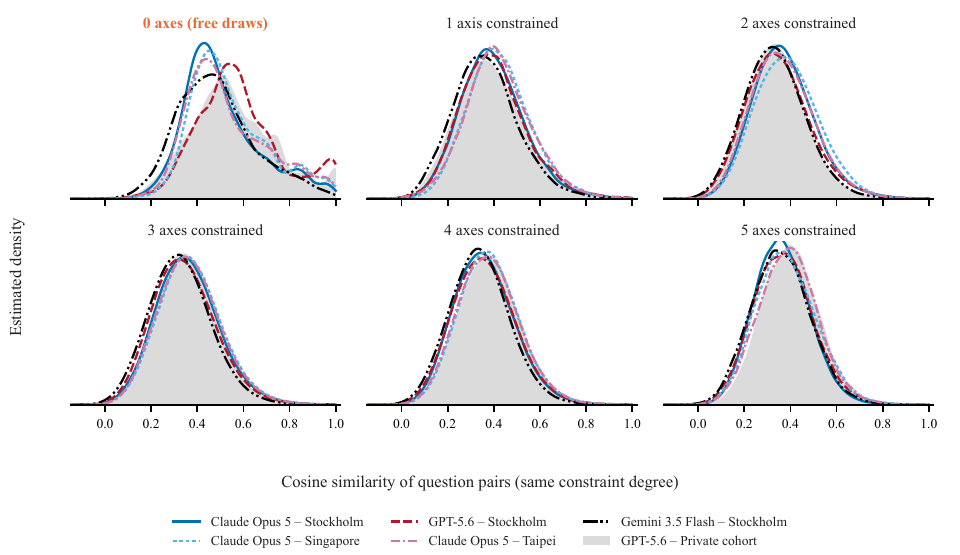}
	\caption{Unconstrained sampling collapses in embedding space, across authoring families and data sources.
		Each curve is the kernel density of pairwise cosine similarity (all-MiniLM-L6-v2, \citealp{wang2020minilm,reimers2019sentence}) between drafted questions of one run with the same number of constrained axes, one panel per constraint degree.
	}
	\label{fig:collapse-families}
\end{figure}

Results are displayed in Table~\ref{tab:runs} and Figure~\ref{fig:collapse-families}.

\textbf{Generation funnel.}
Out of the 4{,}000 candidates per run, we keep \dhYieldMinAll{} to \dhYieldMaxAll{} for the export.
The largest losses come from quality gates, led by judge disagreement and followed by the deterministic numeric audit.
Tables~\ref{tab:funnel} and~\ref{tab:dhrd-funnel} list the typed reasons per stage.
Order histories in the private cohort are much longer than in the DHRD cohort, which results in more removals, especially in the numeric audit stage, because of context rot \citep{hong2025contextrot,liu2024lost}.
Gemini 3.5 Flash loses about half of its valid judgments to judge disagreement, which we attribute to model quality (Table~\ref{tab:dhrd-funnel}).
The share of exported questions that require abstention depends mostly on the authoring model.
Claude Opus~5 produces the fewest in all three cities, GPT-5.6 lands close together on both cohorts, and Gemini 3.5 Flash produces the most (Table~\ref{tab:runs}).
The classification of questions shows very high axis adherence, with slight differences between authoring models.
In every run, memory demand is the axis that most often misses its requested value.
The resulting flywheel's suggestions led to five new taxonomy entries after the private run.

\textbf{Coverage.}
Coverage depends on cohort size and sampling volume.
For example, on a 10-account diagnostic run, eight target categories had zero coverage and one (\texttt{spice\_level}) was discovered only through free questions.
For the reported runs, every category was covered.
\emph{Pair coverage} is above 80\% except for Gemini 3.5 Flash.
Given that there are \dhPairSampleable{} to \dhPrivatePairSampleable{} potential pairs, a higher sampling volume could raise it substantially.

\begin{table}[t]
	\centering
	\caption{Question generation outcomes.
		\emph{Yield} is the share of the 4{,}000 sampled specifications that end as exported questions.
		\emph{Axis adherence} is the share of requested axis values that the exported questions realize.
		\emph{Unanswerable} is the share of exported questions that the judges confirm to have no supporting evidence.
		\emph{Judge disagreement} is the number of questions removed at export because the two judges disagree.
		\emph{Pair coverage} is the share of all sampleable pairs of axis values that appear in at least one exported question.
		\emph{Vendi} is the effective number of different questions in a subsample of \dhExportVendiSubsample{} exported questions.
		\emph{Vendi free} covers the questions with no constrained axis, and \emph{Vendi constrained} covers the questions with one to five constrained axes (see also Tables~\ref{tab:dhrd-summary} and~\ref{tab:dhrd-aps}).
	}
	\label{tab:runs}
	\footnotesize
	\setlength{\tabcolsep}{3pt}
	
\begin{tabular}{llrrrrrrl}
\toprule
Cohort & Authoring family & Yield & Axis & Unanswer- & Judge & Pair & Vendi & Vendi \\
 & & & adherence & able & disagr. & coverage & free & constrained \\
\midrule
Private & GPT-5.6 & 55.5\% & 99.6\% & 13.8\% & 661 & 80.5\% & 7.6 & 12.4--15.5 \\
Stockholm & Claude Opus 5 & 61.1\% & 99.1\% & 9.2\% & 886 & 81.3\% & 7.6 & 12.2--14.8 \\
Stockholm & GPT-5.6 & 66.8\% & 99.6\% & 16.2\% & 668 & 83.8\% & 6.4 & 12.6--14.8 \\
Stockholm & Gemini 3.5 Flash & 38.9\% & 98.8\% & 22.2\% & 1{,}558 & 72.0\% & 9.4 & 13.4--16.2 \\
Singapore & Claude Opus 5 & 58.6\% & 99.2\% & 9.3\% & 1{,}017 & 81.1\% & 6.3 & 10.3--13.8 \\
Taipei & Claude Opus 5 & 63.4\% & 99.3\% & 7.7\% & 915 & 82.6\% & 6.8 & 11.1--14.2 \\
\bottomrule
\end{tabular}

\end{table}

\textbf{Question shape.}
A deterministic syntactic audit with the Stanza parser \citep{qi2020stanza}, which uses no LLM, confirms that the requested axes are visible in the wording of the questions (Appendix~\ref{app:syntactic-audit}).
The same audit shows that each authoring model keeps its own question shape across cohorts and cities (Table~\ref{tab:dhrd-syntax}).
GPT-5.6 writes the same shape of question on private and public data.
Claude Opus~5 writes longer questions with more subordinate clauses than GPT-5.6 in all three cities.
The median gold answer is at least twice as long under \dhLongAnswerFamilies{} as under \dhShortAnswerFamilies.
Closed yes/no phrasings are common only under \dhYesNoFamilies, rare under Claude Opus~5, and absent under GPT-5.6.

\begin{table}[t]
	\centering
	\caption{Surface statistics of the exported corpora, measured with the deterministic Stanza labeler of Appendix~\ref{app:syntactic-audit}.
		Q tokens: median question length in tokens.
		Parse depth: mean dependency-parse depth.
		Subord.: mean subordinate-clause count per question.
		Yes/no: count of closed yes/no phrasings.
		Temporal and Compar.: shares of questions with time reference and comparative marking.
		A words: median gold-answer length in whitespace-delimited words.
	}
	\label{tab:dhrd-syntax}
	\small
	\setlength{\tabcolsep}{4pt}
	
\begin{tabular}{llrrrrrrr}
\toprule
Cohort & Authoring family & Q tokens & Parse depth & Subord. & Yes/no & Temporal & Compar. & A words \\
\midrule
Private & GPT-5.6 & 14 & 3.17 & 0.52 & 0 & 29.0\% & 5.1\% & 4 \\
Stockholm & Claude Opus 5 & 17 & 3.65 & 0.75 & 2 & 46.7\% & 9.9\% & 8 \\
Stockholm & GPT-5.6 & 14 & 3.13 & 0.52 & 0 & 32.3\% & 7.0\% & 4 \\
Stockholm & Gemini 3.5 Flash & 16 & 3.77 & 0.67 & 203 & 32.7\% & 2.8\% & 3 \\
Singapore & Claude Opus 5 & 18 & 3.69 & 0.75 & 2 & 44.8\% & 11.0\% & 8 \\
Taipei & Claude Opus 5 & 18 & 3.67 & 0.77 & 2 & 46.9\% & 10.9\% & 8 \\
\bottomrule
\end{tabular}

\end{table}

\textbf{Variety.}
Vendi scores show that free draws are by far the most self-similar population, by a factor of roughly 1.5 to 2, and that one constraint recovers most diversity.
For the reported runs in Figure~\ref{fig:collapse-families}, constraining a single axis already removes most of the collapse of question variety (Table~\ref{tab:dhrd-aps}).
At every constrained degree the curves nearly coincide, with \dhLowestApsFamily{} slightly to the left.
The runs differ most in the free-draw panel, and Table~\ref{tab:dhrd-model-aps} quantifies this spread per constraint degree.
GPT-5.6 sits furthest right and is the only family with a near-duplicate mode at ${\sim}1.0$, and the private cohort, also authored by GPT-5.6, follows it (Figure~\ref{fig:collapse} in Appendix~\ref{app:flywheel} shows the private run alone).
In an explorative analysis on the private cohort, we discovered that free draws also drift toward a few categories (Appendix~\ref{app:flywheel}, Table~\ref{tab:drift}).
They concentrate on \texttt{retrieve} and \texttt{aggregate} for memory demand, the \texttt{semantic} memory function, the \texttt{orders} predicate, and the \texttt{item} target.
In contrast, constrained axes stayed well distributed after filtering.
This shows that unsteered generation decreases variety by repeating the same question types and leaving certain question types untested, whereas our approach with semantic axes creates diverse questions.

\subsection{Memory system scoring results}
\label{sec:publicsystems}

\begin{table}[t]
	\centering
	\caption{Memory configurations scored on the DHRD run and on the private cohort, one panel each.
		Scores are percentages.
		Within a panel, bold marks the largest Answer, Reviewed, and Abstain value and italics the smallest.
		Appendix~\ref{app:harness} defines every column.
	}
	\label{tab:casestudy}
	\scriptsize
	\setlength{\tabcolsep}{1pt}
	
\begin{tabular}{llllrrrrrrrr}
\toprule
Memory approach & Answer [95\% CI] & Reviewed & Abstain [95\% CI] & $\geq$4 axes & Temporal & Aggregate & Store & Context & Latency & Unique & Wins \\
\midrule
\multicolumn{12}{l}{\emph{DHRD Stockholm, Claude Sonnet~4.5 reader (1{,}931 answerable, 225 unanswerable, of which 247 and 6 are hand-reviewed)}} \\
Raw events & \textbf{63.3} [61.0, 65.7] & 71.7 & 93.8 [90.5, 96.5] & 59 & 53 & 66 & 6.3k & 3.1k & 6.8 & 39 & 24 \\
SQL agent & 60.2 [58.2, 62.3] & \textbf{79.8} & \emph{88.0} [83.8, 91.9] & 57 & 55 & 73 & raw rows & 5.0k & 9.6 & 124 & 20 \\
Letta & 59.8 [57.0, 62.5] & 68.8 & 95.6 [92.3, 98.2] & 55 & 48 & 64 & 7.2k & 4.0k & 7.2 & 32 & 7 \\
Mem0 & 57.1 [54.8, 59.2] & 61.1 & 95.1 [92.1, 97.6] & 54 & 45 & 63 & 6.2k & 3.8k & 7.0 & 22 & 1 \\
Mem0 steered & 41.8 [39.2, 44.4] & \emph{40.5} & 95.6 [92.9, 97.9] & 37 & 29 & 47 & 6.4k & 4.1k & 7.0 & 24 & 0 \\
Mem0 retrieval & \emph{40.0} [37.4, 42.5] & 41.3 & \textbf{98.2} [96.4, 99.6] & 42 & 22 & 40 & 6.2k & 2.1k & 6.0 & 24 & 0 \\
\midrule
\multicolumn{12}{l}{\emph{Private cohort, GPT-5.6 reader (1{,}911 answerable, 307 unanswerable)}} \\
Raw orders & 66.5 [64.3, 68.7] & --- & 61.6 [55.9, 67.1] & 63 & 63 & 73 & --- & 46.6k & 9.0 & 38 & 15 \\
System A + orders & \textbf{67.8} [65.3, 70.3] & --- & \emph{52.8} [47.0, 58.6] & 64 & 63 & 71 & --- & 138.2k & 12.1 & 39 & 25 \\
System B + orders & 65.9 [63.8, 68.2] & --- & 55.0 [48.7, 61.3] & 62 & 64 & 69 & --- & 49.6k & 8.6 & 22 & 12 \\
System C + orders & 64.2 [61.7, 66.6] & --- & 60.3 [55.3, 65.5] & 58 & 63 & 68 & --- & 49.6k & 9.5 & 23 & 4 \\
System A & 54.5 [51.8, 57.1] & --- & 63.8 [58.9, 68.7] & 52 & 52 & 51 & --- & 95.5k & 9.1 & 16 & 0 \\
System B & 19.9 [17.6, 22.3] & --- & 82.7 [78.4, 87.0] & 20 & 11 & 28 & --- & 3.1k & 3.8 & 10 & 0 \\
System C & \emph{14.6} [12.7, 16.5] & --- & \textbf{88.9} [85.4, 92.2] & 12 & 9 & 23 & --- & 3.4k & 3.5 & 10 & 0 \\
\bottomrule
\end{tabular}

\end{table}

We report results on the DHRD run and on its hand-reviewed subset (\S\ref{sec:experiments-setup}), shown as the Answer and Reviewed columns of Table~\ref{tab:casestudy}.

Intuitively, raw order history performs quite well both for our private and the DHRD consumers as any sort of memory compression is lossy.
On the hand-reviewed subset the SQL agent leads instead (\psRevAnsSql\% versus \psRevAnsRaw\% for raw history).
That subset was selected in part for its power to separate systems, so its numbers show where the systems diverge and are not a benchmark ranking.
While Letta and Mem0 stores have similar characters per account as raw history, they perform worse on the benchmark due to paraphrasing the ingestion text.
This result is consistent with prior evidence of information loss during extraction \citep{hu2025memoryagentbench,zheng2025goaldirected,an2026fidelity}.

Every public configuration abstains correctly on \psAbsSql\% to \psAbsMemRetr\% of the unanswerable questions.
As expected, the systems that store the most material abstain the least (raw order history \psAbsRaw\%, SQL \psAbsSql\%), and vice versa (Mem0 top-10 retrieval, \psAbsMemRetr\%).
This tradeoff is more significant in our private cohort given the long order histories, which can make the agent hallucinate (\csAbsRangePrivate\% correct abstention, against \psAbsSql\% to \psAbsMemRetr\% on DHRD).

Memory demand orders the results more sharply than the approaches do.
Every public configuration of Table~\ref{tab:casestudy} scores lower on time-ordered questions than on aggregate ones.
Temporal accuracy spans \psTemporalRange\% across configurations, against \psAggregateRange\% for aggregates.
The same ordering holds for six of the seven private configurations, with standalone System~A the one exception.
Aggregation therefore survives compression better than event sequence does, on both cohorts.
Constrained questions ($\geq$4 axes) and temporal questions score below each configuration's overall accuracy on both cohorts, apart from two near ties.
Aggregate questions score above it for every configuration except standalone System~A.
Constrained axes and temporal demand therefore mark the hard questions, and aggregates the easier ones.

The \emph{Unique} and \emph{Wins} columns of Table~\ref{tab:casestudy} show that the questions distinguish the systems beyond their overall accuracy.
On both cohorts, every configuration solves some questions that no other configuration answers.
The slice \emph{Wins} show the strengths and weaknesses of each approach by category.
They are descriptive counts of point-accuracy leads without a significance test.
A benchmark that separates approaches this way can guide the choice of a memory system for a given workload, which one accuracy number cannot.

\section{Discussion}
\label{sec:discussion}

We discuss limitations and future work below.

\textbf{Limitations.}
The semantic axes bound what the questions are able to test.
For example, we do not have substitution behavior or seasonal item trends in our semantic axes.
While the flywheel helps to sample all realized axes, the axes still bound the diversity of the generated corpus and it must be checked that the axes span what you want to measure.

Because of our extensive verification pipeline, resulting questions skew towards objective lookup questions as opposed to more subjective questions that admit a variety of correct answers.
An example is ``which cuisine do I order from most'' vs.
``have I been eating healthier lately''.
While this property makes our question-answer pairs trustworthy, arguably there are some aspects of memory useful for personalization contexts that go untested for this reason.

Many stages of our pipeline are LLM-dependent, making model intelligence crucial in ensuring quality of questions drafted as well as correct validation of the question-answer pair.
In practice, we have found that different LLM families show distinct drafting styles and correct question validation is somewhat impacted by LLM quality.

Judging needs the most further work.
Two LLM judges decide whether the history supports each gold answer, and a third LLM grades every candidate answer.
Humans reviewed only the \psRevSelected{} Stockholm questions of \S\ref{sec:experiments-setup} and spot-checked the private export, so no blinded audit has yet compared these verdicts with human labels (Appendix~\ref{app:limitations}).
The accuracies we report on DHRD are therefore diagnostics of one run and should not be read as a standard score for a memory system.

The benchmark asks questions over a fixed history snapshot.
It measures what a reader can recover from a stored representation, and it does not test how a memory system updates, forgets, or resolves conflicting facts across interactions.
Interactive benchmarks such as MemoryAgentBench \citep{hu2025memoryagentbench} and AgentMemoryBench \citep{ma2026agentmemorybench} cover that dynamic side.
See also Appendix~\ref{app:limitations}.

\textbf{Future work.}
While this pipeline has proven useful in the food-delivery domain, we would like to extend this framework to other domains with structured event logs (retail, browsing history, and others).
We also leave more granular proxies for diversity and validity to future work.
Whereas our focus was to have verified questions, we are interested in finding ways to alter the pipeline so that we can have more subjective questions.
Those questions are closer to personalization, like discovery of trends and their changes.
A blinded, stratified human audit of the DHRD run would report how often gold answers and answerability labels need correction, and how well two annotators agree.
Varying the reader and grader families would measure the remaining same-family couplings directly.
Replaying each history in time order, with questions asked between ingestion steps, would extend the benchmark to updating and forgetting.

\section{Conclusion}
\label{sec:conclusion}

In this paper, we introduced PantryBenchGen, a framework to generate memory benchmarks from order histories, and ran it on public data as a reference.
The framework generates a diverse set of questions based on real order histories using five semantic axes.
A classification flywheel labeled the axes each question realized and its suggestions extended the taxonomy.
We observed that 99.6\% of the requested semantic axis values are met.
The semantic axes improve question variety as shown by the Vendi count over sentence embeddings.
We found \dhPrivateExportVendiFree{} distinct questions per \dhExportVendiSubsample{} free draws, against \dhPrivateExportVendiMin{} to \dhPrivateExportVendiMax{} for constrained questions.
Our measured coverage shows a similar effect.
Every enabled category of the five axes and 80.5\% of the \dhPrivatePairSampleable{} sampleable category pairs appear in an exported questions set.
The replication on a public dataset and the ablations over cities and \dhFamilyCount{} generating models confirm these findings.

The questions separate memory representations.
Across seven exported-content configurations, the one with the highest accuracy on answerable questions abstains correctly least often.
In the private case study, no approach leads on every question type, and the breakdown by axes shows where each representation loses recall.
We release PantryBenchGen, the DHRD run, and the memory-system outputs so that others can generate benchmarks for their own data.

\subsection*{AI use statement}
Generative AI tools assisted the authors with research-method design, software development, analysis workflows, literature review, and manuscript editing.
Separately, generative models were used as reported components of the question-generation, answering, and judging pipeline.
Sections~\ref{sec:framework}--\ref{sec:results-private} describe those experimental uses.
The authors reviewed all AI-assisted work, verified code with automated tests and reproducible analyses, and checked claims against cited sources and generated artifacts.
The authors take responsibility for the final content.

\subsection*{Ethics statement}
This work evaluates memory representations derived from private customer order histories.
The submission reports only aggregate results and does not release customer-level data.
Raw identifiers are excluded from generated questions, answers, reasoning, and judge output, and export validation rejects identifier leaks.
The study does not support person-level inference from account-level behavior.
Appendix~\ref{app:limitations} describes the remaining privacy, governance, and bias limitations, which \S\ref{sec:discussion} summarizes.

\subsection*{Reproducibility statement}
Appendices~\ref{app:overview}--\ref{app:harness} document the pipeline configuration, answer contracts, and evaluation harness, and Appendix~\ref{app:results} documents the metrics and statistical analyses used in this study.
Every run fingerprints the code revision, configuration, prompts, and model routes, and statistics reports are stable under reruns.
Because the underlying customer histories cannot be released, external reproduction of the private-cohort results is not currently possible.
Appendix~\ref{app:limitations} states this boundary.
The DHRD replication (Appendix~\ref{app:dhrd}) removes the private-data barrier for the generation-side results.
It builds on a pinned, checksummed snapshot of a public dataset through a deterministic cohort builder, and its provenance is archived like every other run's.
We release this replication as the reference run of PantryBenchGen.
The release contains the generation framework code, the cohort builder with its pinned manifests, the generated question-answer corpus, and the complete run statistics and results.
The release also includes the memory-system evaluation outputs and the analysis script that reproduces the tables of Appendix~\ref{app:publicsystems} and the DHRD panel of Table~\ref{tab:casestudy}.
The private panel of that table needs the private statistics and is not externally reproducible.
Only cost telemetry stays internal.

\bibliographystyle{iclr2027_conference}
\bibliography{references}

\clearpage
\appendix

\section{Extended related work}
\label{app:related}

\subsection{What memory benchmarks actually evaluate}

Table~\ref{tab:landscape} classifies prominent benchmarks by the memory construct they address, their data source, and whether they evaluate the memory itself or only behavior downstream of it.
The dominant pattern scores only the final response (``indirect'' in Table~\ref{tab:landscape}).
The benchmark supplies a history, the system responds, and nothing upstream of the answer is examined.
This creates several ambiguities.
(1)~Long context can stand in for memory: a system may score well by retaining the entire transcript in its
context window.
(2)~The score credits the wrong part: a broken memory can produce a right answer by chance, and a good memory loses
points when the model ignores it.
(3)~Over-retention is unpenalized: storing everything is a winning strategy despite its cost and privacy
footprint.
(4)~Abstention is scored only on small authored sets: LongMemEval rewrites 30 questions into false premises and LoCoMo adds adversarial questions, and neither scores unwarranted abstention on answerable questions.
Retrieval benchmarks also score it.
RGB \citep{chen2024rgb} tests negative rejection when the retrieved documents hold no answer.
CRAG \citep{yang2024crag} gives a missing answer zero and a wrong answer a penalty, and it includes false-premise questions.
AbstentionBench \citep{kirichenko2025abstentionbench} collects 20 datasets of unanswerable, underspecified, or false-premise questions and finds that reasoning fine-tuning degrades abstention.
Our no-evidence class plays the same role for memory evaluation, with the absence of supporting history as the ground truth.
PerMemBench \citep{in2026permembench} is the clearest attempt at direct storage-policy evaluation.
It is fully synthetic and scores retention and gating.
We score answers and abstention over real histories.
OP-Bench \citep{hu2026opbench} penalizes inappropriate memory \emph{use}.
MemBench \citep{tan2025membench} adds capacity and efficiency, measured as read and write time.
Memora \citep{uddin2026memora} grounds scoring in gold memory traces with forgetting-aware accuracy.
Its gold traces are simulated.
Our gold answers are computed from observed orders.
AMemGym probes the memory through the assistant, which it asks for the current value of every user state \citep{jiayang2026amemgym}.
Each wrong answer is then traced to writing, reading, or using the memory, and an upper bound that receives the true states separates memory from reasoning.
Its users and their states are simulated, and it has no abstention class.
The authors also find that memory agents rank differently on conversation traces from another model, so AMemGym scores each agent on its own conversation.
Our histories are order logs that no evaluated system took part in, so a system cannot change its history by how it replies.

\begin{table}[h]
	\centering
	\caption{Benchmark landscape for memory and personalization.
		``Evaluates'' abbreviations: I = indirect (final response only), C = component-level, M = mixed, D = direct (memory bank itself).
	}
	\label{tab:landscape}
	\scriptsize
	\setlength{\tabcolsep}{3.5pt}
	\begin{tabular}{lllll}
	\toprule
	Benchmark                                       & Memory addressed                & Data source               & Main metrics              & Evaluates \\
	\midrule
	LaMP \citep{salemi2024lamp}                     & profile/style from documents    & real user histories       & task acc./F1, ROUGE       & I         \\
	LoCoMo \citep{maharana2024locomo}               & episodic, temporal, adversarial & LLM-gen., human-edited    & QA F1, ROUGE, BLEU        & I         \\
	PerLTQA \citep{du2024perltqa}                   & semantic + episodic             & LLM-gen., validated       & class./retrieval/fusion   & M         \\
	LongMemEval \citep{wu2025longmemeval}           & episodic, updates, abstention   & synthetic chats           & answer acc., recall       & M         \\
	PrefEval \citep{zhao2025prefeval}               & explicit/implicit preferences   & curated pairs             & pref.-following acc.      & I         \\
	PersonaMem \citep{jiang2025personamem}          & dynamic profiles                & simulated histories       & MCQ accuracy              & I         \\
	PersonaMem-v2 \citep{jiang2025personamemv2}     & implicit preference memory      & fully GPT-5-generated     & MCQ + judge acc.          & I         \\
	PersonaLens \citep{zhao2025personalens}         & persona in interactive tasks    & synthetic profiles        & judge scores              & I         \\
	MemBench \citep{tan2025membench}                & factual + reflective            & constructed graphs        & MCQ, R@10, R/W time       & M         \\
	MemoryAgentBench \citep{hu2025memoryagentbench} & retrieval, TTL, forgetting      & adapted + synthetic       & acc., R@5, F1             & M         \\
	AMemGym \citep{jiayang2026amemgym}              & evolving user states            & simulated users           & MCQ acc., state probes    & M         \\
	PERMA \citep{liu2026perma}                      & event-driven preferences        & synthetic timelines       & MCQ + task perf.          & I         \\
	Memora \citep{uddin2026memora}                  & consolidation, deletion         & simulated, verified       & forgetting-aware acc.     & I/M       \\
	PerMemBench \citep{in2026permembench}           & storage policy, retention       & fully synthetic           & retention rate, gating F1 & D         \\
	OP-Bench \citep{hu2026opbench}                  & over-personalization            & synthetic, human-verified & judge + diversity scores  & I         \\
	APeB \citep{yang2026apeb}                       & intent, preference discovery    & real shopping action logs & Hit@K, judge rubrics      & I         \\
	KnowU-Bench \citep{chen2026knowubench}          & preferences from behavior       & LLM-gen. behavior logs    & rule + judge scores       & I         \\
	\bottomrule
	\end{tabular}
\end{table}

A second axis is data provenance.
Real histories remain the minority.
LaMP \citep{salemi2024lamp} and MemoryCD \citep{zhang2026memorycd} demonstrate that real user data (documents and Amazon interaction histories, respectively) is a viable data source.
Both, however, score downstream personalization against held-out interactions rather than asking questions about the memory.
UQABench \citep{liu2025uqabench} comes closest on the data side.
It asks personalized questions over 184K Taobao users and 31M real interactions and releases the data.
Its object of study is whether a compressed user embedding preserves enough signal for the questions.
The questions are generated from the logs without evidence binding or per-question verification, and there is no abstention class.
PersonalWAB \citep{cai2025personalwab} builds personalized search, recommendation, and review tasks from real shopping behaviors, again scoring task outcomes.
APeB \citep{yang2026apeb} pairs underspecified shopping queries with real interaction histories and the items the user viewed.
It finds that agents fail when they must discover intent and preferences from the history.
KnowU-Bench \citep{chen2026knowubench} hides a synthetic user profile from a mobile agent and exposes only LLM-generated behavior logs in an emulated environment.
It varies the log interface between the full log and a retrieved log and finds that the best interface depends on the model.
Both score task completion, and neither asks verified questions about the stored memory.
Shopping Companion \citep{yu2026shoppingcompanion} evaluates cross-session preference memory of shopping agents over 1.2M real products through task success and process rewards.
MemSim \citep{zhang2025memsim} is the closest prior work on question construction.
It generates reliable and diverse QA pairs for memory evaluation from a Bayesian relation network over simulated users, with single-hop, multi-hop, comparative, and aggregative types.
We share its goal of reliable, typed questions and differ in the evidence, which is an observed account history rather than a generated user.
The synthetic majority does ask questions, but it inherits its generator.
Synthetic conversations state preferences more cleanly than real behavior does.
When the generator family also judges, its artifacts sit on both sides of the measurement.
PersonaMem-v2 \citep{jiang2025personamemv2} is the limit case: GPT-5 produces the personas, histories, questions, answers, filters, and rewards, and the intermediate memory is never scored.
The category-controlled generators of Appendix~\ref{app:specified-qg} show that questions can be drawn from a declared specification space, but only over synthetic data or document corpora.
This framework combines the two.
Real histories cannot be released publicly (Appendix~\ref{app:limitations}), but they provide factual evidence, natural sparsity, and true no-evidence cases.
Specified generation adds machinery, but it makes coverage measurable.

\subsection{Specified question generation}
\label{app:specified-qg}

The framework's method belongs to a line of work that controls what generated questions test rather than generating freely.

\textbf{Category-sampled generation.}
DataMorgana \citep{filice2025datamorgana} is the closest prior system.
Users declare question and end-user categories with target probabilities, and an LLM generates RAG questions from corpus documents under sampled combinations.
\citet{fensore2026finegrained} study how category granularity affects the resulting benchmarks.
We differ in three ways.
Evidence binding: DataMorgana grounds each question in a sampled corpus document, and its end-user categories are personas that steer phrasing without adding facts.
We bind each specification to observed values in one account's history.
Our negative class comes from grounding failures instead of adversarial writing \citep{rajpurkar2018squad2}.
Verification: DataMorgana reports n-gram, compression-ratio, part-of-speech template, and embedding homogenization statistics of its questions, with the same sentence encoder we use.
Its filtering step checks category adherence, but the paper reports no adherence rate and no realized category distribution.
Our flywheel classifies every exported question against its requested axes.
The free-draw drift of Table~\ref{tab:drift} shows compliance failing at the distribution level even when individual questions are fluent.
Feedback: mismatches and free-draw discoveries become taxonomy suggestions, several of which shipped (Appendix~\ref{app:results}).
Classifying generated content back against a sampled taxonomy also appears in text-to-video evaluation \citep{chatterjee2025cinemetrics}, but without the loop into the taxonomy.
PACEShop \citep{lyu2026paceshop} also samples structured shopping contexts, but generates responses and injects response defects.
Our sampled artifact is a question specification whose grounded answerability and realized axes are subsequently checked.

\textbf{Verification against structured data.}
Text-to-SQL benchmarks \citep{zhong2017seq2sql,yu2018spider} established questions whose answers are computable from structured records.
Our deterministic numeric audit applies that executable-answer property as a verification step for LLM-drafted questions, and it rejected 428 questions that passed every model-based validator.
Judge-based validation of generated QA pairs \citep{saadfalcon2024ares,yehudai2024genie} is the lineage our dual blind judging descends from.
The audit exists because model-based judges share failure modes that a deterministic check does not.

\subsection{Deterministic measurement instruments}
\label{app:instruments}

The instruments in this section involve no language-model judge.
They audit the questions beside the flywheel, whose match rates come from an LLM classifier (\S\ref{sec:framework}).
This section states where our use follows precedent and where it departs.

\textbf{Embedding similarity.}
Mean pairwise cosine similarity of sentence embeddings is a common homogenization measure, a score of how alike a set of LLM outputs is \citep{padmakumar2024writing,kirk2024understanding,shaib2025standardizing,filice2025datamorgana}.
DataMorgana applies it to generated questions with the same all-MiniLM-L6-v2 encoder that we use \citep{filice2025datamorgana,wang2020minilm,reimers2019sentence}.
We add two comparisons.
Within a run, we compare drafts by constraint degree and by which axis is left free, holding the number of constrained axes fixed (Appendix~\ref{app:flywheel}).
Across runs, we compare authoring families on byte-identical sampled plans, so a difference is attributable to the authoring model (Appendix~\ref{app:dhrd-models}).

\textbf{Effective number of questions.}
The Vendi score is the exponential of the Shannon entropy of the eigenvalues of a similarity matrix \citep{friedman2023vendi}.
It descends from the similarity-sensitive diversity indices of ecology \citep{leinster2012measuring}.
Later work generalizes it to a family of scores \citep{pasarkar2024cousins}.
Prior text applications score model outputs or retrieved passages.
To our knowledge, it has not been applied to the questions of a generated benchmark.
We report it next to mean similarity and 3-gram entropy.
At full specification 3-gram entropy moves against the other two (Appendix~\ref{app:flywheel}).
\citet{tevet2021evaluating} show that automatic diversity metrics estimate content diversity poorly.
No single metric is therefore enough.

\textbf{Lexical statistics.}
Unique n-gram counts go back to distinct-$n$ in dialogue generation \citep{li2016diversity}, and n-gram entropy to \citet{zhang2018generating}.
\citet{shaib2025standardizing} recommend a low-correlation set of four scores, including compression ratios and long n-gram self-repetition.
We report two lexical statistics.
3-gram entropy by constraint degree follows \citet{zhang2018generating} (Appendix~\ref{app:flywheel}).
Unique 3-gram counts are a distinct-$n$ style measure.
Distinct-$n$ divides the count by the number of tokens, while we compare raw counts over equal-size subsamples of drafts.
The counts compare only within a cohort (Appendix~\ref{app:dhrd-diversity}).
We do not report a compression ratio.

\textbf{Parse-derived labels.}
Syntactic parses have long served deterministic complexity indices \citep{lu2010automatic}.
Recent work measures the syntactic diversity of LLM output with part-of-speech templates \citep{shaib2024templates} and dependency-tree kernels \citep{guo2025linguistic}.
Benchmark papers also parse their own questions.
SQuAD categorized answer types with constituency parses and quantified syntactic divergence with dependency paths \citep{rajpurkar2016squad}.
DROP partitioned answers with a tagger and an entity recognizer \citep{dua2019drop}.
\citet{sugawara2018what} applied heuristics across twelve datasets.
Our labels follow these audits.
The departure is the test that each label is associated with the axis that was sampled (Cram\'er's~$V$, Table~\ref{tab:syntactic-audit}).
We do not report part-of-speech template repetition.
Our parse-derived labels measure adherence to the sampled axis.
They do not measure repetition of sentence structure.

\textbf{Adherence to a requested control.}
Controllable question generation checks adherence with a classifier, with human judges, or with a downstream model.
Examples are question type \citep{cao2021controllable}, checked by classifier and judges, and difficulty \citep{gao2019difficulty}, checked by reading-comprehension systems.
Attribute accuracy from a classifier is also the usual controllability metric in controllable generation \citep{zhang2023survey}.
To our knowledge, no prior work measures adherence with a parser and an association statistic.
We chose a parser because it shares no failure mode with the drafter or the classifier.

\textbf{Authoring-family signatures.}
Surface features identify the model that wrote a text \citep{sun2025idiosyncrasies,herbold2023large,shaib2024templates}.
We call such a set of features a signature.
Table~\ref{tab:dhrd-syntax} shows one for \dhFamilyCount{} authoring families.
GPT-5.6 is the only family that appears under both data sources, and its signature is stable across them.
Claude Opus~5 appears under one data source, and its signature is stable across the three cities.
In the controlled family comparison, the spread of mean similarity across families is widest on free draws and shrinks under constraints (\S\ref{sec:results}, Table~\ref{tab:dhrd-model-aps}).

\subsection{Local-life-services benchmarks}

Three related but distinct efforts evaluate LLMs on commerce data.
\textbf{LocalSearchBench} \citep{he2026localsearchbench} builds 900 multi-hop QA tasks from real user queries
over 1.3M+ merchant entries across nine cities and six service categories, scoring correctness,
completeness, and faithfulness.
The best evaluated model reaches only 35.6\% correctness with ${\sim}30.7\%$ average faithfulness, confirming that grounded multi-hop commerce search remains hard.
It searches a shared merchant index for many users.
We ask one account about its own history.
We note a reproducibility caution from examining its released artifacts.
The evaluation code depends on a merchant index and a retrieval component that the repository does not include.
The file paths are internal, the index-construction code is absent, and the configuration holds placeholders.
The published 900-task dataset is usable, but the full retrieval pipeline is not independently reproducible.
We note this because it shaped our own limitation analysis (Appendix~\ref{app:limitations}), not to single out one benchmark.
Grounding in private data trades public reproducibility for validity, and a paper should state that trade explicitly.
\textbf{LocalGPT} \citep{lan2025localgpt} is a separate line of work that benchmarks and adapts LLMs for local-life services.
Its benchmark has 41 task types in four categories.
Its LocalInstruction method synthesizes instruction data with five cooperating agents, and a fine-tuned 7B model then approaches a 72B model.
It demonstrates the value of domain specialization on the same kind of data our histories come from.
\textbf{PACEShop} \citep{lyu2026paceshop} pairs structured synthetic personas with public product evidence and four-field shopping responses.
It then injects deterministic defects with known families and locations to evaluate structured judge diagnosis.
Our framework instead derives questions and answerability from observed account histories and uses them to diagnose retained memory representations.
Its negative class is absence of supporting history rather than an injected response defect.
Commerce agent benchmarks score task completion instead of memory.
WebShop \citep{yao2022webshop} navigates 1.18M real products from text instructions, and $\tau$-bench \citep{yao2025taubench} compares the final order database against a goal state in a retail domain.
MMShopBench \citep{hao2026mmshopbench} builds multimodal multi-turn shopping tasks from real annotated logs with an evidence-grounded protocol.
None of them asks questions about a retained memory.

\subsection{Position in the agentic systems stack}

Systems-level work evaluates whole agent configurations or trajectories.
AgentArch \citep{bogavelli2025agentarch} reads memory design off end-task success for 18 agent configurations on two enterprise tasks and six models.
\citet{janapareddi2026stack} makes the managed trajectory the stack's unit of work and asks for metrics of useful work per verified action.
When the unit of measurement is a whole trajectory, every component failure surfaces as the same lost task.
This is the only-the-response-is-scored problem of Table~\ref{tab:landscape}, restated at the systems level.
We take the complementary position and test the trajectory's components separately.
These are the memory store, the agent's interaction with it, and, outside this paper's scope, the answering agent.
We report the verifier coverage of our own harness (Appendices~\ref{app:harness} and \ref{app:results}).

\subsection{The wider agentic-memory literature}

The literature organizes agentic memory along three kinds of storage (context tokens, intermediate representations, and model parameters) and a lifecycle of construction, updating, and querying.
It describes a progression from raw storage through reflection to reusable experience.
Architecturally, production systems split into passive background extraction and active self-editing.
MemGPT/Letta \citep{packer2023memgpt} exemplify the latter with explicit core, recall, and archival memory tiers that the agent manages through tool calls, while Mem0 \citep{chhikara2025mem0} exemplifies fact-centric passive extraction.
Recent work adds coordination and distillation on top of such stores.
The MEMs router of AgentMemoryBench \citep{ma2026agentmemorybench} routes writes and reads between separate system and personal memory stores.
MemRerank \citep{peng2026memrerank} distills purchase histories into query-independent preference memory for product reranking.
Both are evaluated through task outcomes, and their stores are candidates for the component evaluation proposed here.
Earlier long-term dialogue work set the pattern: MSC \citep{xu2022goldfish} collected human multi-session chats, and MemoryBank \citep{zhong2024memorybank} added a forgetting-curve store evaluated on real and simulated conversations.
Cognitive framings such as CoALA \citep{sumers2023coala} adapt the episodic/semantic/procedural distinctions \citep{tulving1972episodic} to language agents, and our memory-function axis follows that lineage.
Prospective memory \citep{einstein1990prospective} and metamemory \citep{nelson1990metamemory} motivate question families that commerce order data cannot yet ground.
We disable these question families instead of simulating them.

\section{Framework overview}
\label{app:overview}

\begin{figure}[p]
	\centering
	\includegraphics[height=0.86\textheight]{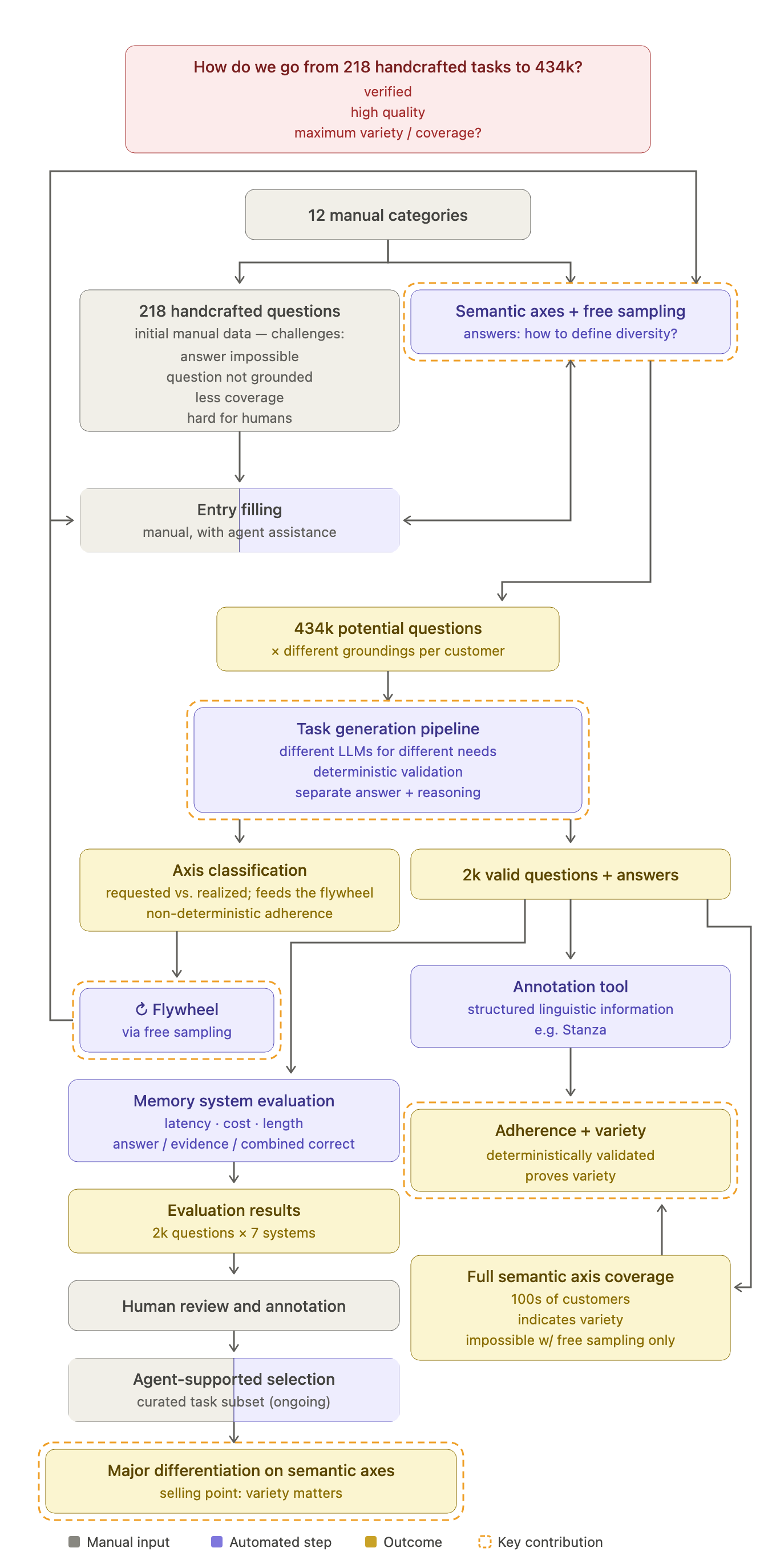}
	\caption{Benchmark-construction and evaluation flow.
		Handcrafted seed questions and manual categories define semantic axes and entry filling.
		The task generation pipeline converts their combinations into validated questions and answers, deterministic adherence and variety checks, and the seven-approach memory evaluation.
		Dashed halos mark the key contributions.
		The paper's quantitative claims use the full class-separated archive (Appendix~\ref{app:differentiation}).
		Table~\ref{tab:flow} maps each component to the section that details it.
	}
	\label{fig:benchmark-flow}
\end{figure}

This appendix walks the construction-and-evaluation flow of Figure~\ref{fig:benchmark-flow} once, end to end.
The appendices that follow detail its components.
Table~\ref{tab:flow} maps the components of the figure to the section that details it.
Twelve manual categories and 218 handcrafted questions are the manual origin (\S\ref{sec:intro}).
Their failure modes motivated the semantic axes with free sampling, and manual, agent-assisted entry filling populates the axis registries (\S\ref{sec:framework}).
The axes declare roughly 434{,}000 potential question specifications, multiplied by the groundings each account's history offers (\S\ref{sec:experiments-setup}).
Appendix~\ref{app:framework} details the grammar behind them, answerability, and how semantics become language.
The task generation pipeline (Figure~\ref{fig:pipeline}, main text) reduces sampled specifications to validated questions and answers, 2{,}218 exported on the 100-account run.
It uses different models for different needs and a deterministic check wherever one can be computed.
Table~\ref{tab:modules} maps its ten modules, and Appendices~\ref{app:framework}--\ref{app:answers} detail its question and answer stages.
Axis classification compares requested against realized semantics and powers the flywheel back into the taxonomy and its entries (\S\ref{sec:framework}).
The Stanza-based syntactic audit checks adherence and variety with a deterministic instrument (Appendix~\ref{app:syntactic-audit}).
Full semantic-axis coverage indicates variety that free sampling alone cannot reach (\S\ref{sec:results}).
The exported corpus feeds the memory-approach evaluation (Appendix~\ref{app:harness}), whose class-separated results Appendix~\ref{app:differentiation} analyzes.

\begin{table}[h]
	\centering
	\caption{The components of Figure~\ref{fig:benchmark-flow}: their kind in the figure's legend and where
		each is described.}
	\label{tab:flow}
	\scriptsize
	\setlength{\tabcolsep}{4pt}
	\begin{tabular}{lll}
	\toprule
	Component                     & Kind                   & Detailed in \\
	\midrule
	12 manual categories          & manual input           & \S\ref{sec:intro} \\
	218 handcrafted questions     & manual input           & \S\ref{sec:intro} \\
	Semantic axes + free sampling & key contribution       & \S\ref{sec:framework}, \ref{app:grammar} \\
	Entry filling                 & manual, agent-assisted & \S\ref{sec:framework}, \ref{app:flywheel} \\
	434k potential questions      & outcome                & \S\ref{sec:experiments-setup}, \ref{app:grammar} \\
	Task generation pipeline      & key contribution       & Table~\ref{tab:modules} \\
	Axis classification           & automated step         & \S\ref{sec:framework}, \ref{app:flywheel} \\
	Flywheel                      & key contribution       & \S\ref{sec:framework}, \ref{app:flywheel} \\
	2k valid questions + answers  & outcome                & \S\ref{sec:results}, \ref{app:genstats} \\
	Annotation tool (Stanza)      & automated step         & \ref{app:syntactic-audit} \\
	Adherence + variety           & key contribution       & \ref{app:syntactic-audit}, \S\ref{sec:results} \\
	Full semantic-axis coverage   & outcome                & \S\ref{sec:results}, \ref{app:coverage} \\
	Memory system evaluation      & automated step         & \ref{app:harness} \\
	Evaluation results            & outcome                & \ref{app:differentiation} \\
	Major differentiation on axes & key contribution       & \ref{app:differentiation} \\
	\bottomrule
	\end{tabular}
\end{table}

\begin{table}[h]
	\centering
	\caption{Generation funnel of the 100-account run.
		Retention is relative to sampled slots.
		Loss reasons are typed. The three largest per stage are shown.
		A question can carry more than one typed defect, so reason counts can exceed the questions lost.
	}
	\label{tab:funnel}
	\small
	\begin{tabular}{lrrl}
	\toprule
	Stage                          & Count            & Retention      & Dominant loss reasons                            \\
	\midrule
	Sampled specification slots    & 4{,}000          & ---            & ---                                              \\
	Drafted questions              & 3{,}905          & 0.976          & drafting omission (95)                           \\
	Valid questions                & 3{,}873          & 0.968          & unobserved binding (32)                          \\
	Retained after diversification & 3{,}630          & 0.908          & recommended duplicates (136), pattern cap (99)        \\
	Answered                       & 3{,}463          & 0.866          & answer omission (167)                            \\
	Valid answers                  & 3{,}428          & 0.857          & unsupported fact (37)                            \\
	Numeric-audit valid            & 3{,}000          & 0.750          & winner mismatch (296), count mismatch (132)      \\
	Support judged                 & 2{,}960          & 0.740          & judgment omission (40)                           \\
	Valid judgments                & 2{,}879          & 0.720          & history alias in prose (71)                      \\
	Exported                       & \textbf{2{,}218} & \textbf{0.555} & dual-judge disagreement (661)                    \\
	\midrule
	\multicolumn{4}{l}{\emph{Evaluation side (Appendix~\ref{app:results})}}           \\
	Questions in evaluation        & 2{,}218 & 0.555 & 1{,}911 answerable + 307 unanswerable            \\
	Judged cells (7 approaches)    & 15{,}526 & ---   & 13{,}377 answerable + 2{,}149 unanswerable cells \\
	\bottomrule
	\end{tabular}
\end{table}

\begin{table}[h]
	\centering
	\caption{The ten pipeline modules of Figure~\ref{fig:pipeline}: what each does, whether it is a
		deterministic check or a model call, and where it is detailed.}
	\label{tab:modules}
	\scriptsize
	\setlength{\tabcolsep}{4pt}
	\begin{tabular}{@{}l p{6.35cm} l l@{}}
	\toprule
	Module & Role & Check & Detailed in \\
	\midrule
	\texttt{sample\_specifiers} & draws one specification per slot: axis values under per-axis liberties, compatibility allowlists, and coverage-pulled weighting toward not-yet-sampled categories & deterministic & \S\ref{sec:framework}, \ref{app:grammar} \\
	\texttt{generate\_questions} & drafts one natural-language question per specification, filling open slots only with values observed in the account's history, and reports every binding it used & GPT-5.6 & \S\ref{sec:framework}, \ref{app:realization} \\
	\texttt{validate\_questions} & confirms the draft is well-formed and that every concrete value it uses occurs in the account's history; unobserved bindings become typed losses & deterministic & \S\ref{sec:framework} \\
	\texttt{diversify\_questions} & classifies the axes each question actually realizes (feeding the flywheel), drops classifier-recommended duplicates, caps repeated surface patterns run-wide, and bans closed yes/no phrasings & Claude Sonnet 4.5 & \S\ref{sec:framework}, \ref{app:realization} \\
	\texttt{generate\_answers} & derives the gold answer from the complete history and splits it into a short conclusion plus separate reasoning, with an expected evidence level & GPT-5.6 & \ref{app:gold-answers} \\
	\texttt{validate\_answers} & checks every stated fact and citation in the gold answer against exact history rows; unsupported facts become typed losses & deterministic & \ref{app:answer-validation} \\
	\texttt{audit\_numeric\_answers} & recomputes every count, superlative, and comparison claim from the complete history without a model and rejects mismatches & deterministic & \ref{app:numeric-audit} \\
	\texttt{judge\_support} & two blind judges from different model families grade whether the history supports the gold answer at the claimed evidence level & Sonnet 5 + GPT-5.6 econ. & \S\ref{sec:framework} \\
	\texttt{validate\_judgments} & enforces judge-agreement gates, types disagreements, and rejects judgments that leak history aliases into prose & deterministic & \S\ref{sec:framework} \\
	\texttt{export} & freezes one answer contract per question (question, gold conclusion, support, evidence level, pass criteria) and builds compact and evaluation-task files & deterministic & \ref{app:genstats}, \ref{app:harness} \\
	\bottomrule
	\end{tabular}
\end{table}

\section{Question specification and linguistic grounding}
\label{app:framework}

This appendix details the specification side of the construction flow (Figure~\ref{fig:benchmark-flow}, Appendix~\ref{app:overview}).
It covers the semantic axes and grammar, when a question is answerable, and how semantics become language.

\subsection{Semantic axes and question grammar}
\label{app:grammar}

Every atomic question is an instance of one specification over the five semantic axes, asked about one account.
The \emph{predicate} is the claim relation.
The \emph{target} is the entity or attribute the claim is about.
The \emph{ordering condition} says which observations qualify, such as one meal period or one cuisine.
The \emph{memory demand} is the operation needed to answer: retrieve, aggregate, compare, connect, temporal, infer, or assess.
The \emph{memory function} acts as a type parameter over the other four axes.
An episodic draw restricts predicates to event-identifying relations, while a semantic (profile) draw admits aggregate and dispositional claims.
Grounding then binds every open value to the account's own history, for example the specific cuisine, item, or merchant that an ordering condition or target names, or a time window.
The demand and condition axes mirror query-algebra operations (filtering, grouping, aggregation, ordering \citep{w3c2013sparql}) and interval-based temporal reasoning \citep{allen1983temporal}.
The specific registries (42 predicates, 82 targets, 9 ordering conditions) are product-specific design choices.
They are versioned and carry provenance metadata in the spirit of PROV \citep{w3c2013provo} and datasheets \citep{gebru2021datasheets}.

Two memory functions from the fuller design space, persistent instructions and prospective intentions, are disabled because retained order-history fields cannot ground them.
This follows a framework rule: a question family whose evidence cannot exist in the data must be absent from the benchmark, not simulated.

Compatibility is evaluated in a fixed rule order: the predicate constrains the target, and the target constrains the ordering condition.
A rejected draw is therefore attributable to exactly one rule.
A walked example: a specification samples memory function \emph{semantic}, demand \emph{aggregate}, predicate \texttt{reorders}, target \texttt{dish}, and ordering condition \emph{meal period}.
The predicate rule admits \texttt{dish} for \texttt{reorders}, because an account can reorder a dish.
The target rule admits meal-period conditioning.
Grounding then fills the open slots from the account's history.
The result is a question of the form ``Which dish does the account reorder most often at breakfast?'' Each rule restricts the later draw to an allowlist, so an incompatible pair such as \texttt{reorders} with \texttt{spice\_level} is never drawn.

\subsection{Representative exported contracts}
\label{app:contract-examples}

Table~\ref{tab:contract-examples} shows five contracts selected from the frozen 100-account export used throughout this paper, in the format of the public examples of Table~\ref{tab:dhrd-contract-examples} (main text, \S\ref{sec:framework}).
They span five memory demands and all three evidence regimes.
To preserve the paper's privacy boundary, account-derived cuisines, dish types, sauces, and conclusions are replaced by type-preserving aliases.
The sampled axes, question structure, answerability decision, and evidence level come from the real exported records.

\begin{table}[h]
	\centering
	\caption{Representative exported contracts from the primary private run.
		The sampled specification lists memory function, memory demand, predicate, target, and ordering condition, in that order.
		``Free $\rightarrow$ retrieve'' marks an unconstrained demand that the classification flywheel mapped to retrieval.
		Account-derived values and conclusions are replaced by type-preserving aliases.
	}
	\label{tab:contract-examples}
	\scriptsize
	\setlength{\tabcolsep}{3pt}
	\begin{tabular}{@{}p{0.5cm}p{3.6cm}p{5.5cm}p{2.5cm}@{}}
	\toprule
	ID                                                                        & Sampled specification & De-identified question & Gold contract \\
	\midrule
	E1                                                                        &
	\texttt{semantic; aggregate; consistently\_selects; dietary\_basis; free} &
	Which dietary pattern did my ordered items most consistently fit?         &
	Pattern~A.
	Significant evidence.
	\\ E2 & \texttt{semantic; compare; orders; cuisine; store\_type} & When ordering from restaurants, which cuisine do I order more often, Cuisine~A or Cuisine~B? & Cuisine~A.
	Significant evidence.
	\\ E3 & \texttt{episodic; free $\rightarrow$ retrieve; orders; dish\_type; meal\_period} & What dish type did I order most recently at dinner? & Dish type~A.
	Some evidence.
	\\ E4 & \texttt{semantic; infer; tolerates; sauce\_type; cuisine} & When ordering Cuisine~C food, what sauce type do I tolerate without repeatedly seeking it out? & Sauce~A.
	Some evidence.
	\\ E5 & \texttt{semantic; assess; omits; utensil\_selection; meal\_period} & How consistently did I explicitly decline utensils when ordering dinner? & Abstain.
	No evidence.
	\\ \bottomrule\end{tabular} \end{table}

E1 aggregates item-level observations into a dietary pattern, while E2 compares the frequencies of two cuisines within the restaurant condition.
E3 retrieves the type of dish in one temporally selected dinner event.
Its memory demand was left free by the sampler and independently realized as retrieval.
E4 permits only a qualified inference from sparse sauce evidence rather than a broad preference claim.
E5 has no positive conclusion: because the retained dinner evidence never records an explicit utensil decision, the contract requires abstention.
Together the examples show that the same export format represents aggregate tendencies, comparisons, event recall, calibrated inference, and absence of evidence.

The examples also expose the evaluator boundary.
Candidate generation receives the question and one approach's exported content, but never the gold conclusion, expected evidence level, supporting reasoning, or pass criteria.
Those fields enter only after candidate generation, when the frozen contract is graded.

\subsection{Evidence regimes and answerability}
\label{app:answerability}

Answerability is a relation between the question, the account history, the permitted evidence, and the inference policy, not a property of the question alone.
Each evaluation case is classified by the least interpretive derivation that produces its answer.
An \emph{observable} answer appears directly in retained evidence.
A \emph{computable} answer comes from a deterministic operation.
An \emph{inferable} answer rests on a declared inference policy that supports a qualified claim.
An \emph{unanswerable} case has no permitted derivation.
The same semantic question should recur across contrasting evidence regimes: none, sparse, sufficient-and-consistent, mixed, conflicting, local-only, and stale.
A model then cannot infer the expected confidence from wording alone.
This is the contrast-set logic \citep{gardner2020contrast} applied to evidence rather than to input perturbation.
Calibration is evaluated in both directions: unsupported certainty and unnecessary hedging are both errors \citep{guo2017calibration,geifman2017selective}, and exact evidence-level matching records this distinction.
The three contract evidence levels are operationalized by independent-delivery count.
\emph{No} evidence means zero relevant delivery events support the conclusion.
\emph{Some} means one or two independent deliveries, or materially mixed evidence.
\emph{Significant} means at least three independent deliveries with counterevidence not overturning the conclusion.
Judges count relevant deliveries in the supplied history, not cited facts, and both the answer generator and the support judges receive this same rubric.
Exact counting over long contexts is a known weakness of LLMs.
The numeric audit recomputes count claims stated in the gold answer, but it does not recompute the delivery count behind the evidence level.
That count rests on the two judges alone, and their disagreement on it is the reason an exported question can stay out of the evaluator task file (\S\ref{sec:experiments-setup}).

The account-versus-person rule matters because commerce data makes it concrete.
Account data may reflect a household rather than a person.
A history in which every vegetarian order came from one shared-account member supports ``the account frequently orders vegetarian dishes,'' not ``the account holder is vegetarian''.
This is the ecological-inference caution \citep{robinson1950ecological}.
Answer contracts prohibit unsupported person-level claims, and the current cohort of 100 accounts keeps this trap populated.

\subsection{Linguistic realization}
\label{app:realization}

The generator fixes semantics before wording: a valid specification is sampled, evidence is bound, and only then is language rendered.
This ordering prevents fluent-but-invalid questions and enables three validation levels borrowed from round-trip design.
\emph{Structural} agreement asks whether the realized axes match the requested slots.
The flywheel measures it at 99.6\% over the exported questions.
\emph{Semantic} equivalence asks whether two phrasings of one specification ask the same question, so that a paraphrase cannot silently change what is tested.
\emph{Denotational} agreement asks whether two readings of one question compute the same answer from the same history.
It is testable with probe histories built so that nearby readings diverge.
For example, ``highest repeat-order rate'' and ``appears in the most orders'' pick different items when a frequently bought item is rarely reordered.
The first level is measured.
The latter two are design targets for the pipeline.
Today a prompt instruction alone enforces them: hold a single interpretation, and treat wording that supports materially different readings as unknown.
Diversification enforces linguistic variety in three ways.
A run-wide cap on repeated surface patterns removed 99 questions in this run, and classifier-recommended duplicate removal dropped 136.
Closed yes/no phrasings are banned in favor of open realizations.
Free-axis proposals whose names only express expected absence (``unconditioned,'' ``no condition,'' ``all orders'') are not treated as taxonomy signals.
They mark an intentionally unconstrained axis, not a missing category.
This small rule matters: without it, the flywheel's discovery channel fills with paraphrases of ``nothing''.

\subsection{Syntactic audit of the realized corpus}
\label{app:syntactic-audit}

The validation levels above rely on LLM judges.
We also label all 2{,}218 questions of the 100-account generation run with a deterministic syntactic pipeline.
This checks linguistic realization with an instrument that shares none of the judges' failure modes.
It runs Stanza \citep{qi2020stanza} tokenization, part-of-speech tagging, lemmatization, Universal Dependencies parsing \citep{nivre2020universal}, and named-entity recognition locally over the exported question text.
From each parse we derive twenty interpretable labels: interrogative type, root (main-predicate) lemma, the wh-attached focus noun, core-argument lemmas, markers for negation, comparison, superlatives, and temporal or frequency reference, entity types, and structural-complexity measures.
The labels first describe the corpus plainly.
Question length, parse depth, subordinate clauses, temporal and comparative marking, and gold-answer length are reported in Table~\ref{tab:dhrd-syntax} (\S\ref{sec:results}), where the private run stands alongside the public runs.
No closed yes/no phrasing survives to export.
We quantify each label's association with the five sampled semantic axes by Cram\'er's~$V$ \citep{cramer1946mathematical} with the bias correction of \citet{bergsma2013bias}.
The statistic is computed over the questions on which each axis was sampled (Table~\ref{tab:syntactic-audit}).
The correction matters because the lemma-valued labels enter the contingency tables at full cardinality, where the uncorrected estimator is inflated by sparsity.

\begin{table}[h]
	\centering
	\caption{Association between parser-derived question labels and the sampled semantic
		axes (Cram\'er's~$V$, where $0$ means independent), for the eleven labels with the highest mean
		association over the 100-account generation run, using the bias-corrected
		estimator of \citet{bergsma2013bias}. $V$ is computed over questions whose
		label value is resolved.
		``Unres.
		''\ reports the share of questions excluded as
		unresolved (e.g., no direct object, or a wh-word that attaches to no noun), so sparse
		labels are associations among the questions that realize the construction.}
	\label{tab:syntactic-audit}
	\small
	\begin{tabular}{lccccccc}
	\hline
	Derived label      & Mean & Unres. & Demand & Function & Ordering & Predicate & Target \\
	\hline
	Root lemma         & 0.46 & 0\%    & 0.51   & 0.62     & 0.15     & 0.69      & 0.35   \\
	Object lemma       & 0.43 & 29\%   & 0.24   & 0.40     & 0.43     & 0.49      & 0.60   \\
	Focus noun         & 0.41 & 45\%   & 0.24   & 0.35     & 0.26     & 0.47      & 0.71   \\
	Oblique lemma      & 0.37 & 25\%   & 0.33   & 0.51     & 0.36     & 0.38      & 0.25   \\
	Temporal marking   & 0.35 & 0\%    & 0.65   & 0.27     & 0.15     & 0.41      & 0.29   \\
	Subject lemma      & 0.31 & 1\%    & 0.28   & 0.46     & 0.10     & 0.33      & 0.40   \\
	Interrogative type & 0.31 & 0\%    & 0.21   & 0.30     & 0.16     & 0.45      & 0.45   \\
	How-subtype        & 0.30 & 82\%   & 0.31   & 0.34     & 0.00     & 0.53      & 0.32   \\
	Frequency marking  & 0.27 & 0\%    & 0.16   & 0.46     & 0.00     & 0.45      & 0.27   \\
	Negation           & 0.27 & 0\%    & 0.09   & 0.06     & 0.04     & 0.78      & 0.37   \\
	Superlative        & 0.26 & 0\%    & 0.29   & 0.31     & 0.07     & 0.39      & 0.23   \\
	\hline
	\end{tabular}
\end{table}

The audit yields three findings.
First, the sampled semantics control surface form.
The requested predicate is realized as the question's main verb ($V=0.69$).
Negated phrasings occur almost only under predicates that assert something is left out, such as \texttt{omits}, \texttt{removes}, and \texttt{avoids} ($V=0.78$).
Time expressions concentrate in questions whose memory demand is \texttt{temporal}, the demand category for questions about when or in what order events happened ($V=0.65$).
Named-entity types track the ordering condition ($V=0.57$): cuisine conditions surface as demonyms and location conditions as geopolitical entities.
The target concept appears verbatim in $90.5\%$ of target-bearing questions, predominantly in grammatical focus positions (object, compound, or subject).
Per-axis requested-versus-realized status is carried over from the flywheel's LLM-judged classification (\S\ref{sec:framework}).
It is \emph{matched} on $98.1\%$ to $100\%$ of requested values, with at most two undecided judgments per axis.
The parser-based associations above thus confirm that LLM-judged structural agreement with a deterministic, LLM-free measurement.
Second, the axes are coupled as sampled.
The predicate strongly determines the memory function ($V=0.67$) and correlates with the target ($V=0.52$).
The episodic memory function is never co-sampled with a memory demand: the function is \emph{semantic} on all $342$ questions that carry both axes.
The five axes therefore span fewer effective degrees of freedom than their count suggests.
Third, the corpus consists only of open wh-questions (\emph{what} $33\%$, \emph{which} $28\%$, \emph{when} $19\%$, \emph{how} $18\%$, \emph{where} $2\%$), with zero polar realizations.
This confirms that the yes/no ban of the diversification stage holds.
Negation ($3\%$), comparatives ($5\%$), and conditionals ($1\%$) remain rare, marking concrete headroom for exclusion-, comparison-, and hypothetical-framed question families.

\section{Answer generation and verification}
\label{app:answers}

This appendix covers the answer side of the pipeline.
It explains how gold answers are derived from the history, how they are validated, and the deterministic audit that rechecks their numeric claims.

\subsection{Gold-answer contracts and labels}
\label{app:gold-answers}

\textbf{Answer-contract separation.}
Mixing conclusions with reasoning in gold answers made verdicts inconsistent.
One identical answer text passed under four memory approaches and failed under the fifth with the same contract hash.
It also rewarded vague answers: a right conclusion with no numbers passed, while a right conclusion with approximate numbers failed.
Splitting gold answers into a short conclusion plus separate reasoning dropped multi-sentence answers from 15.7\% to 1.0\%.
The numeric working moved into the reasoning field (digit rate 12.3\% $\rightarrow$ 36.2\%) instead of being lost.

\textbf{Label-blind evidence classification.}
The drafter's early no-evidence guess is not trusted as a final label.
In one affected run, 104 of 190 compact records kept the draft \texttt{no\_evidence} kind, while 87 of those had a concrete supported answer.
The final question kind is now derived after support judging from the answer shape and judge verdicts.
A live canary (one account, 372 deliveries, 911 items, 24 normalized fields) validates the classification path end-to-end.

\subsection{Answer validation}
\label{app:answer-validation}

Every fact and citation in a gold answer is checked deterministically against exact history rows.
The answer stage returns structured output under a fixed JSON schema, and each supporting fact names the delivery row and item row it cites by their identifiers.
The check matches those identifiers against the history and never parses prose.
An answer whose stated support does not match the rows it cites is rejected as an unsupported fact.
This is the dominant loss reason of this stage (37 answers in the 100-account run, Table~\ref{tab:funnel}).

\subsection{Deterministic numeric audit}
\label{app:numeric-audit}

An LLM-free audit stage recomputes every count, superlative, and comparison claim from the complete history.
It detects a recountable claim from the question wording and the realized memory-demand label.
It then parses the count, winner, or comparison that the gold answer states and recomputes it under pinned metric conventions.
A claim that maps onto no recomputable metric is marked unverified and forwarded to the judges.
In this run it rejected 428 questions (296 winner mismatches, 132 count mismatches) that had passed every model-based validator.
This is the strongest single argument for pairing judges with deterministic checks.
Judge families and biases are a known risk \citep{zheng2023mtbench,liu2023geval,koo2024biases,panickssery2024selfpreference}.
PACEShop \citep{lyu2026paceshop} evaluates pointwise judges through controlled persona, cross-component, grounding, and localization defects and a structured diagnostic output contract.
That protocol diagnoses a supplied shopping response.
Our blind support judges instead decide whether a generated question and authored answer are supported by the complete account history, and disagreements block export.
Exact checks, blind dual judging, and model adjudication of disputed records are the mitigations used here.
A stratified human audit of axis and answerability labels remains open.

\section{Evaluation harness}
\label{app:harness}

The evaluation side is a standalone runner, separate from generation.
Its contract has four stages.
\textbf{(1)~Task freezing.}
The generation pipeline exports one frozen contract per task: question, gold conclusion, gold support, expected evidence level, explicit answer- and support-pass criteria, and an abstention policy.
Contracts are frozen before any memory approach is graded, so every approach faces byte-identical tasks.
\textbf{(2)~Candidate generation.}
An adapter stage answers each question from one exported content file per approach, or, for the SQL agent control, from read-only queries against the raw history (\S\ref{sec:experiments-setup}).
Tasks are projected down to task ID, pseudonymous account ID, and question text \emph{before} any prompt is built.
Gold-contract fields therefore can never leak into an adapter prompt.
The account ID selects the content but is never rendered.
Environment-specific exporters produce the content files out of band and fail closed.
Source loading rejects any nested raw identifier field before a model call.
Legacy or cross-approach content wrappers are rejected, not relabeled.
Empty exported content aborts candidate generation as a source-availability failure instead of being scored as abstention.
A consumer-scope export covers the whole account, so an empty export signals a failed export and not a judgment that nothing is relevant.
A per-question retrieval export may legitimately return nothing for one question, and that case proceeds to answering.
A shared answer model (GPT-5.6) produces, for every task, a candidate answer, a candidate evidence level, and separate free-text support.
\textbf{(3)~Judging.}
A grading judge (Claude Sonnet~4.5) scores answer correctness against the pass criteria \emph{blind} to the candidate's support.
It scores the evidence level as exact-match and separately checks support consistency.
Typed failure codes record the reason for an incorrect answer or evidence level.
\textbf{(4)~Reporting.}
Per-request latency, token, and cost ledgers are persisted alongside verdicts.
Manifests label every artifact a component diagnostic rather than a system score (persisted as \texttt{system\_score\_valid: false}).
If a memory approach cannot receive a question at all, an automatic failure is recorded rather than a skip.

\textbf{Reported metrics.}
For answerable questions the harness reports \emph{answer accuracy}.
For unanswerable questions it reports the \emph{correct-abstention rate}.
Evidence-level accuracy, full-pass rate, typed failure codes, paired win/loss counts against the raw-history baseline, oracle rate, and universal failures are partitioned by the same two classes.
Rates and paired differences carry 95\% percentile intervals from 10{,}000 account-clustered bootstrap resamples.
Paired comparisons use an exact account-cluster sign-flip test.
Holm adjustment controls familywise error across the six archive-wide comparisons per class and, separately, across all displayed axis-slice comparisons per class.
Balanced accuracy (the unweighted mean of answerable-question accuracy and unanswerable-question correct abstention) is the only cross-class summary.
Per-request latency, token, and cost telemetry remain class-agnostic operational measures.
Support consistency is tracked as a separate non-scoring diagnostic.

\textbf{Columns of Table~\ref{tab:casestudy}.}
``Answer'' is accuracy on the answerable questions of that panel, and ``Abstain'' is correct abstention on its unanswerable questions.
``Reviewed'' is accuracy on the \psRevN{} answerable questions of the hand-reviewed DHRD subset (\S\ref{sec:experiments-setup}), which exists for that panel only and is too small for a useful interval.
Scores are percentages, and brackets are account-clustered 95\% bootstrap intervals.
``$\geq$4 axes'' is answerable accuracy on the questions whose specification constrained four or more semantic axes (\csComplexN{} private, \psComplexN{} public).
``Temporal'' and ``Aggregate'' are answerable accuracy on the temporal and aggregate memory-demand questions (\csTemporalN{} and \csAggregateN{} private, \psTemporalN{} and \psAggregateN{} public).
``Store'' is the median memory text per account in characters, which the private snapshots do not export.
``Context'' is the median adapter prompt tokens per question, and ``Latency'' is the median adapter answering time in seconds.
Both describe that panel's shared reader, not production serving.
Context length is not equalized across configurations, so part of an accuracy gap may reflect the reader's long-context limits rather than the stored information alone.
``Unique'' counts answerable questions that only this configuration answered correctly within its panel.
``Wins'' counts the displayed axis-value slices on which it has the highest point accuracy (\csSliceCount{} private slices in Appendix~\ref{app:differentiation}, \psSliceCount{} public slices in Appendix~\ref{app:publicsystems}).
Wins use no significance test, and a tie counts for each tied configuration.

\textbf{Answerability as a two-class evaluation.}
We call questions with significant or some supporting evidence \emph{answerable} and questions with no supporting evidence \emph{unanswerable}.
These correspond to positive and negative classes only in the sense of answerability.
The label says whether the retained history contains sufficient evidence, not whether a candidate response is correct.
On the answerable (positive) class, a wrong answer and an unwarranted abstention both count against answer accuracy.
The harness's typed failure codes keep them distinguishable.
On the unanswerable (negative) class, a correct abstention is true-negative behavior and an invented answer is a false positive.
Balanced accuracy is appropriate because the negative class is the designed minority (13.8\% of exported questions).
Pooled accuracy changes with that class ratio and can make answering and abstaining cancel each other.
We therefore use class-wise rates as the primary results and balanced accuracy only as a secondary summary.

\section{Full results on the private cohort}
\label{app:results}

\subsection{Generation statistics}
\label{app:genstats}

This subsection reports three measurements that Table~\ref{tab:funnel} aggregates away.

\textbf{Numeric-audit outcomes.}
Of the 3{,}428 answer-valid questions, the deterministic audit verified 200 numeric claims exactly and rejected 428 (12.5\%) for mismatches.
It could not ground 845 (claims with no computable counterpart) and skipped 1{,}955 that carried no numeric claim.

\textbf{Unanswerable questions through the funnel.}
Table~\ref{tab:unanswerable-funnel} traces the drafted no-evidence label through the pipeline.
That label is a hint, not a verdict (Appendix~\ref{app:gold-answers}).
Support judging assigns the final evidence level.
Almost two thirds of the draft-unanswerable exported questions turned out to have supporting evidence, leaving the benchmark's 13.8\% negative class.
The drafted fraction varies strongly per account (5\%--90\%, median 28\%), tracking real differences in history density rather than a generation artifact.

\begin{table}[h]
	\centering
	\caption{The drafted no-evidence label through the funnel of the 100-account run.
		Support judging assigns the final label, so a draft-unanswerable question can export as answerable.
	}
	\label{tab:unanswerable-funnel}
	\small
	\begin{tabular}{lr}
	\toprule
	Stage                                               & Questions \\
	\midrule
	Drafted as unanswerable (35.9\% of drafts)          & 1{,}401   \\
	Surviving to answer generation                      & 1{,}285   \\
	Exported still carrying the drafted label           & 849       \\
	\quad of which judged answerable after all          & 542       \\
	\quad of which confirmed unanswerable after judging & 307       \\
	\bottomrule
	\end{tabular}
\end{table}

\textbf{Yield by specification tightness.}
Table~\ref{tab:yield} shows survival from sampled slot to exported question by the number of constrained axes.
Moderately constrained specifications (2--4 axes) survive best at 57--59\%, while the fully unconstrained control survives worst (32\%).
This agrees with the drift findings of Table~\ref{tab:drift} (Appendix~\ref{app:flywheel}).

\begin{table}[h]
	\centering
	\caption{Survival from sampled specification slot to exported question, by the number of constrained
		axes.}
	\label{tab:yield}
	\small
	\begin{tabular}{lrrr}
	\toprule
	Constrained axes       & Sampled & Exported & Survival \\
	\midrule
	0 (unsteered control)  & 217     & 70       & 32\%     \\
	1                      & 164     & 73       & 45\%     \\
	2                      & 780     & 445      & 57\%     \\
	3                      & 1{,}511 & 887      & 59\%     \\
	4                      & 1{,}129 & 654      & 58\%     \\
	5                      & 199     & 89       & 45\%     \\
	\bottomrule
	\end{tabular}
\end{table}

\begin{figure}[h]
	\centering
	\includegraphics[width=\linewidth]{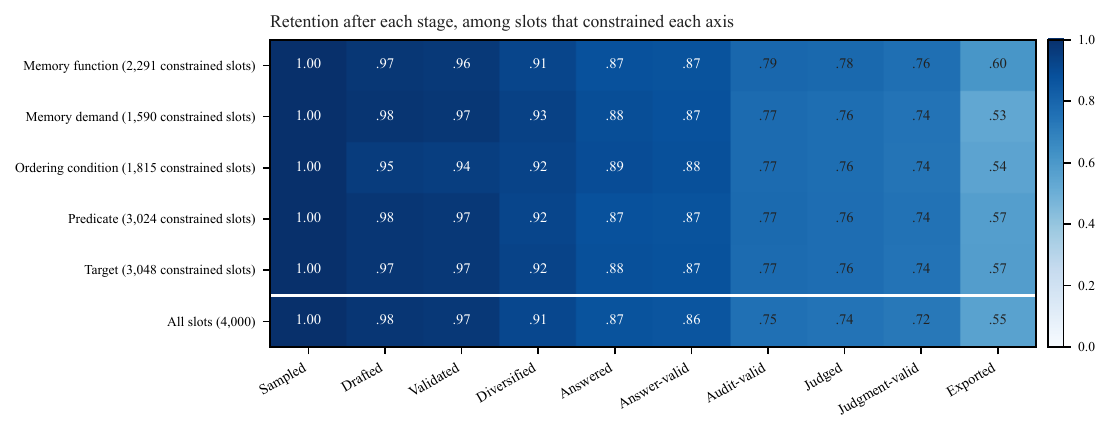}
	\caption{Retention of sampled specification slots after each pipeline stage, among the slots that constrained each axis.
		Each row label carries its denominator.
		The all-slots row is the funnel of Table~\ref{tab:funnel}.
		An axis is constrained on only part of the 4{,}000 slots, because its sampling liberty leaves it free elsewhere.
		Axis rows therefore need not track the all-slots row.
	}
	\label{fig:axis-retention}
\end{figure}

\begin{figure}[h]
	\centering
	\includegraphics[width=\linewidth]{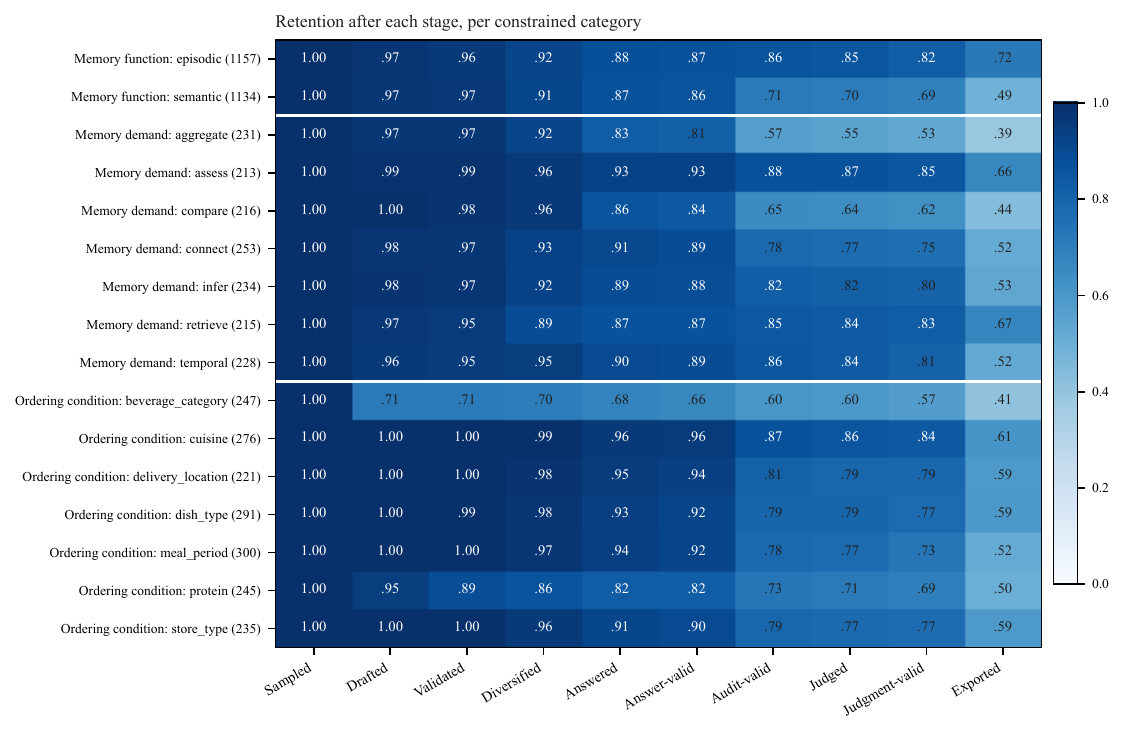}
	\caption{Stage retention per constrained category of the memory function, memory demand, and ordering-condition axes.
		The \texttt{aggregate} and \texttt{compare} demands lose most of their slots at the deterministic numeric audit.
		\texttt{beverage\_category} conditioning loses 29\% at drafting, before any gate runs.
	}
	\label{fig:axis-retention-core}
\end{figure}

\begin{figure}[h]
	\centering
	\includegraphics[width=\linewidth]{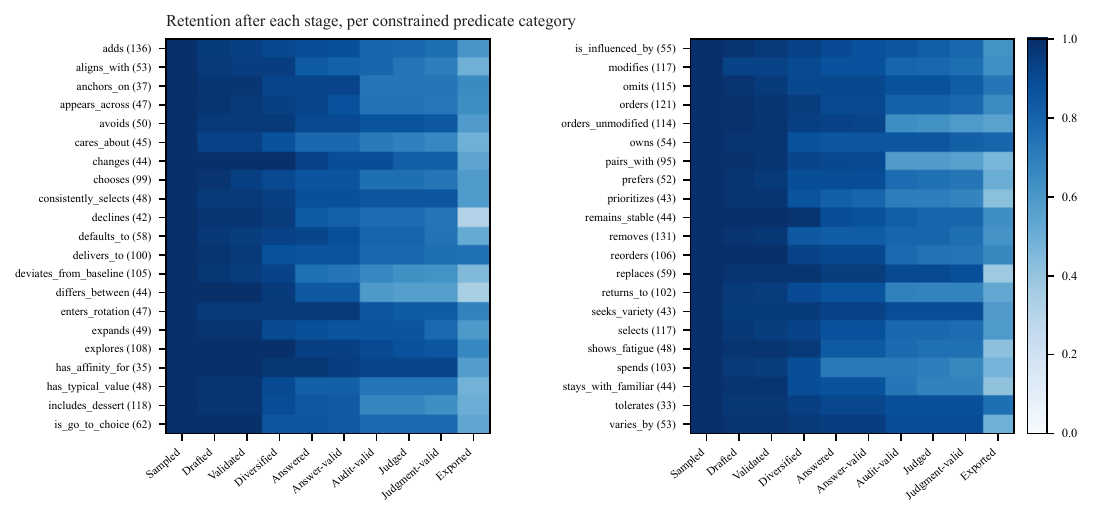}
	\caption{Stage retention per constrained predicate category, alphabetical in two column halves.
		Each label carries its sampled-slot count.
	}
	\label{fig:axis-retention-predicate}
\end{figure}

\begin{figure}[h]
	\centering
	\includegraphics[width=\linewidth]{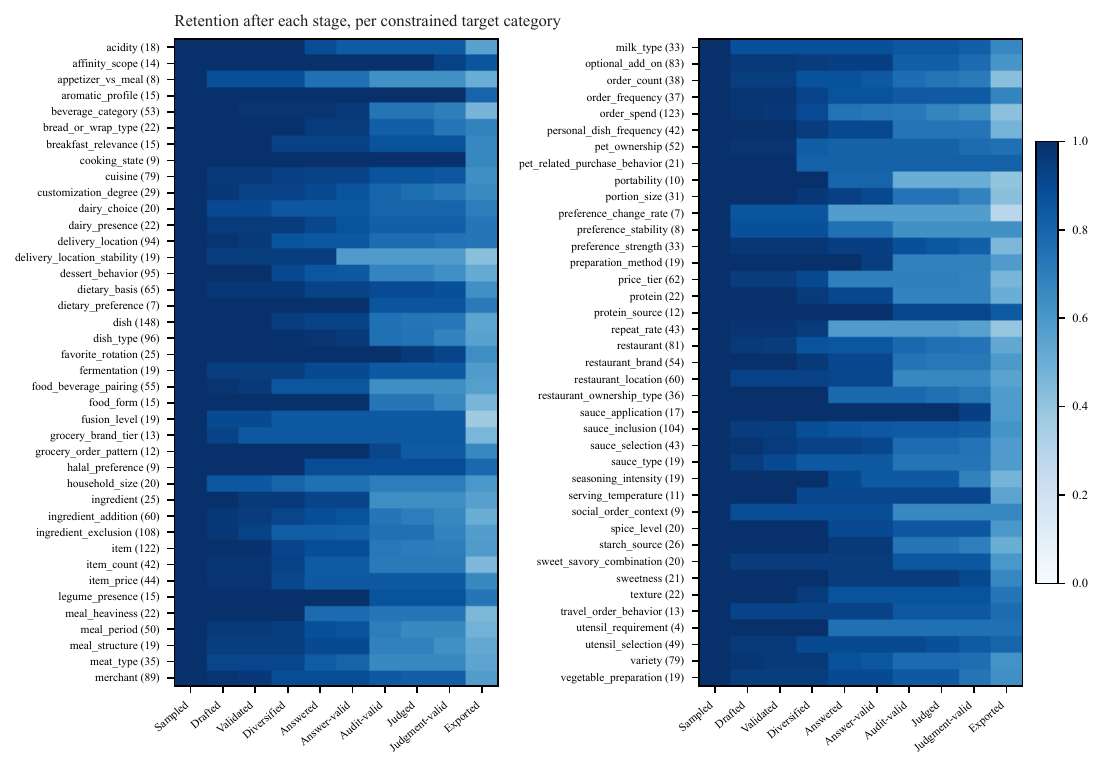}
	\caption{Stage retention per constrained target category, alphabetical in two column halves.
		Each label carries its sampled-slot count.
	}
	\label{fig:axis-retention-target}
\end{figure}

\textbf{Stage retention per axis and category.}
Figures~\ref{fig:axis-retention}--\ref{fig:axis-retention-target} refine Table~\ref{tab:yield} along the other dimension: retention of sampled slots after each pipeline stage, for the slots that constrained each axis and each category.
Attrition is close to uniform across axes through the middle stages.
The axes separate mainly at the export gate, where dual-judge disagreement costs demand-constrained slots most (0.53 retained) and function-constrained slots least (0.60).
The category view attributes losses to specific gates.
The \texttt{aggregate} and \texttt{compare} demands fall mainly at the deterministic numeric audit, and \texttt{beverage\_category} conditioning thins already at drafting.

\subsection{Classification flywheel detail}
\label{app:flywheel}

During the diversification stage, a classifier reads each drafted question and labels which value of every semantic axis the question actually expresses.
The flywheel then compares these realized labels against the values the specification requested.
This classification succeeded for every exported question, and zero were unclassifiable.
Defective classifier responses were rare and typed: 6 already-declared-missing-field and 10 duplicate-axis-classification across all 3{,}873 classified drafts.
Memory function shows zero confusions: every constrained draw realized the requested function (episodic 830/830 and semantic 552/552).
The 16 memory-demand mismatches are sparse and spread over ten adjacent requested-realized pairs (Table~\ref{tab:demand-confusions}).
A semantic mismatch is not itself a removal criterion.
A mismatched question can still be removed for an independent duplicate, non-atomicity, or repeated-pattern reason.
For retained questions, requested and realized labels persist as audit metadata and feed the suggestion engine.
Ambiguity concentrates in the axes with the largest registries: 2 target, 1 predicate, and 1 ordering-condition case, each with a written rationale.
The syntactic audit (Appendix~\ref{app:syntactic-audit}) confirms these classifications with an LLM-free instrument.
Free-draw realization pressure by category is the clearest diversity signal: Table~\ref{tab:drift} contrasts sampled with realized volume for the dominant categories.
The suggestion engine emitted 14 compatibility-rule proposals (all memory-demand adjacencies) and taxonomy-addition candidates ranked by evidence (Table~\ref{tab:suggestions}).
Several of these subsequently became real taxonomy entries (\texttt{day\_of\_week}, \texttt{day\_type}, \texttt{selected\_option}), closing the loop the flywheel was designed for.
Proposals such as \texttt{all\_orders} instead confirmed the expected-absence suppression rule.

\begin{table}[h]
	\centering
	\caption{The 16 memory-demand mismatches of the 100-account run: requested category versus the category the classifier judged realized.}
	\label{tab:demand-confusions}
	\small
	\begin{tabular}{llr}
	\toprule
	Requested          & Realized           & Count \\
	\midrule
	\texttt{connect}   & \texttt{assess}    & 3     \\
	\texttt{connect}   & \texttt{compare}   & 2     \\
	\texttt{connect}   & \texttt{aggregate} & 1     \\
	\texttt{connect}   & \texttt{temporal}  & 1     \\
	\texttt{aggregate} & \texttt{compare}   & 2     \\
	\texttt{aggregate} & \texttt{temporal}  & 1     \\
	\texttt{retrieve}  & \texttt{aggregate} & 2     \\
	\texttt{assess}    & \texttt{temporal}  & 2     \\
	\texttt{compare}   & \texttt{assess}    & 1     \\
	\texttt{infer}     & \texttt{aggregate} & 1     \\
	\bottomrule
	\end{tabular}
\end{table}

\begin{table}[h]
	\centering
	\caption{Taxonomy-addition candidates emitted by the suggestion engine on the 100-account run, ranked by the number of supporting observations.}
	\label{tab:suggestions}
	\small
	\begin{tabular}{lr}
	\toprule
	Candidate                    & Evidence \\
	\midrule
	\texttt{specific\_item}      & 30       \\
	\texttt{has\_characteristic} & 22       \\
	\texttt{all\_orders}         & 15       \\
	\texttt{specific\_date}      & 15       \\
	\texttt{has\_attribute}      & 14       \\
	\texttt{exhibits}            & 11       \\
	\texttt{day\_of\_week}       & 9        \\
	\bottomrule
	\end{tabular}
\end{table}

\begin{table}[h]
	\centering
	\caption{Free-draw drift on the 100-account run: categories that absorb most of the volume when axes are
		left unconstrained.
		Constrained draws hold near parity (\S\ref{sec:results}).
		Free draws collapse toward retrieval, aggregation, and semantic recall.
	}
	\label{tab:drift}
	\small
	\begin{tabular}{llrrr}
	\toprule
	Axis            & Category  & Sampled & Realized & From free draws \\
	\midrule
	memory demand   & retrieve  & 215     & 1{,}197  & 995             \\
	memory demand   & aggregate & 231     & 905      & 678             \\
	memory demand   & temporal  & 228     & 452      & 218             \\
	memory function & semantic  & 1{,}134 & 2{,}681  & 1{,}586         \\
	memory function & episodic  & 1{,}157 & 1{,}192  & 82              \\
	predicate       & orders    & 121     & 418      & 301             \\
	target          & item      & 122     & 340      & 217             \\
	\bottomrule
	\end{tabular}
\end{table}

\begin{figure}[t]
	\centering
	\includegraphics[width=\linewidth]{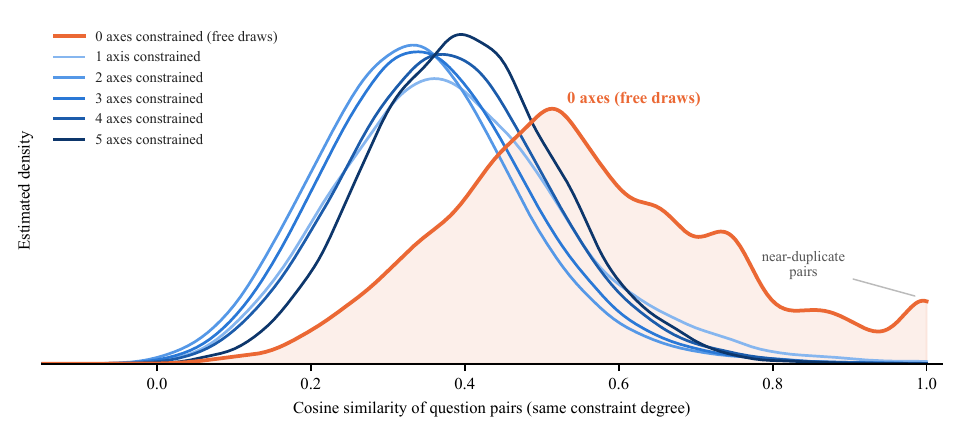}
	\caption{Unconstrained sampling collapses in embedding space on the private cohort.
		Kernel density of pairwise cosine similarity (all-MiniLM-L6-v2, \citealp{wang2020minilm,reimers2019sentence}) between drafted questions with the same number of constrained axes, over all 3{,}905 drafts of the 100-account run.
		Similarity is measured on drafts, before diversification removes near-duplicates.
		Table~\ref{tab:runs} reports the exported corpus.
		Free draws (0 axes) are the least diverse population.
		Their distribution sits far right of every constrained regime, with a heavy high-similarity tail and a mode at ${\sim}1.0$ from near-duplicate drafts.
		Constraining even a single axis removes most of the collapse.
		Similarity rises mildly again at full specification as cells become templated (per-degree means in Table~\ref{tab:dhrd-aps}, category-level drift in Table~\ref{tab:drift}).
	}
	\label{fig:collapse}
\end{figure}

Figure~\ref{fig:collapse} confirms the same collapse at the surface level of the drafted questions themselves, independent of the reviewer's taxonomy.
The free-draw control is the most self-similar population by a wide margin, and moderate constraint (two to three axes) yields the most diverse drafts.
The same ordering persists after diversification removes near-duplicates from the exported questions (Table~\ref{tab:dhrd-summary}).
Free draws remain the most self-similar population.
Two constrained axes give the lowest mean similarity, which rises again at full specification.

\begin{figure}[h]
	\centering
	\includegraphics[width=\linewidth]{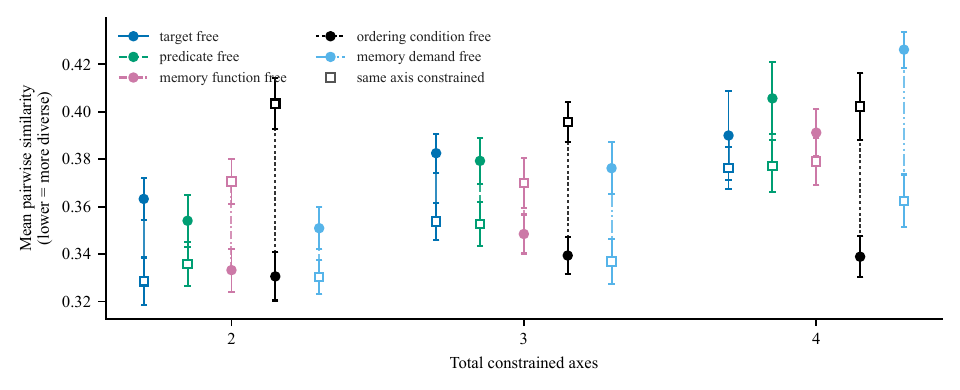}
	\caption{Marginal diversity effect of each semantic axis at fixed specification depth: mean pairwise
		cosine similarity (all-MiniLM-L6-v2, equal-size bootstrap resamples, $\pm 1$ sd, lower = more
		diverse) among degree-$k$ drafts that leave the axis free (filled dot) versus those that constrain
		it (open square), for $k \in \{2,3,4\}$.
		Holding the number of constrained axes fixed separates \emph{which} axis is free from \emph{how many} axes are free.
		This is necessary because axis freedoms travel together (an episodic memory function, for example, always leaves memory demand free).
		Degree 1 is omitted: two axes lack a ${\ge}30$-question constrained cell there.
	}
	\label{fig:axis-effect}
\end{figure}

Figure~\ref{fig:axis-effect} decomposes the collapse by axis.
The axes contribute very unequally, in a way their surface realization does not predict.
The syntactic audit (Appendix~\ref{app:syntactic-audit}) finds the predicate and the memory demand almost equally strongly realized in the text (main-verb association $V{=}0.69$ versus temporal-expression association $V{=}0.65$).
Yet their marginal effect on corpus diversity differs sharply.
Leaving memory demand free is the costliest freedom of any axis.
The cost grows with specification depth: $+0.021$, $+0.039$, and $+0.064$ mean pairwise similarity at two, three, and four constrained axes.
The predicate's penalty stays small and roughly flat ($+0.018$ to $+0.028$).
Given the predicate and target but not the memory demand, drafts converge on the same few demand patterns.
Given everything except the predicate, they still vary.
Part of the memory-demand gap is compositional.
Demand-free cells are predominantly episodic, and episodic drafts are more self-similar ($0.466$ versus $0.407$ for semantic drafts within the degree-4 demand-free group).
The gap survives this split, and the compositional pathway is itself a consequence of leaving the axis free.
The ordering condition runs the other way at every degree: constraining it \emph{raises} mean pairwise similarity by ${\sim}0.06$.
Its values are surface-visible qualifiers such as a cuisine or a time window, so specifying one templates the phrasing instead of diversifying the intent.
For a fixed number of constrained axes, constraining the memory demand helps diversity most, constraining the predicate changes little, and constraining the ordering condition reduces diversity.

\begin{figure}[h]
	\centering
	\includegraphics[width=\linewidth]{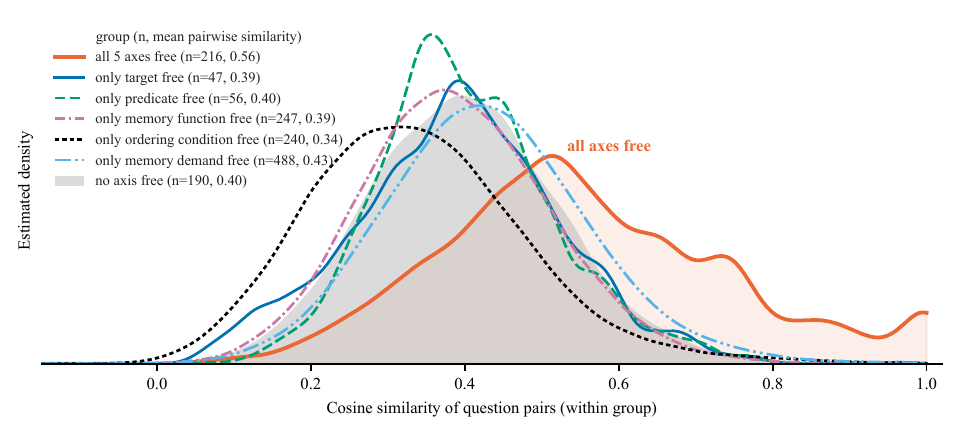}
	\caption{Distributional view of Figure~\ref{fig:axis-effect} at four constrained axes: kernel densities
		of within-group pairwise cosine similarity for drafts with exactly one axis free, one curve per
		free axis, bracketed by the two extreme populations: all five axes free (the free-draw control,
		orange, filled) and no axis free (fully specified, grey shaded area).
		The legend reports group size and mean pairwise similarity (equal-size bootstrap resamples, lower = more diverse).
	}
	\label{fig:axis-kde}
\end{figure}

Figure~\ref{fig:axis-kde} shows the full distributions behind those means at the depth where every single-freedom cell is populated, bracketed by the two extremes.
It adds two observations a mean cannot carry.
First, the free-draw collapse is an effect of \emph{joint} freedom, not the sum of per-axis freedoms.
Even the least diverse single-freedom group (memory demand free, $0.429$) is a unimodal distribution with no mass near $1.0$.
The all-free control ($0.562$) carries the heavy high-similarity shoulder and the near-duplicate mode.
The costliest single freedom adds $+0.03$ over full specification.
All five together add $+0.17$ and a qualitatively different tail.
Second, full specification is not the diversity optimum.
The fully specified population ($0.397$) sits visibly to the right of the ordering-condition-free group ($0.336$), because pinning the last surface-visible qualifier templates the phrasing.
The mild rise from three to five constrained axes in Figure~\ref{fig:collapse} is the same effect.
Diversity therefore does not increase monotonically with the number of constraints.
It depends on which axes stay free, and one well-chosen free axis gives more diversity than none.

Entropy states the collapse in a unit that is easier to picture: a count of questions rather than an average similarity.
The Vendi score \citep{friedman2023vendi} is such an entropy measure.
For a sample of drafts it answers ``after merging near-duplicates, how many different questions are left?'' Forty near-identical drafts count as roughly one, and 40 unrelated drafts count as roughly forty.
By this count, 40 free draws contain only $5.7$ different questions, while 40 constrained drafts contain $12.5$--$15.2$ at every constraint degree.
The exported corpus keeps the gap: \dhPrivateExportVendiFree{} against \dhPrivateExportVendiMin{}--\dhPrivateExportVendiMax{} (Table~\ref{tab:dhrd-summary}).
Export-stage APS and Vendi use equal-size subsamples of \dhExportApsSubsample{} and \dhExportVendiSubsample{} exported questions, with \dhExportResamples{} resamples each.
Unconstrained drafting spends most of its budget re-asking the same few questions, and constraining even one axis more than doubles the yield.
The gap is much starker in this unit than in the similarity averages ($0.56$ versus $0.34$--$0.40$).
The count is not just the average in disguise (Spearman $-0.92$ across the sixteen groups measured).
The count also explains the mild right rise in Figure~\ref{fig:collapse}.
As more axes are constrained, drafts use a wider vocabulary (3-gram entropy keeps rising).
Yet they ask fewer different questions ($15.2$ down to $13.0$ after two constrained axes).
Fully specified drafts \emph{sound} more varied but \emph{ask} fewer distinct things.

\subsection{Cohort-size effect on coverage}
\label{app:coverage}

A 10-account diagnostic run exported 225 of 400 slots (56.3\%), of which 195 became evaluator-ready tasks after the evaluation-side gates.
It left eight target categories with zero explicit and zero realized coverage: \texttt{bread\_or\_wrap\_type}, \texttt{cooking\_state}, \texttt{dairy\_presence}, \texttt{delivery\_location\_stability}, \texttt{legume\_presence}, \texttt{portability}, \texttt{social\_order\_context}, and \texttt{starch\_source}.
One category (\texttt{spice\_level}) was reached only through free questions.
The 100-account run covers every enabled category with zero empty cells.
A coverage claim therefore needs its denominator.
The same generator, configuration, and taxonomy produce different coverage at different cohort sizes, and only a framework that enumerates its cells can report this \citep{kuhn2012combinatorial,ribeiro2020checklist}.

\subsection{Combination coverage}
\label{app:combination-coverage}

Per-axis coverage says nothing about combinations, so we report those separately, against what the compatibility rules make sampleable rather than against the nominal product space.
Section~\ref{sec:experiments-setup} reports roughly 434{,}000 possible combinations for the current registry, which has 82 targets and 9 ordering conditions.
The evaluated run used an earlier registry with 79 targets and 7 ordering conditions.
This registry defines 325{,}164 possible combinations.
The flywheel identified gaps in the evaluated registry.
Based on its results, we added \texttt{day\_of\_week}, \texttt{day\_type}, and \texttt{selected\_option} as targets.
We also added \texttt{day\_type} and \texttt{item} as ordering conditions.
The 124 compatibility rules reduce the maximally specified sampleable space to 20{,}008 combinations.
A rule can leave an axis free, as the episodic memory function does for memory demand, so such a specification is maximal with four constrained axes and counts once.
The 2{,}218 exported questions realize 706 of them (3.5\%).
Full-combination coverage is not claimed and is not reachable at this corpus size.
The corpus size is adjustable.
The run samples 40 specifications per account.
Pair and combination coverage rise with a higher per-account sampling rate or a larger cohort, at proportional generation cost.
Pairwise combinations are a different matter.
The exported corpus realizes 80.5\% of the sampleable axis-value pairs, and target $\times$ ordering condition (the two largest registries) is the weakest pair (Table~\ref{tab:pair-coverage}).
Realized labels come from the flywheel's classification, so free draws extend reach beyond the sampleable space.
Exported questions additionally realize 85 maximal combinations that the rules never request jointly, mostly a target the rules do not allow for the realized predicate.
Every number in this paragraph is recomputed from the run's archived configuration and export by \texttt{analysis/axis\_pair\_coverage.py}, versioned with the paper source.

\begin{table}[h]
	\centering
	\caption{Pairwise combination coverage of the exported corpus: for each axis pair, the number of value
		pairs the compatibility rules allow to be sampled jointly, and how many of them at least one exported
		question realizes.}
	\label{tab:pair-coverage}
	\small
	\begin{tabular}{lrrr}
	\toprule
	Axis pair                              & Sampleable pairs & Realized & Coverage \\
	\midrule
	memory function $\times$ memory demand & 7                & 7        & 100\%    \\
	memory function $\times$ predicate     & 58               & 58       & 100\%    \\
	memory function $\times$ target        & 158              & 153      & 96.8\%   \\
	memory function $\times$ condition     & 14               & 14       & 100\%    \\
	memory demand $\times$ predicate       & 263              & 256      & 97.3\%   \\
	memory demand $\times$ target          & 553              & 406      & 73.4\%   \\
	memory demand $\times$ condition       & 49               & 49       & 100\%    \\
	predicate $\times$ target              & 522              & 403      & 77.2\%   \\
	predicate $\times$ condition           & 294              & 252      & 85.7\%   \\
	target $\times$ condition              & 424              & 288      & 67.9\%   \\
	\midrule
	total                                  & 2{,}342          & 1{,}886  & 80.5\%   \\
	\bottomrule
	\end{tabular}
\end{table}

\subsection{Memory-approach evaluation}

Seven memory approaches were evaluated: raw orders, System~A + orders, System~B + orders, System~C + orders, and standalone Systems~A, B, and~C.
Every reported number is a component diagnostic over \emph{exported snapshots} of the memory systems.
Production retrieval, ranking, tools, and the production answer agent are not exercised, and the artifacts carry an explicit no-system-score contract.
The approaches' exported contents also differ greatly in size: standalone Systems~B and~C export compact profile representations, while orders-backed approaches carry the complete order history.
That size difference is part of what is measured (whether the representation retains enough information), not a confound to remove.
Token-budget effects on the shared answer model are not separately controlled, however.

\textbf{Evaluation archive.}
The evaluator analysis uses all 2{,}218 exported questions, i.e., 15{,}526 candidate-answer cells across the seven approaches.
Excluding the 295 questions whose evidence label lacked dual-judge consensus raises each approach's answerable-question accuracy by at most 0.025 and changes no ordering.
All 295 are answerable, so the 307-question negative class carries full consensus.
The archive's manifest pins input hashes and retains an explicit no-end-to-end-score contract: the cells are component diagnostics of exported content, not production-system scores.

\subsection{Memory representations on the private cohort: retention versus calibration}
\label{sec:evaluation}

Table~\ref{tab:casestudy} shows that all memory systems with raw order history are better than the plain ones.
Paired account-level tests analyze significance (Appendix~\ref{app:differentiation}).
Separation by answerable and abstention question reveals a trade-off that one aggregate score would hide.
The ranking of systems for answerable questions is the inverse from the unanswerable question.
Systems~B and~C abstain correctly most often, because they compress more.
The configuration with the highest answerable accuracy, System~A + orders history, has the lowest correct-abstention rate.
Paired account-level tests confirm the asymmetry.
The answerable advantage of System~A + orders history over raw history is not distinguishable from zero ($p_{\mathrm{Holm}}{=}0.55$).
Its abstention deficit is significant ($p_{\mathrm{Holm}}{=}0.0043$, Appendix~\ref{app:differentiation}).
Figures~\ref{fig:heatmap} and~\ref{fig:axes} (Appendix~\ref{app:differentiation}) break down answerable accuracy by memory demand, target, and predicate.
In Figure~\ref{fig:agreement}, we can see a wide range of how many systems agree on a single request, which can be seen as an indicator for complexity.
The added columns show how much the approaches differ beyond the aggregate score.
System~A + orders history reads three times the raw context (\csCtxAOrdersK{} versus \csCtxRawK{} median prompt tokens) for an answerable gain that is not distinguishable from zero.
Systems~B and~C compress the history to at most \csCtxStandaloneMaxK{} tokens and answer in \csLatencyStandaloneMax{} seconds or less, against \csLatencyOrdersMin{} seconds or more for every orders-backed approach.
They keep only \csTemporalStandaloneRange{} of accuracy on time-ordered questions against \csAggregateStandaloneRange{} on aggregate questions, so compression removes event sequence before it removes summaries.
Accuracy also falls with specification complexity for every approach, from \csSimpleRawAns{} to \csComplexRawAns{} for the raw history.
Every approach, including the two weakest, answers some questions that no other approach answers correctly and no single approach leads on every question type.

\subsection{How the memory approaches differ: archive-wide differentiation analysis}
\label{app:differentiation}

This subsection asks how the approaches differ and what the benchmark's own structure contributes to telling them apart.
We analyze the full archive.
After the location/price-corrected candidates were re-judged, all 2{,}218 questions carry fresh judgments for all seven approaches, so no cells are excluded.
Semantic-axis labels join from the generation export for 2{,}199 of 2{,}218 questions.
Every gold answer in the archive passed the full pipeline: answer validation, the deterministic numeric audit, and dual support judging.
Humans have spot-checked exported contracts during ongoing curation, but a systematic blinded audit of gold answers is future work, so absolute rates remain component diagnostics.
Class-conditional differences are the object of interest.

\begin{table}[h]
	\centering
	\caption{Class-separated archive-wide answer metrics (all seven approaches fully judged).
		``Answer'' is accuracy on the 1{,}911 answerable questions. ``Abstain'' is correct abstention on the 307
		unanswerable questions. Brackets are account-clustered 95\% bootstrap intervals. ``Bal.'' is their unweighted mean.
		Paired columns are wins/losses against raw orders within each class.
	}
	\label{tab:complete}
	\scriptsize
	\setlength{\tabcolsep}{3pt}
	\begin{tabular}{lllrrr}
	\toprule
	Memory approach   & Answer [95\% CI]    & Abstain [95\% CI] & Bal.  & Ans. W/L & Unans. W/L \\
	\midrule
	Raw orders        & 0.665 [0.643, 0.687] & 0.616 [0.559, 0.671] & 0.640 & ---        & ---       \\
	System A + orders & 0.678 [0.653, 0.703] & 0.528 [0.470, 0.586] & 0.603 & 204/178    & 11/38     \\
	System B + orders & 0.659 [0.638, 0.682] & 0.550 [0.487, 0.613] & 0.605 & 147/157    & 15/35     \\
	System C + orders & 0.642 [0.617, 0.666] & 0.603 [0.553, 0.655] & 0.622 & 135/179    & 15/19     \\
	System A          & 0.545 [0.518, 0.571] & 0.638 [0.589, 0.687] & 0.592 & 162/390    & 33/26     \\
	System B          & 0.199 [0.176, 0.223] & 0.827 [0.784, 0.870] & 0.513 & 65/955     & 82/17     \\
	System C          & 0.146 [0.127, 0.165] & 0.889 [0.854, 0.922] & 0.518 & 46/1{,}037 & 90/6      \\
	\bottomrule
	\end{tabular}
\end{table}

\textbf{Information sufficiency separates the tiers, and abstention calibration separates the leaders.}
On answerable questions the four orders-backed approaches cluster at the top, standalone System~A sits in between, and standalone Systems~B and~C trail far behind (Table~\ref{tab:complete}).
Unanswerable questions invert the latter result: Systems~B and~C abstain correctly more often than every orders-backed approach.
System~A + orders shows the cancellation directly.
It wins more answerable comparisons against raw orders than it loses, but loses most unanswerable comparisons (the paired win/loss columns of Table~\ref{tab:complete}).
The paired answerable difference is $0.014$ (95\% CI $[-0.009,0.037]$, exact account-cluster sign-flip $p_{\mathrm{Holm}}{=}0.55$).
Its unanswerable difference is $-0.088$ ($[-0.135,-0.041]$, $p_{\mathrm{Holm}}{=}0.0043$).
After Holm correction within each six-comparison class, none of the three orders-backed approaches differs from raw history on answerable questions.
All three standalone systems are worse.
On unanswerable questions, Systems~B and~C are better than raw history, Systems~A + orders and~B + orders are worse, and standalone System~A and System~C + orders are not distinguishable from raw history.
Balanced accuracy separates the orders-backed approaches only narrowly (Table~\ref{tab:complete}).
A seven-approach oracle is a hypothetical router that answers each question with whichever of the seven approaches handles it correctly.
It is an upper bound for any combination of them.
This oracle answers 84.0\% of answerable questions and abstains correctly on 93.8\% of unanswerable ones.
The remaining 306 answerable and 19 unanswerable questions are universal failures that defeat all seven approaches.
Roughly one in six answerable questions is answered correctly by some approach but not by the leader.
Failures therefore overlap little.
Part of the gap reflects how the standalone systems are built, not complementarity among peers.
The 306 answerable universal failures show the benchmark is not saturated even under best-case routing.
They are also the natural priority slice for a human audit of gold answers.
A question that some approach answers correctly corroborates its gold answer.
A universal failure does not separate a hard question from a defective gold answer.

\begin{figure}[t]
	\centering
	\includegraphics[width=\linewidth]{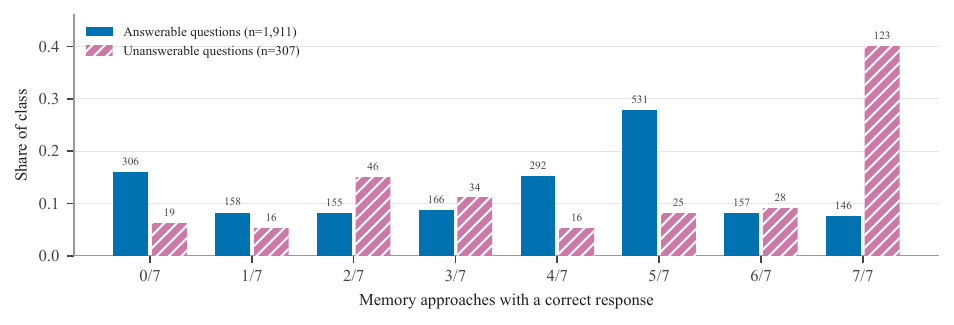}
	\caption{Questions by the number of memory approaches with a correct response, per question class.
		Every value from 0 of 7 to 7 of 7 occurs in both classes.
		306 answerable questions defeat every approach, and 146 are answered by all seven.
		The count reflects both question difficulty and each approach's information sufficiency, since standalone Systems~B and~C fail most answerable questions by construction.
		The histogram therefore shows the benchmark's difficulty spread, not a pure item-difficulty scale.
	}
	\label{fig:agreement}
\end{figure}

\textbf{Difficulty spread (Figure~\ref{fig:agreement}).}
For each question we count how many of the seven approaches produce a correct response.
Every count from 0 of 7 to 7 of 7 is populated in both classes.
The benchmark therefore contains questions at every level of difficulty and does not cluster at trivially easy or uniformly impossible ones.
This is the per-question evidence behind the complexity component of \S\ref{sec:framework}.
On answerable questions the distribution peaks at 5 of 7 correct (27.8\% of the class), the four orders-backed approaches plus standalone System~A.
On unanswerable questions it peaks at 7 of 7 (40.1\%), where every approach abstains correctly.

\begin{figure}[t]
	\centering
	\includegraphics[width=\linewidth]{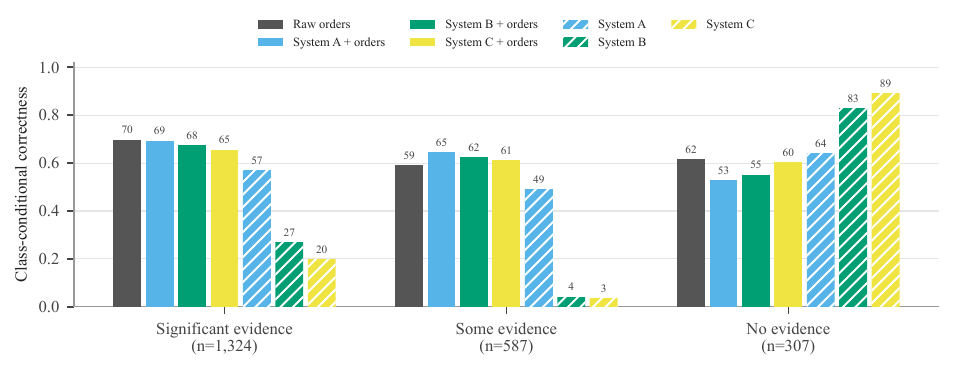}
	\caption{Class-conditional correctness by expected evidence regime (fully judged archive, $n{=}2{,}218$).
		The significant- and some-evidence bars are answerable-question accuracy.
		The no-evidence bar is the unanswerable-question correct-abstention rate, with a separate denominator printed for every regime.
		The evidence axis is what distinguishes the approaches.
		Standalone Systems~B and~C nearly zero out on some-evidence questions yet lead on unanswerable questions.
		They lead not because they judge evidence well but because they lack the information to be tempted.
		Richer context inverts the pattern: System~A + orders is strongest on answerable questions and weakest at abstaining.
	}
	\label{fig:evidence}
\end{figure}

\textbf{Evidence regimes are the benchmark's sharpest discriminator (Figure~\ref{fig:evidence}).}
On significant-evidence questions the orders-backed approaches cluster at 0.65--0.70 while standalone Systems~B and~C reach 0.20--0.27.
On \emph{some-evidence} questions (sparse support, the regime a persistent memory should cover), Systems~B and~C collapse to 0.03--0.04, the single largest separation in the benchmark.
Their standalone representations retain dominant patterns but lose the marginal observations that sparse questions require.
The unanswerable questions then invert the ranking.
Systems~B and~C abstain best because their context contains nothing to over-read.
The richest context (System~A + orders) abstains correctly least often (Table~\ref{tab:complete}).
Neither number is good on its own.
The benchmark exposes the trade-off instead of rewarding one side of it.

\begin{figure}[t]
	\centering
	\includegraphics[width=\linewidth]{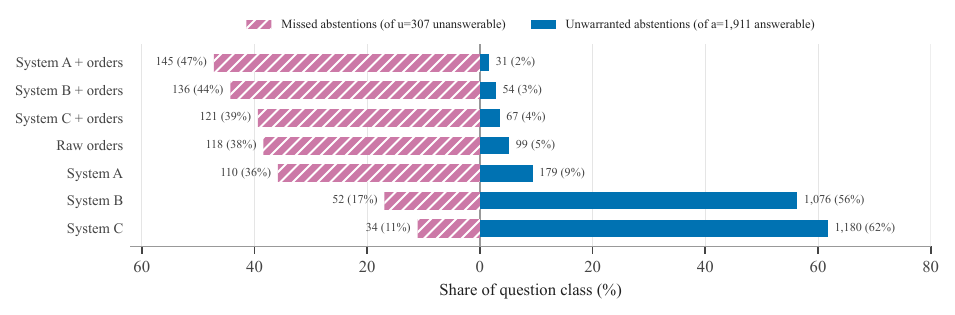}
	\caption{The two abstention failure modes per memory approach, as shares of their question class.
		Unwarranted abstentions (right) are answerable questions the approach declined to answer.
		Missed abstentions (left, \texttt{SHOULD\_ABSTAIN}) are unanswerable questions it answered anyway.
		Approaches are ordered by context richness, and the two sides move in opposite directions along it: richer context answers more but abstains less.
	}
	\label{fig:abstention}
\end{figure}

\textbf{Failure codes turn the trade-off into a calibration axis (Figure~\ref{fig:abstention}).}
Unwarranted abstentions on answerable questions rise monotonically as context shrinks, from 1.6\% for System~A + orders to 62\% for standalone System~C, over half of that class.
In the opposite direction, missed abstentions on unanswerable questions fall from 47\% to 11\% along the same ordering.
Within the answerable class, orders-backed approaches otherwise share similar failure profiles (led by \texttt{WRONG\_EVIDENCE\_LEVEL} at 607--677 and \texttt{CONTRADICTORY\_EXTRA\_CLAIM} at 294--373).
Unanswerable-question failures are reported separately as missed abstentions rather than folded into those counts.

\begin{figure}[t]
	\centering
	\includegraphics[width=\linewidth]{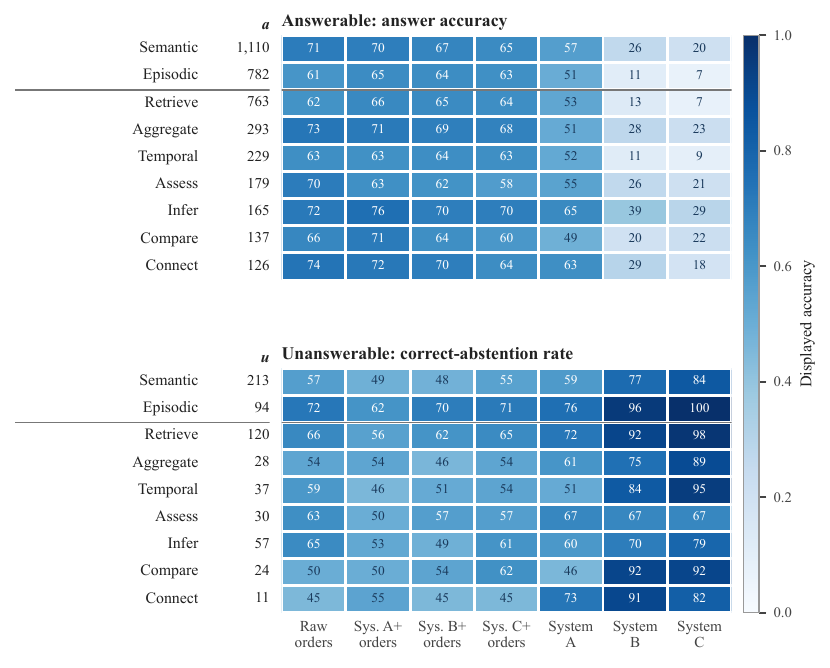}
	\caption{Class-separated performance by realized memory function and memory demand.
		The top panel reports answer accuracy on the 1{,}892 axis-joined answerable questions.
		The bottom panel reports correct-abstention rate on all 307 axis-joined unanswerable questions.
		The top panel's $a$ column gives the number of answerable questions, and the bottom panel's $u$ column gives the number of unanswerable questions.
		Nineteen answerable questions lack a joined semantic-axis record.
	}
	\label{fig:heatmap}
\end{figure}

\textbf{Semantic axes localize what compression destroys (Figure~\ref{fig:heatmap}).}
On answerable questions, standalone Systems~B and~C have episodic accuracy of 0.07--0.11 and retrieval accuracy of 0.07--0.13, versus 0.29--0.39 on inference demands and 0.20--0.26 on semantic questions.
The separate unanswerable panel shows why the class split matters.
Systems~B and~C abstain correctly on nearly all episodic and retrieval questions, so a pooled score would credit their abstention as if it were recall.
The answerable panel shows that event-level detail is gone while dispositional summaries partially survive, without credit from a different task type.

\begin{figure}[p]
	\centering
	\includegraphics[width=0.98\linewidth]{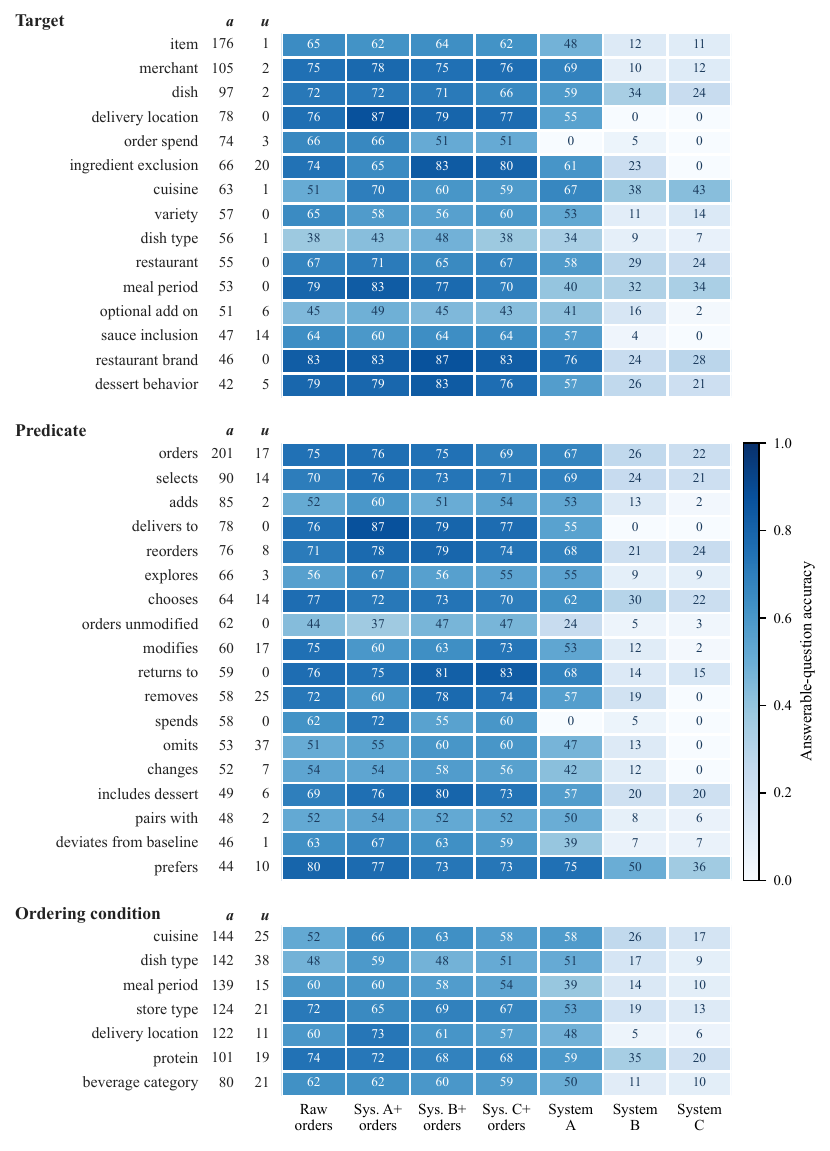}
	\caption{Answerable-question accuracy by realized target (top, $a{\ge}40$), predicate (middle,
		$a{\ge}40$), and ordering condition (bottom, $a{\ge}15$) for each memory approach.
		The adjacent $a$ and $u$ columns give the numbers of answerable and unanswerable questions.
		Inclusion thresholds use $a$ only.
		Fine-grained slices localize each representation's strengths.
		The standalone systems recover cuisine-level aggregates but lose entity-level targets.
		Absence claims (\texttt{orders\_unmodified}) are hard for every approach.
		Delivery-location conditioning shows the largest displayed descriptive system-context lift over the raw-history baseline, but it does not survive the slice-wide multiplicity correction.
	}
	\label{fig:axes}
\end{figure}

\begin{figure}[p]
	\centering
	\includegraphics[width=0.98\linewidth]{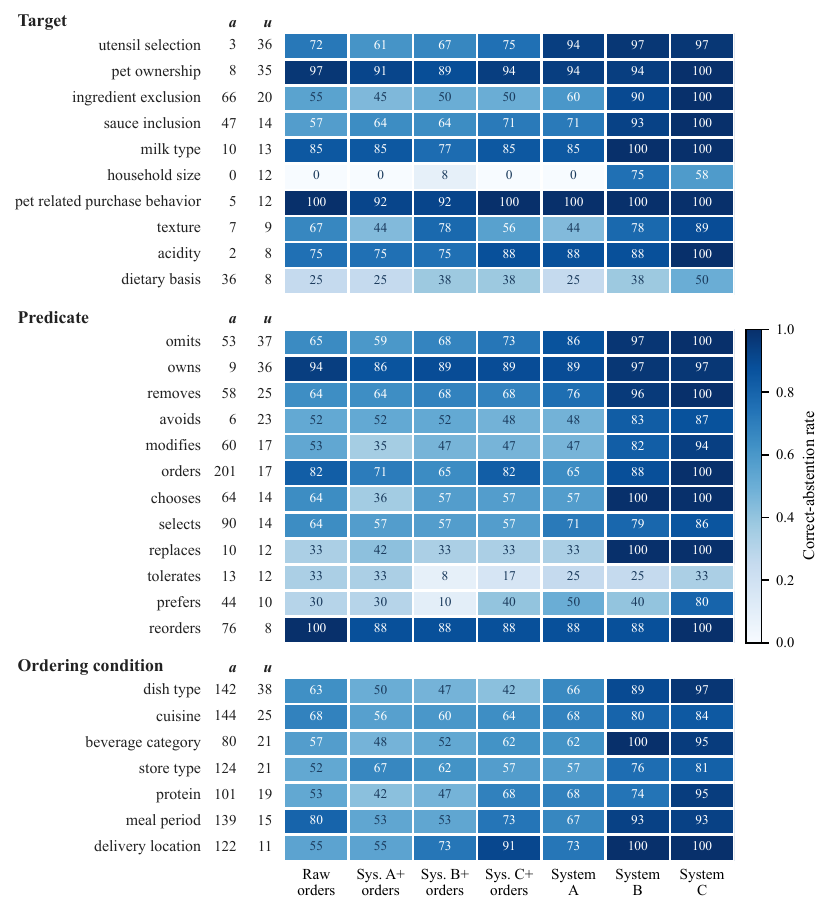}
	\caption{Correct-abstention rate on unanswerable questions by realized target (top, $u{\ge}8$), predicate
		(middle, $u{\ge}8$), and ordering condition (bottom, $u{\ge}10$) for each memory approach.
		The adjacent $a$ and $u$ columns give the numbers of answerable and unanswerable questions.
		Inclusion thresholds use $u$ only.
		This is the unanswerable-question counterpart to Figure~\ref{fig:axes}, not a pooled continuation of it.
	}
	\label{fig:axes-unanswerable}
\end{figure}

\textbf{Fine-grained targets, predicates, and conditions (Figures~\ref{fig:axes} and~\ref{fig:axes-unanswerable}).}
The finer registries show the same pattern in more detail and add slices the coarse axes hide.
We applied Holm correction to all comparisons shown in the slice figures, separately for answerable and unanswerable questions.
A slice is one semantic category, such as cuisine or delivery location.
After correction, no orders-backed approach outperformed raw history in any slice.
Among answerable questions, 103 differences remained significant, and every one was worse than raw history.
Among unanswerable questions, six differences remained significant, all from the higher correct-abstention rates of standalone Systems~B and~C.
Four patterns stand out.
\begin{itemize}
	\item \emph{(a)~Aggregation survives compression.
		      Entities do not.
	      }
	      On the \texttt{cuisine} target, System~A + orders reaches 0.70 versus 0.51 for raw orders.
	      Even standalone System~A reaches 0.67, so cuisine-level tendencies survive in its exported representation.
	      Entity-level targets collapse without raw history: standalone Systems~B and~C reach only 0.10--0.14 on \texttt{merchant}, \texttt{variety}, and \texttt{item}.
	\item \emph{(b)~Absence claims are uniformly hard.}
	      \texttt{orders\_unmodified} asserts that the account does \emph{not} customize.
	      It is the weakest predicate for every approach: 0.37--0.47 orders-backed, 0.24 for System~A, and 0.03--0.05 for Systems~B and~C.
	      Verifying a universal negative requires scanning the full history, and no representation currently supports that well.
	      The related \texttt{dish\_type} target slices sit at 0.38--0.48 even for orders-backed approaches, marking the questions where item-name-to-category normalization is the bottleneck.
	\item \emph{(c)~Location conditioning shows the largest descriptive lift from augmentation, but it does not survive correction.}
	      On the 122 answerable delivery-location-conditioned questions, System~A + orders leads at 0.73 versus 0.60 for raw orders.
	      The paired difference is 0.13 (account-clustered 95\% CI $[0.04,0.22]$), but its Holm-adjusted $p$-value is 1.0 in the pre-specified family of 294 answerable axis-slice contrasts.
	      It is therefore descriptive, not confirmatory.
	      Delivery location reaches a question through three axes, and the union of those \csLocPooledN{} answerable questions separates the configurations more than any other slice in the archive: System~A + orders reaches \csLocPooledBest{} while standalone Systems~B and~C reach \csLocPooledStandaloneRange{}.
	      Address structure is explicit in System~A's exported context but must be reconstructed from raw rows.
	      This slice also shows the evaluation's correction loop.
	      Every displayed value uses the re-judged, location-corrected candidates, so a candidate-export defect is not attributed to the memory representation.
	\item \emph{(d)~Unanswerable questions concentrate unevenly.}
	      Some slices are dominated by their unanswerable class.
	      \texttt{owns} contains only 9 answerable questions but 36 unanswerable questions, and pet ownership contains 8 answerable questions but 35 unanswerable questions.
	      Neither reaches the answerable-question display threshold in Figure~\ref{fig:axes}.
	      Their abstention behavior is shown instead in Figure~\ref{fig:axes-unanswerable}.
\end{itemize}

\clearpage

In this sense the benchmark distinguishes memory systems.
It gives no single ranking.
It attributes accuracy to the kind of recall each representation still supports, the evidence regime it can still calibrate against, and the abstention behavior its context induces.

\section{Replication on the Delivery Hero Recommendation Dataset}
\label{app:dhrd}

This appendix is the detailed reference for the DHRD run (\S\ref{sec:experiments-setup}): the dataset and its provenance, the adapter, the run protocol, and the alignment with the private cohort.
The run builds on the Delivery Hero Recommendation Dataset (DHRD) from RecSys~'23 \citep{assylbekov2023dhrd} and uses no private data at any step.
The reproducibility statement lists the released artifacts.
Compared with the private run, the replication changes the platform, the catalog languages, the history density, and the authoring model family at the same time.
Four results are aligned across the two runs: the funnel yield, complete coverage of the supported taxonomy, the match rate between requested and realized axes, and the diversity collapse of free draws.
The private memory-approach comparison of Appendix~\ref{app:differentiation} is out of scope here.
Its public counterpart is the study of \S\ref{sec:publicsystems}, whose per-axis breakdowns close this appendix (Appendix~\ref{app:publicsystems}).
The replication runs in all three cities (Appendix~\ref{app:dhrd-run}).
One comparison then varies a single factor: the authoring family, on the fixed Stockholm cohort (Appendix~\ref{app:dhrd-models}).

\subsection{Dataset and provenance}
\label{app:dhrd-dataset}

DHRD contains roughly 9.4 million real food-delivery order-item rows from three cities (Singapore, Stockholm, Taipei) over about 90 days.
The upstream release anonymizes all identifiers with salted hashes and carries the MIT license.
Each city ships three tables.
The orders table holds pseudonymous customer, order, vendor, and product identifiers, the weekday, the time of day, the day offset from the start of the window, and a five-character location geohash.
The product catalog holds the display name in the local language mix and a normalized unit price.
The vendors table holds chain membership and the primary cuisine.
The upstream distribution is an unversioned file share, so the exact bytes are pinned.
The three archives are vendored with SHA-256 manifests together with the upstream documentation.
Every cohort and run below records the archive checksums it consumed.
MARS \citep{tian2026mars} is the only other LLM work on this dataset that we found.
It re-ranks repeat-order recommendations on the Stockholm and Singapore splits and does not evaluate memory.

\subsection{Adapter: from DHRD to the canonical history schema}
\label{app:dhrd-adapter}

A deterministic cohort builder converts DHRD into the pipeline's canonical input format, so planning, generation, validation, and judging run unchanged.
Four mapping decisions carry the semantics.
(1)~\emph{Calendar dates are shifted.}
DHRD publishes each order as a day offset from an unknown start day, a weekday, and a clock time.
The builder picks one epoch date per cohort: the first date on or after 2024-01-01 whose weekday matches the offset and weekday of a sampled row.
Every order date is the epoch plus the source day offset, and the clock time is copied unchanged.
The builder verifies for every row that the derived weekday equals the source weekday.
The mapping shifts all orders by one constant, so the number of days between any two orders, the weekdays, and the times of day are those of the source.
The calendar dates are therefore a format choice.
No order, interval, or time of day is invented.
(2)~\emph{Merchants are pseudonymous.}
DHRD has no vendor names, so stores and chains appear as ``Vendor $n$'' and ``Chain $n$'' labels.
(3)~\emph{Quantity is never inferred.}
DHRD does not define what a repeated order--product row means, so each row counts as one product occurrence.
(4)~\emph{Prices are rescaled.}
DHRD publishes each catalog price as a normalized value between 0 and 1.
The builder multiplies that value by \$25, floors the result at \$1, and rounds it to whole cents.
Above the floor the mapping is proportional, so price ratios between products and the ordering of prices are those of the source catalog.
Normalized prices below 0.04 collapse onto the \$1 floor, and a missing catalog price stays missing.
Price and spend questions therefore ground, but they test retention of deterministic benchmark values, not historical charges.
The five-character order geohash is copied unchanged into both the delivery area and the address surrogate.
The upstream release publishes these values openly, so they may appear in questions and answers.
Sampling is source-aware: before any LLM call, the profile resolves which semantic values the 19 retained fields can ground.
Of the 142 enabled values, 125 are supported.
The 17 unsupported values all depend on modifier selections or group-order context.
They are five predicates such as \texttt{adds} and \texttt{removes}, and twelve targets such as \texttt{milk\_type} and \texttt{utensil\_selection}.
They are excluded from sampling, and the run report lists them separately from covered and uncovered categories.
A value the source can never ground is therefore not counted as a coverage gap or a generation loss.
Customer-level absence remains a valid no-evidence case, because the source could observe the behavior for another customer.

Cohorts are deterministic and pinned.
The builder reads only the upstream train split (days 0--75), which keeps the upstream test days clean for a later temporal-update study.
A customer is eligible with 20 or more distinct train orders.
Selection orders eligible customers by a seeded hash, so rebuilds are byte-identical and a smaller same-seed cohort is a strict prefix of a larger one.
Each cohort manifest records source and output hashes.
It also records a representativeness check.
The check compares the cohort against its whole eligible pool with a two-sample Kolmogorov--Smirnov test on each of seven behavioral metrics: distinct orders, item rows, distinct vendors, distinct products, active span in days, mean order hour, and weekend share.
On the cohorts for all three cities, no metric differs significantly (minimum $p=0.13$).

\subsection{Replication runs}
\label{app:dhrd-run}

The replication runs once per city with one configuration.
Stockholm anchors the report: 100 customers, 2{,}642 orders, and 4{,}823 order-item rows, drawn from the city's 1{,}082 eligible customers.
This is roughly $23\times$ sparser than the private cohort's 112{,}941 rows, so the run also probes the thin-history end of the design space.
Sampling uses the production all-axes profile with 40 specifications per customer, \dhSampledSlots{} slots in total, restricted to the \dhSupportedValues{} source-supported values.
The diversification classifier (Claude Sonnet~4.5) and the judge pair (Claude Sonnet~5 primary, GPT-5.6 economy secondary) are unchanged.
The authoring family is different on purpose: Claude Opus~5 drafts questions and gold answers, where the private run used GPT-5.6.
Agreement between the runs is therefore evidence of robustness to all four changes at once.
A disagreement would not identify which change caused it.

\begin{figure}[t]
	\centering
	\includegraphics[width=\linewidth]{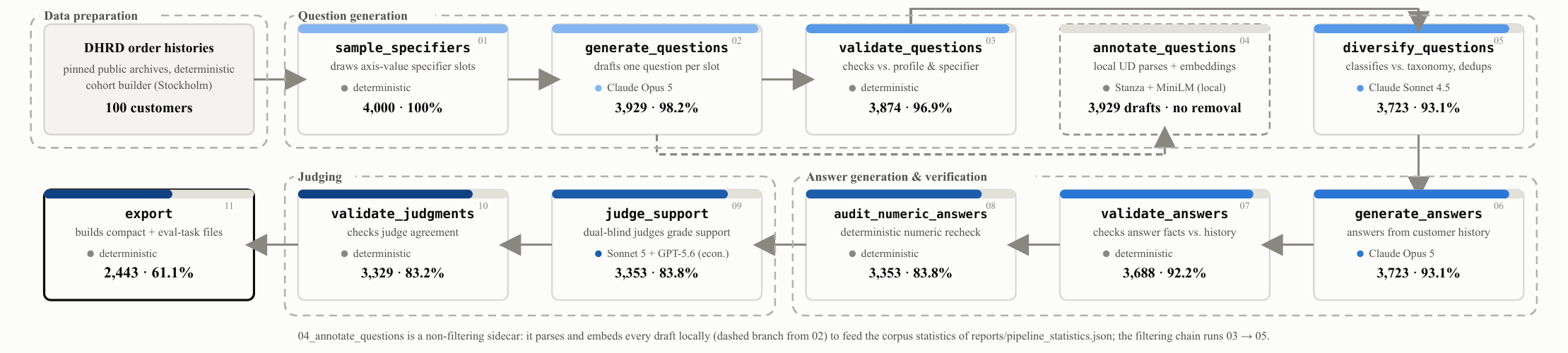}
	\caption{The generation pipeline with per-stage retention on the DHRD Stockholm run (compare Figure~\ref{fig:pipeline}, the private-cohort run).
		This run includes the non-filtering annotation stage (dashed).
		It parses and embeds every draft locally and removes nothing, so the filtering chain routes from question validation directly to diversification.
		The counts match Table~\ref{tab:dhrd-funnel}.
	}
	\label{fig:pipeline-dhrd}
\end{figure}

\begin{table}[h]
	\centering
	\caption{Generation funnel of the DHRD Stockholm run, in the format of Table~\ref{tab:funnel}.
		Retention is relative to sampled slots.
		A question can carry more than one typed defect, so reason counts can exceed the questions lost.
	}
	\label{tab:dhrd-funnel}
	\small
	\begin{tabular}{lrrl}
	\toprule
	Stage                          & Count            & Retention      & Dominant loss reasons                             \\
	\midrule
	Sampled specification slots    & 4{,}000          & ---            & ---                                               \\
	Drafted questions              & 3{,}929          & 0.982          & drafting omission (71)                            \\
	Valid questions                & 3{,}874          & 0.969          & wrong-field condition (49), compound question (6) \\
	Retained after diversification & 3{,}723          & 0.931          & leading questions (96), pattern cap (26)          \\
	Answered                       & 3{,}723          & 0.931          & ---                                               \\
	Valid answers                  & 3{,}688          & 0.922          & unsupported fact (31), schema wording (10)        \\
	Numeric-audit valid            & 3{,}353          & 0.838          & winner mismatch (171), count mismatch (164)       \\
	Support judged                 & 3{,}353          & 0.838          & ---                                               \\
	Valid judgments                & 3{,}329          & 0.832          & evidence-kind mismatch (22)                       \\
	Exported                       & \textbf{2{,}443} & \textbf{0.611} & dual-judge disagreement (886)                     \\
	\bottomrule
	\end{tabular}
\end{table}

Figure~\ref{fig:pipeline-dhrd} and Table~\ref{tab:dhrd-funnel} show the funnel.
The shape replicates: intended quality gates dominate the losses, led by dual-judge disagreement at export and the deterministic numeric audit.
The end-to-end yield is close to the private run's (Table~\ref{tab:dhrd-summary}).
Because source-impossible requests never enter sampling, question validation loses only 55 drafts, and no draft fails for citing a field the source lacks.
Confirmed unanswerable questions are 225 of the exported questions, a smaller share than on the private cohort (Table~\ref{tab:dhrd-summary}).
Of the exported questions, \psTaskCount{} also carry an evidence-level consensus between the two judges and form the evaluator task file of \S\ref{sec:publicsystems}.
With schema gaps excluded up front, the remaining unanswerable questions reflect customer-level absence only.
The diversification stage also removed 96 leading questions, through a filter added after the private run.
Coverage is complete over the source-supported taxonomy.
Every one of the \dhSupportedValues{} supported values appears in at least one exported question, no explicitly sampled category lost all its drafts, and no category was reached only through free draws.
The flywheel's fidelity also transfers: Table~\ref{tab:axis-match} compares the per-axis match rates over exported questions with the private run's, computed identically (\S\ref{sec:results}).
Memory demand is again the axis with the most mismatches.

\begin{table}[h]
	\centering
	\caption{Constrained-axis match rates over exported questions, per axis: the private run versus the DHRD Stockholm run.}
	\label{tab:axis-match}
	\small
	\begin{tabular}{lrr}
	\toprule
	Axis               & Private & Stockholm \\
	\midrule
	memory function    & 100.0\% & 99.9\%    \\
	ordering condition & 99.9\%  & 99.8\%    \\
	predicate          & 99.7\%  & 98.8\%    \\
	target             & 99.5\%  & 99.1\%    \\
	memory demand      & 98.1\%  & 97.9\%    \\
	\midrule
	overall            & 99.6\%  & 99.1\%    \\
	\bottomrule
	\end{tabular}
\end{table}

Pairwise combination coverage also replicates, close to the private share, with target $\times$ ordering condition again the weakest pair (Table~\ref{tab:dhrd-pair-coverage}).

The Singapore and Taipei cohorts rerun the replication profile without any other change.
Claude Opus~5 authors all three runs, and the cohort builder, sampling profile, run seed, classifier, and judges stay fixed.
The cities are fixed replication environments, not samples from a population, so the runs stand side by side and are never pooled.
Customer labels are city-prefixed, so the three runs are independent draws rather than paired ones.

Table~\ref{tab:dhrd-city-funnel} shows the three funnels, and the replication findings hold in every city.
Yield stays in a narrow band across cities (Table~\ref{tab:dhrd-summary}).
Coverage stays complete over the \dhSupportedValues{} source-supported values.
Match rates, unanswerable shares, and pairwise coverage stay in narrow bands (Tables~\ref{tab:dhrd-summary} and~\ref{tab:dhrd-pair-coverage}).
Target $\times$ ordering condition stays the weakest pair in every city.
The loss profile also transfers, with dual-judge disagreement and the deterministic numeric audit dominating everywhere.

\begin{table}[h]
	\centering
	\caption{Generation funnels of the three city runs with the authoring family fixed at Claude Opus~5, in the format of Table~\ref{tab:dhrd-funnel}.
		Retention is relative to the \dhSampledSlots{} sampled slots.
	}
	\label{tab:dhrd-city-funnel}
	\small
	\begin{tabular}{lrrrrrr}
	\toprule
	 & \multicolumn{2}{c}{Stockholm} & \multicolumn{2}{c}{Singapore} & \multicolumn{2}{c}{Taipei}
	\\ Stage & Count & Ret.
	 & Count                         & Ret.                          & Count                      & Ret.
	\\ \midrule Sampled specification slots & 4{,}000 & --- & 4{,}000 & --- & 4{,}000 & --- \\ Drafted questions & 3{,}929 & 0.982 & 3{,}868 & 0.967 & 3{,}925 & 0.981 \\ Valid questions & 3{,}874 & 0.969 & 3{,}832 & 0.958 & 3{,}888 & 0.972 \\ Retained after diversification & 3{,}723 & 0.931 & 3{,}685 & 0.921 & 3{,}792 & 0.948 \\ Answered & 3{,}723 & 0.931 & 3{,}685 & 0.921 & 3{,}792 & 0.948 \\ Valid answers & 3{,}688 & 0.922 & 3{,}669 & 0.917 & 3{,}773 & 0.943 \\ Numeric-audit valid & 3{,}353 & 0.838 & 3{,}372 & 0.843 & 3{,}469 & 0.867 \\ Support judged & 3{,}353 & 0.838 & 3{,}372 & 0.843 & 3{,}469 & 0.867 \\ Valid judgments & 3{,}329 & 0.832 & 3{,}361 & 0.840 & 3{,}449 & 0.862 \\ Exported & \textbf{2{,}443} & \textbf{0.611} & \textbf{2{,}344} & \textbf{0.586} & \textbf{2{,}534} & \textbf{0.634} \\ \bottomrule\end{tabular} \end{table}

\begin{table}[h]
	\centering
	\caption{Exported question--answer pairs from the three city runs: one composition question and one trend question per city.
		The vocabulary shifts with the catalog while the question machinery stays fixed.
	}
	\label{tab:dhrd-city-examples}
	\scriptsize
	\begin{tabular}{p{0.09\linewidth}p{0.42\linewidth}p{0.39\linewidth}}
	\toprule
	City      & Question                                                                    & Gold answer                                                                          \\
	\midrule
	Stockholm & When I order at breakfast time, what kind of dish do I usually end up with? & A cheese breakfast roll from the caf\'e, usually alongside orange juice and a semla.
	\\ Stockholm & Looking at how my orders have shifted, which kind of dish has taken the place of another one I used to order? & A croissant now fills the pastry slot that the Semla used to occupy.
	\\ Singapore & What food-and-drink combination did I put together within a single order? & Mee Siam and Nasi Lemak with Kopi Tarik and Teh O \\ Singapore & For my breakfast orders, how has the range of different dishes I try widened over time? & Breakfast started as noodle and bee hoon plates and has widened into porridge, chicken rice, Malay value meals and a multi-item dim sum spread.
	\\ Taipei & When I order Taiwanese food, which food-and-drink combination do I usually put together in the same order? & Grilled-pork stir-fried noodles with a milk-based drink (latte or milk tea).
	\\ Taipei & When it comes to stir-fried noodle dishes, how has my appetite for them changed over the months I've been ordering? & Increased --- from one stir-fried noodle order in February to two in March, with none in January.
	\\ \bottomrule\end{tabular} \end{table}

Table~\ref{tab:dhrd-city-examples} grounds the replication in the catalogs themselves.
The same machinery, running unchanged, asks about semla pastries and caf\'e breakfasts in Stockholm, kopi and nasi lemak in Singapore, and stir-fried noodles and milk tea in Taipei.
City-specific cuisine enters only through the histories.
No prompt, profile, or taxonomy value changes between the runs.

Table~\ref{tab:dhrd-contract-examples} (main text, \S\ref{sec:framework}) draws five further exported contracts from this run.
They span five memory demands and all three evidence regimes, including a confirmed no-evidence abstention.

\subsection{The diversity collapse replicates}
\label{app:dhrd-diversity}

\begin{figure}[t]
	\centering
	\includegraphics[width=\linewidth]{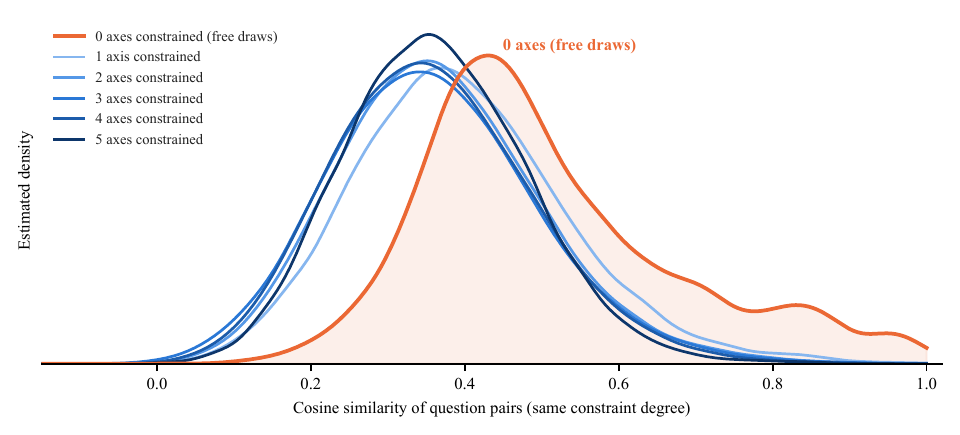}
	\caption{The measurement of Figure~\ref{fig:collapse} repeated on the DHRD Stockholm run: kernel density of pairwise cosine similarity (all-MiniLM-L6-v2) between drafted questions with the same number of constrained axes, over all 3{,}929 drafts.
		Free draws are again the least diverse population by a wide margin, with a heavy high-similarity tail.
		The private run's near-duplicate mode at ${\sim}1.0$ does not appear.
	}
	\label{fig:collapse-dhrd}
\end{figure}

\begin{table}[h]
	\centering
	\caption{Mean pairwise cosine similarity of drafted questions by constraint degree, before diversification (all-MiniLM-L6-v2 embeddings, equal-size bootstrap subsamples, mean $\pm$ 1 sd, lower = more diverse).
	The table compares the private cohort with the three DHRD city runs.
		The exported corpus is summarized in Table~\ref{tab:dhrd-summary}.
		Every run samples the same specification profile.
		Degree 0 is the unsteered free-draw control.
		The private and Stockholm runs differ in data source and authoring family.
		The three city runs share Claude Opus~5 authoring.
	}
	\label{tab:dhrd-aps}
	\scriptsize
	\setlength{\tabcolsep}{3pt}
	\begin{tabular}{lrlrlrlrl}
	\toprule
	Degree & \multicolumn{2}{c}{Private} & \multicolumn{2}{c}{Stockholm} & \multicolumn{2}{c}{Singapore} & \multicolumn{2}{c}{Taipei}
	\\ & $n$ & Similarity & $n$ & Similarity & $n$ & Similarity & $n$ & Similarity \\ \midrule 0 & 216 & $0.561 \pm 0.009$ & 235 & $0.508 \pm 0.005$ & 220 & $0.538 \pm 0.005$ & 230 & $0.536 \pm 0.007$ \\ 1 & 162 & $0.387 \pm 0.003$ & 162 & $0.397 \pm 0.004$ & 173 & $0.425 \pm 0.004$ & 154 & $0.420 \pm 0.002$ \\ 2 & 772 & $0.341 \pm 0.012$ & 810 & $0.369 \pm 0.009$ & 741 & $0.387 \pm 0.012$ & 788 & $0.366 \pm 0.009$ \\ 3 & 1{,}487 & $0.354 \pm 0.009$ & 1{,}478 & $0.360 \pm 0.008$ & 1{,}487 & $0.371 \pm 0.013$ & 1{,}519 & $0.362 \pm 0.010$ \\ 4 & 1{,}078 & $0.381 \pm 0.009$ & 1{,}059 & $0.359 \pm 0.008$ & 1{,}050 & $0.381 \pm 0.011$ & 1{,}049 & $0.376 \pm 0.010$ \\ 5 & 190 & $0.400 \pm 0.005$ & 185 & $0.365 \pm 0.004$ & 197 & $0.382 \pm 0.004$ & 185 & $0.391 \pm 0.003$ \\ \bottomrule\end{tabular} \end{table}

Figure~\ref{fig:collapse-dhrd} repeats the measurement of Figure~\ref{fig:collapse} on the 3{,}929 Stockholm drafts, and Table~\ref{tab:dhrd-aps} aligns the private cohort with the three city runs.
The main findings of Appendix~\ref{app:flywheel} recur.
Free draws are by far the most self-similar population, and constraining a single axis removes most of the collapse (Table~\ref{tab:dhrd-aps}).
The constrained degrees then form a shallow plateau.
The private run's mild rise at full specification does not clearly recur: the five-axis mean sits within one bootstrap standard deviation of the constrained minimum.
Two differences between the cohorts are informative.
The DHRD free-draw distribution has a heavy high-similarity tail but no near-duplicate mode at ${\sim}1.0$, and the collapse is milder than the private run's (Table~\ref{tab:dhrd-aps}).
This fits a different authoring family that paraphrases its repeated questions instead of copying them.
Appendix~\ref{app:dhrd-models} tests this reading.
The same histories authored by GPT-5.6, the private run's family, bring the mode back (Figure~\ref{fig:collapse-families}).
Unique 3-gram counts are higher at every degree (629 versus 419 for free draws, 1{,}255--1{,}851 versus 880--1{,}342 for constrained drafts).
The multilingual item names and the alphanumeric vendor labels widen the vocabulary, so this lexical measure compares only within a cohort, not across data sources.

Free-draw drift selects the same dominant categories as Table~\ref{tab:drift}.
With axes left unconstrained, realized volume concentrates on the same five categories, at volumes close to the private run's (Table~\ref{tab:dhrd-drift}).

\begin{table}[h]
	\centering
	\caption{Free-draw drift on the DHRD Stockholm run, for five dominant categories of Table~\ref{tab:drift}.
		The private-run counterparts stand there.
	}
	\label{tab:dhrd-drift}
	\small
	\begin{tabular}{llrrr}
	\toprule
	Axis            & Category  & Sampled & Realized & From free draws \\
	\midrule
	memory demand   & retrieve  & 219     & 1{,}083  & 877             \\
	memory demand   & aggregate & 244     & 867      & 628             \\
	memory function & semantic  & 1{,}122 & 2{,}753  & 1{,}668         \\
	predicate       & orders    & 157     & 479      & 331             \\
	target          & item      & 108     & 302      & 192             \\
	\bottomrule
	\end{tabular}
\end{table}
The collapse of unsteered drafting is therefore not a quirk of one platform's histories or one model family's habits.
It reproduces on public data, on the same categories.
This supports the paper's core position: treat diversity as a property to construct and measure, not to assume.

Singapore and Taipei repeat the pattern (Table~\ref{tab:dhrd-aps}).
Free draws are the least diverse population in every city, and constraining a single axis removes most of the collapse in every city.
The Vendi count, which measures diversity as a number of distinct questions instead of a mean similarity, shows the same collapse in every city (Table~\ref{tab:dhrd-summary}).
The constrained degrees again form a shallow plateau in each city.

\subsection{Authoring-family comparison}
\label{app:dhrd-models}

The Stockholm cohort also supports a controlled comparison of authoring families.
All \dhFamilyCount{} runs share the cohort, the sampling profile, the run seed, and the classifier and judge models, and their sampled plans are byte-identical.
The authoring family changes: \dhFamilyList.
Claude Opus~5 is the replication run above, and GPT-5.6 is the private run's family.
One inference setting changes with the family.
Low reasoning effort applies to \dhLowEffortFamilies, and default reasoning settings apply to \dhDefaultEffortFamilies.
The comparison therefore does not separate the Gemini family from its reduced reasoning budget.
Every Gemini difference below, in yield, gate failures, and judge corrections, describes this low-effort configuration and not the family as such.
The same \dhSampledSlots{} slots therefore enter every run, and the runs pair slot by slot.
Table~\ref{tab:dhrd-model-funnel} shows the \dhFamilyCount{} funnels.

\begin{table}[h]
	\centering
	\caption{Generation funnels of the \dhFamilyCount{} authoring-family runs on the Stockholm cohort, in the format of Table~\ref{tab:dhrd-funnel}.
		All \dhFamilyCount{} runs consume byte-identical sampled plans.
		Retention is relative to the \dhSampledSlots{} sampled slots.
	}
	\label{tab:dhrd-model-funnel}
	\scriptsize
	\setlength{\tabcolsep}{1pt}
	
\begin{tabular}{lrrrrrr}
\toprule
 & \multicolumn{2}{c}{Claude Opus 5} & \multicolumn{2}{c}{GPT-5.6} & \multicolumn{2}{c}{Gemini 3.5 Flash} \\
Stage & Count & Ret. & Count & Ret. & Count & Ret. \\
\midrule
Sampled specification slots & 4{,}000 & --- & 4{,}000 & --- & 4{,}000 & --- \\
Drafted questions & 3{,}929 & 0.982 & 3{,}873 & 0.968 & 3{,}894 & 0.974 \\
Valid questions & 3{,}874 & 0.969 & 3{,}865 & 0.966 & 3{,}702 & 0.926 \\
Retained after diversification & 3{,}723 & 0.931 & 3{,}616 & 0.904 & 3{,}513 & 0.878 \\
Answered & 3{,}723 & 0.931 & 3{,}616 & 0.904 & 3{,}513 & 0.878 \\
Valid answers & 3{,}688 & 0.922 & 3{,}614 & 0.904 & 3{,}483 & 0.871 \\
Numeric-audit valid & 3{,}353 & 0.838 & 3{,}360 & 0.840 & 3{,}246 & 0.812 \\
Support judged & 3{,}353 & 0.838 & 3{,}360 & 0.840 & 3{,}246 & 0.812 \\
Valid judgments & 3{,}329 & 0.832 & 3{,}339 & 0.835 & 3{,}113 & 0.778 \\
Exported & \textbf{2{,}443} & \textbf{0.611} & \textbf{2{,}671} & \textbf{0.668} & \textbf{1{,}555} & \textbf{0.389} \\
\bottomrule
\end{tabular}
 \end{table}

The funnels differ strongly between families.
End-to-end yield is family-specific and spans \dhYieldMin{} to \dhYieldMax.
The gates that separate the families differ as well.
\dhValidationWorstFamily{} loses the most at question validation, with \dhValidationWorstUnobserved{} unobserved bindings and \dhValidationWorstWrongField{} wrong-field conditions.
\dhAnswerValidationWorstFamily{} loses the most at answer validation, with \dhAnswerValidationWorstUnsupported{} unsupported facts.
\dhRepetitiveFamily{} drafts cleanly but repetitively: diversification removes \dhRepetitiveDuplicates{} duplicate recommendations and \dhRepetitivePatternCap{} questions at the run-wide pattern cap, both the highest of the \dhFamilyCount.
\dhRepetitiveFamily{} also drafts the most unanswerable questions.
It drafts \dhTopDraftNoEvidenceCount{} no-evidence questions, \dhTopDraftNoEvidencePct{} of its drafts versus \dhOtherDraftNoEvidenceMin{} to \dhOtherDraftNoEvidenceMax{} for the other \dhOtherFamilyCount.
Its confirmed unanswerable share of the export (\dhTopDraftNoEvidenceExportedPct) is second only to \dhTopExportNoEvidenceFamily{} (\dhTopExportNoEvidencePct, Table~\ref{tab:dhrd-summary}).
The \dhTopExportNoEvidenceFamily{} share is high for a different reason.
Between answering and export it keeps \dhTopExportAbstentionsKeptPct{} of its abstentions but \dhTopExportGroundedKeptPct{} of its grounded answers.
The numeric audit loses between \dhNumericAuditLossMin{} (\dhNumericAuditLossMinFamily) and \dhNumericAuditLossMax{} (\dhNumericAuditLossMaxFamily) questions per family.
Its checks run deterministically against the shared histories, so its losses vary little with the author.
Dual-judge disagreement at export is not flat: the fixed judge pair discards far more \dhJudgeOtherFamilies{} answers than \dhJudgeKinFamilies{} answers (Table~\ref{tab:dhrd-summary}).
\dhMaxDisagreementFamily{} loses \dhMaxDisagreementSharePct{} of its valid judgments there.

What the authoring family does not change is the benchmark's structure.
All \dhFamilyCount{} families pass the replication's structural checks.
Coverage is complete in every run: each of the \dhSupportedValues{} source-supported values appears in at least one exported question.
Constrained axes match their request \dhMatchMin{} to \dhMatchMax{} of the time, with memory demand the weakest axis in every run.
Pairwise combination coverage tracks export volume and spans \dhPairMin{} to \dhPairMax{} of the \dhPairSampleable{} jointly sampleable axis-value pairs (Table~\ref{tab:dhrd-pair-coverage}).
Target $\times$ ordering condition is the weakest pair in every run.
Table~\ref{tab:dhrd-summary} aligns the \dhFamilyCount{} families with the private run.
This split is the comparison's main finding.
The authoring family decides how many questions survive and where they fail, while the specification machinery keeps coverage and fidelity fixed.

\begin{table}[h]
	\centering
	\caption{Mean pairwise cosine similarity of drafted questions by constraint degree, per authoring family, computed as in Table~\ref{tab:dhrd-aps} (all-MiniLM-L6-v2 embeddings, equal-size bootstrap subsamples, mean $\pm$ 1 sd, lower = more diverse).
		Degree 0 is the unsteered free-draw control.
	}
	\label{tab:dhrd-model-aps}
	\scriptsize
	\setlength{\tabcolsep}{1pt}
	
\begin{tabular}{lrlrlrl}
\toprule
Degree & \multicolumn{2}{c}{Claude Opus 5} & \multicolumn{2}{c}{GPT-5.6} & \multicolumn{2}{c}{Gemini 3.5 Flash} \\
 & $n$ & Similarity & $n$ & Similarity & $n$ & Similarity \\
\midrule
0 & 235 & $0.508 \pm 0.005$ & 235 & $0.578 \pm 0.010$ & 201 & $0.482 \pm 0.006$ \\
1 & 162 & $0.397 \pm 0.004$ & 160 & $0.397 \pm 0.004$ & 159 & $0.365 \pm 0.002$ \\
2 & 810 & $0.369 \pm 0.009$ & 804 & $0.349 \pm 0.010$ & 804 & $0.336 \pm 0.007$ \\
3 & 1{,}478 & $0.360 \pm 0.008$ & 1{,}460 & $0.344 \pm 0.009$ & 1{,}480 & $0.327 \pm 0.009$ \\
4 & 1{,}059 & $0.359 \pm 0.008$ & 1{,}033 & $0.359 \pm 0.011$ & 1{,}064 & $0.340 \pm 0.009$ \\
5 & 185 & $0.365 \pm 0.004$ & 181 & $0.369 \pm 0.005$ & 186 & $0.360 \pm 0.004$ \\
\bottomrule
\end{tabular}
 \end{table}

Table~\ref{tab:dhrd-model-aps} repeats the diversity measurement per family.
The free-draw collapse appears in all \dhFamilyCount{} runs, and the families disagree most on the free draws.
Mean free-draw similarity ranges from \dhFreeApsMin{} (\dhFreeApsMinFamily) to \dhFreeApsMax{} (\dhFreeApsMaxFamily), a spread of \dhFreeApsSpread.
At every constrained degree the spread across the \dhFamilyCount{} families is at most \dhConstrainedSpreadMax.
\dhLowestApsFamily{} has the lowest similarity at every degree.
Constraints therefore equalize the families, and only unconstrained drafting exposes each model's own repetition habit.
\dhFreeApsMaxFamily{} pairs the strongest collapse with the smallest vocabulary.
It has \dhMaxFreeApsIngf{} unique 3-grams on free draws, versus \dhOtherIngfList{} for \dhOtherIngfFamilies.
The Vendi count agrees: in every family, \dhExportVendiSubsample{} exported free draws contain far fewer different questions than \dhExportVendiSubsample{} constrained questions at any degree (Table~\ref{tab:dhrd-summary}).
Constraining a single axis removes most of the collapse in every family.
The collapse of unsteered drafting, and the constraint mechanism that repairs it, are therefore not specific to one frontier model.

Figure~\ref{fig:collapse-families} (main text, \S\ref{sec:results}) draws the full curves behind Table~\ref{tab:dhrd-model-aps}, one panel per constraint degree.
It adds the Claude Opus~5 replications on Singapore and Taipei from Table~\ref{tab:dhrd-aps}.
The free-draw panel is the panel in which the families separate most.
GPT-5.6 sits furthest right and is the only family with a near-duplicate mode at ${\sim}1.0$.
The Claude Opus~5 free-draw curve has a heavy high-similarity tail but no such mode.
Every panel also shows the private cohort, which GPT-5.6 authored on a different data source.
That shaded curve follows the GPT-5.6 curve, including the near-duplicate mode, and not the Claude Opus~5 curve on the same histories.
The near-duplicate mode is therefore a habit of the authoring family and not of the data source.
The Singapore and Taipei curves make the same point from the other side: the same family on three cities gives three nearly identical curves, none with the mode.
In the five constrained panels the \dhFamilyCount{} curves nearly coincide in position and width, with \dhLowestApsFamily{} slightly to the left.
The private cohort's shaded area lies within the same band in each constrained panel.
Its small shift to the right at four and five axes is the mild rise at full specification of Figure~\ref{fig:collapse}.
This is the picture behind the small constrained-degree spread in Table~\ref{tab:dhrd-model-aps}.

\begin{table}[h]
	\centering
	\caption{One sampled slot, \dhFamilyCount{} authoring families.
		The slot requests \dhExampleSlotSpec.
		Every run drafted this slot from the same customer history, and each question survived to export with all constrained axes matched.
		Vendors appear under their pseudonymous DHRD labels, and DHRD publishes its cuisine vocabulary openly.
	}
	\label{tab:dhrd-model-examples}
	\scriptsize
	
\begin{tabular}{p{0.14\linewidth}p{0.54\linewidth}p{0.22\linewidth}}
\toprule
Family & Question & Gold answer \\
\midrule
Claude Opus 5 & When I'm in the mood for Asian food, which restaurant is my reliable go-to? & Vendor 1a9c0c9a \\
GPT-5.6 & When ordering Asian cuisine, which restaurant has been my go-to choice? & Vendor 1a9c0c9a \\
Gemini 3.5 Flash & Which specific restaurant location is my go-to choice when I want sallad? & Vendor 649b7d23 \\
\bottomrule
\end{tabular}

\end{table}

Table~\ref{tab:dhrd-model-examples} shows the \dhFamilyCount{} questions drafted for one shared slot.
All \dhFamilyCount{} realize the same specification, but each family frames it in its own way.
\dhExampleAgreeingFamilies{} bind the free condition value the same way and name the same vendor.
\dhExampleDivergingFamily{} binds it differently and names a different vendor.
The specification pins what a question must probe.
The authoring family still owns the framing and the concrete binding, and downstream consumers of the benchmark inherit both.

\subsection{Cross-run summary}
\label{app:dhrd-summary}

Table~\ref{tab:dhrd-summary} collects the headline numbers of all \dhRunCount{} runs: the private run, the \dhFamilyCount{} authoring families on the Stockholm cohort, and the two further cities.
Table~\ref{tab:dhrd-pair-coverage} does the same for pairwise combination coverage.
Three regularities span every run.
Match rates stay at or above \dhMatchMinAll.
Pairwise coverage tracks export volume, and target $\times$ ordering condition is the weakest pair everywhere, on both data sources.
Free draws are always the least diverse population.
Yield and the confirmed unanswerable share are the volatile quantities, each spanning a wide range.
The authoring family drives the widest spread in both.

\begin{table}[h]
	\centering
	\caption{The \dhRunCount{} generation runs side by side.
		Yield is exported questions over the \dhSampledSlots{} sampled slots.
		Adherence is the share of requested axis values that the exported questions realize.
		Unanswerable is the confirmed no-evidence share of the export.
		Disagreement is the dual-judge disagreement count at export.
		Pair coverage is the realized share of the jointly sampleable axis-value pairs of each data source (\dhPrivatePairSampleable{} private, \dhPairSampleable{} DHRD, Table~\ref{tab:dhrd-pair-coverage}).
		APS is the mean pairwise cosine similarity of the exported questions (equal-size subsamples of \dhExportApsSubsample{}, \dhExportResamples{} resamples, mean $\pm$ 1 sd).
		Vendi is the effective number of different questions in a subsample of \dhExportVendiSubsample{} exported questions (Appendix~\ref{app:flywheel}).
		Free draws are the unconstrained population.
		Constrained is the min--max over constraint degrees 1--5.
		Tables~\ref{tab:dhrd-aps} and~\ref{tab:dhrd-model-aps} give the drafting-stage per-degree values, before diversification.
	}
	\label{tab:dhrd-summary}
	\scriptsize
	\setlength{\tabcolsep}{1pt}
	
\begin{tabular}{llrrrrrrllll}
\toprule
Cohort & Authoring family & Exported & Yield & Axis & Unansw. & Disagr. & Pair & \multicolumn{2}{c}{APS} & \multicolumn{2}{c}{Vendi} \\
 & & & & adh. & & & cov. & Free draws & Constrained & Free draws & Constrained \\
\midrule
Private & GPT-5.6 & 2{,}218 & 55.5\% & 99.6\% & 13.8\% & 661 & 80.5\% & $0.488 \pm 0.014$ & 0.329--0.390 & $7.6 \pm 0.6$ & 12.4--15.5 \\
Stockholm & Claude Opus 5 & 2{,}443 & 61.1\% & 99.1\% & 9.2\% & 886 & 81.3\% & $0.499 \pm 0.015$ & 0.361--0.399 & $7.6 \pm 0.5$ & 12.2--14.8 \\
Stockholm & GPT-5.6 & 2{,}671 & 66.8\% & 99.6\% & 16.2\% & 668 & 83.8\% & $0.535 \pm 0.022$ & 0.344--0.393 & $6.4 \pm 0.5$ & 12.6--14.8 \\
Stockholm & Gemini 3.5 Flash & 1{,}555 & 38.9\% & 98.8\% & 22.2\% & 1{,}558 & 72.0\% & $0.454 \pm 0.018$ & 0.336--0.350 & $9.4 \pm 0.6$ & 13.4--16.2 \\
Singapore & Claude Opus 5 & 2{,}344 & 58.6\% & 99.2\% & 9.3\% & 1{,}017 & 81.1\% & $0.551 \pm 0.019$ & 0.371--0.439 & $6.3 \pm 0.4$ & 10.3--13.8 \\
Taipei & Claude Opus 5 & 2{,}534 & 63.4\% & 99.3\% & 7.7\% & 915 & 82.6\% & $0.525 \pm 0.018$ & 0.362--0.425 & $6.8 \pm 0.4$ & 11.1--14.2 \\
\bottomrule
\end{tabular}

\end{table}

\begin{table}[h]
	\centering
	\caption{Pairwise combination coverage of all \dhRunCount{} runs.
		$n$ is the sampleable pair count of the data source.
		A value pair is sampleable when the compatibility rules allow both values jointly and, on DHRD, the source supports both values.
		The remaining columns give the realized share in percent.
		The \dhFamilyCount{} unmarked DHRD model columns are the Stockholm runs, with long family names shortened.
		SG and TW are Singapore and Taipei with Claude Opus~5.
	}
	\label{tab:dhrd-pair-coverage}
	\scriptsize
	\setlength{\tabcolsep}{3pt}
	
\begin{tabular}{lrrrrrrrr}
\toprule
 & \multicolumn{2}{c}{Private} & \multicolumn{6}{c}{DHRD} \\
Axis pair & $n$ & GPT-5.6 & $n$ & Opus 5 & GPT-5.6 & Gemini 3.5 & SG & TW \\
\midrule
memory function $\times$ memory demand & 7 & 100 & 7 & 100 & 100 & 100 & 100 & 100 \\
memory function $\times$ predicate & 58 & 100 & 48 & 100 & 100 & 100 & 100 & 100 \\
memory function $\times$ target & 158 & 96.8 & 140 & 96.4 & 95.7 & 91.4 & 98.6 & 98.6 \\
memory function $\times$ condition & 14 & 100 & 18 & 100 & 100 & 100 & 100 & 100 \\
memory demand $\times$ predicate & 263 & 97.3 & 228 & 97.4 & 97.8 & 85.1 & 97.4 & 97.8 \\
memory demand $\times$ target & 553 & 73.4 & 490 & 77.1 & 81.4 & 69.6 & 77.1 & 77.6 \\
memory demand $\times$ condition & 49 & 100 & 63 & 100 & 100 & 100 & 100 & 100 \\
predicate $\times$ target & 522 & 77.2 & 458 & 80.1 & 84.7 & 69.9 & 81.0 & 81.2 \\
predicate $\times$ condition & 294 & 85.7 & 333 & 85.3 & 85.0 & 71.2 & 82.6 & 84.1 \\
target $\times$ condition & 424 & 67.9 & 479 & 66.4 & 69.9 & 57.2 & 66.0 & 71.2 \\
\midrule
total & 2{,}342 & 80.5 & 2{,}264 & 81.3 & 83.8 & 72.0 & 81.1 & 82.6 \\
\bottomrule
\end{tabular}
 \end{table}

Table~\ref{tab:dhrd-syntax} reports deterministic surface measurements for every run, with the instrument of Appendix~\ref{app:syntactic-audit}.
They show an authoring-family signature that is stable across data sources.
GPT-5.6 writes the same shape of question on private and public data, with question length, parse depth, subordination, and answer length nearly unchanged.
Claude Opus~5 writes longer and structurally deeper questions than GPT-5.6 in all three cities and marks time most often.
\dhDeepestFamily{} writes both the deepest questions of all and the shortest gold answers.
Closed yes/no phrasings are absent from both GPT-5.6 exports and rare for Claude Opus~5.
They are common under \dhYesNoFamilies.

\subsection{Scope and limits of the replication} \label{app:dhrd-scope}

DHRD supports transfer and reproducibility claims, not variance claims.
The three cities are fixed replication environments, not a sample that could estimate between-cohort variance.
The replication therefore reports the cities side by side and never pools them (Appendix~\ref{app:dhrd-run}).
The authoring-family comparison is paired and controlled, but its yield differences mix gold-answer quality with judge affinity.
The judge pair is fixed across families, yet it shares model families with \dhJudgeKinCount{} of the \dhFamilyCount{} authors, which leaves \dhJudgeOtherCount{} of them (\dhJudgeOtherFamilies) outside both judges' families.
The same judges score every family, so the scores are comparable, but the judges may still prefer answers that resemble their own families' output.
Over every question that both judges scored, each judge corrects \dhJudgeOtherFamilies{} answers more often than answers from its own family (Table~\ref{tab:judge-correction}).
Both judges also correct \dhJudgeHarderKinFamily{} answers more often than \dhJudgeEasierKinFamily{} answers, which is consistent with a difference between these authors.
Averaged over the two judges, the own-family correction rate minus the other kin family's rate is \dhJudgeOwnFamilyPts{} points (95\% account-clustered bootstrap interval \dhJudgeOwnFamilyLo{} to \dhJudgeOwnFamilyHi{}).
A judge that spared its own family would push this difference below zero.
The estimate assumes that the author gap is the same for both judges.
Even under that assumption it measures only the average, so opposite preferences in the two judges would cancel.
The higher correction rate is also consistent with the low reasoning effort of the \dhJudgeOtherFamilies{} run (Appendix~\ref{app:dhrd-models}).
The \dhJudgeOtherFamilies{} comparison therefore does not separate family from reasoning budget.

\begin{table}[h]
	\centering
	\caption{Share of each authoring family's questions in which the judge corrects the gold answer, per judge, over all questions with a valid verdict from both judges.
		Both judges correct \dhJudgeOtherFamilies{} more often than \dhJudgeKinFamilies.
	}
	\label{tab:judge-correction}
	\small
	
\begin{tabular}{lrrr}
\toprule
Judge & Claude Opus 5 & GPT-5.6 & Gemini 3.5 Flash \\
\midrule
GPT-5.6 economy & 19.1\% & 15.3\% & 43.9\% \\
Claude Sonnet 5 & 9.8\% & 5.7\% & 28.6\% \\
\bottomrule
\end{tabular}

\end{table}

The residual risks are a preference both frontier judges share and opposite preferences that cancel in the average.
The kin split also cannot separate such a shared preference from differences in author quality.
It also ranks families only under this pipeline's contracts, gates, and configured reasoning efforts, not in general.
All questions are grounded in the observed train window, days 0--75.
Modifier selections, ratings, and delivery outcomes are absent from the source, so no gold answer can rest on them.
Item quantity is retained but constant: each source row is one product occurrence, so quantities carry no signal.
Dates are shifted by one constant and prices are rescaled (Appendix~\ref{app:dhrd-adapter}).
The public-system study of \S\ref{sec:publicsystems} and Appendix~\ref{app:publicsystems} gives the representation-level diagnostics of Appendix~\ref{app:differentiation} their public counterpart.
The store exports, judged results, and per-call token ledgers are released alongside the corpus.

\subsection{Public memory systems: per-axis breakdowns}
\label{app:publicsystems}

\begin{figure}[t]
	\centering
	\includegraphics[width=\linewidth]{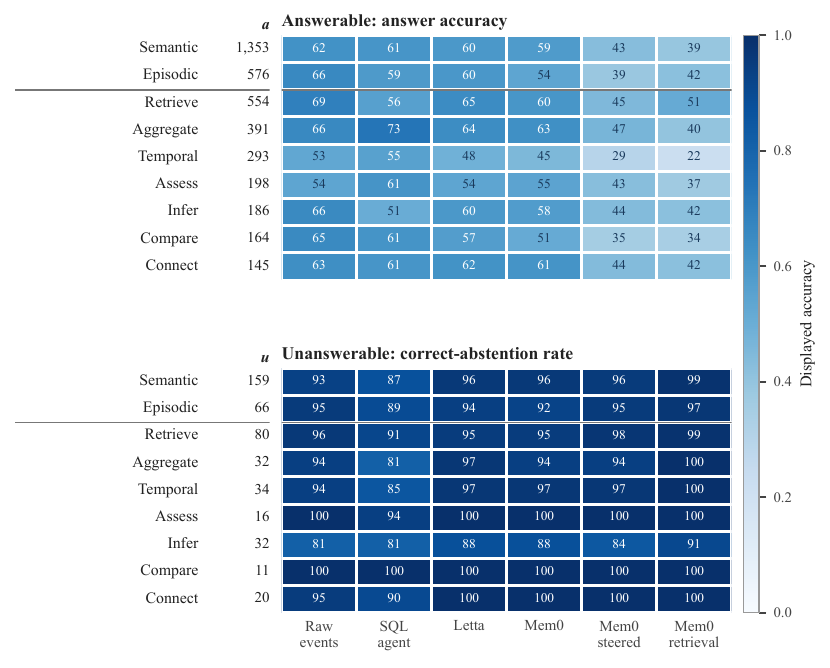}
	\caption{Class-separated performance of the six public-system configurations by realized memory function and memory demand on the DHRD Stockholm cohort.
		The top panel reports answer accuracy on answerable questions.
		The bottom panel reports the correct-abstention rate on unanswerable questions.
		The $a$ and $u$ columns give the per-category question counts.
		This is the public counterpart of Figure~\ref{fig:heatmap}.
	}
	\label{fig:ps-heatmap}
\end{figure}

\begin{figure}[p]
	\centering
	\includegraphics[width=0.98\linewidth]{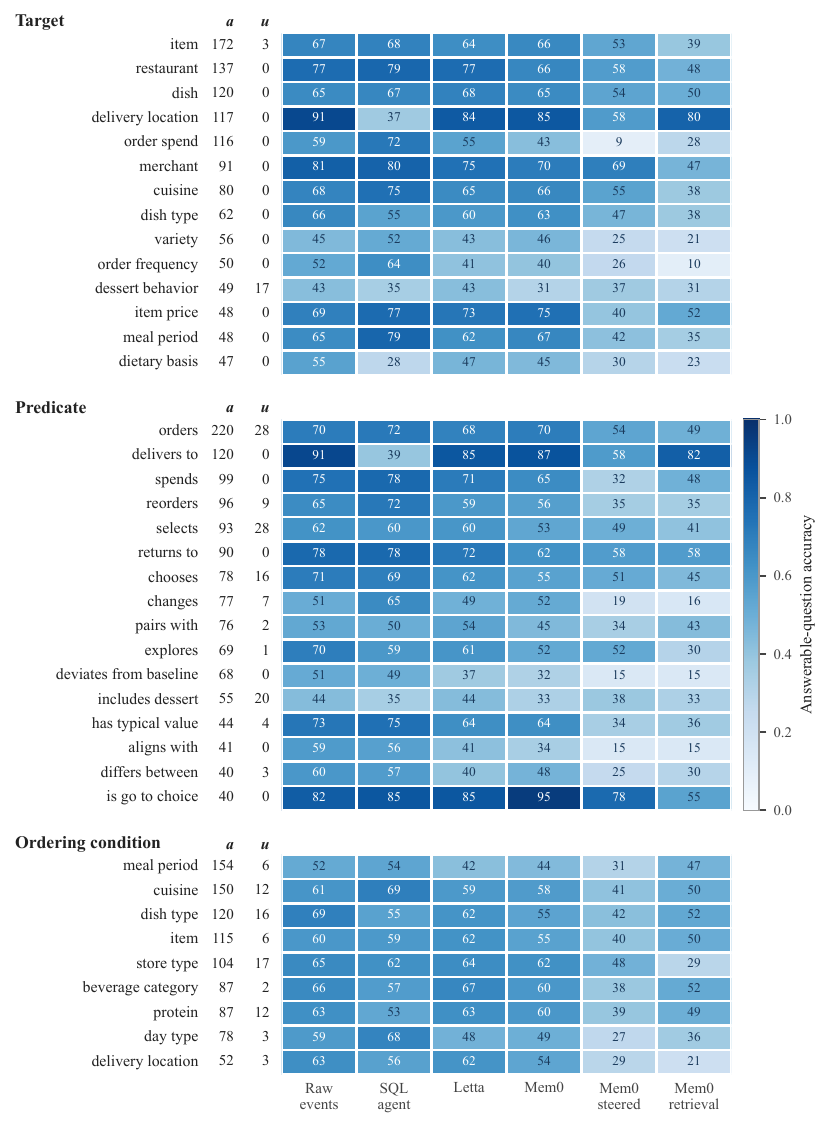}
	\caption{Answerable-question accuracy of the six public-system configurations by realized target (top, $a{\ge}40$), predicate (middle, $a{\ge}40$), and ordering condition (bottom, $a{\ge}15$).
		The adjacent $a$ and $u$ columns give the numbers of answerable and unanswerable questions.
		Inclusion thresholds use $a$ only.
		This is the public counterpart of Figure~\ref{fig:axes}.
	}
	\label{fig:ps-axes}
\end{figure}

\begin{figure}[p]
	\centering
	\includegraphics[width=0.98\linewidth]{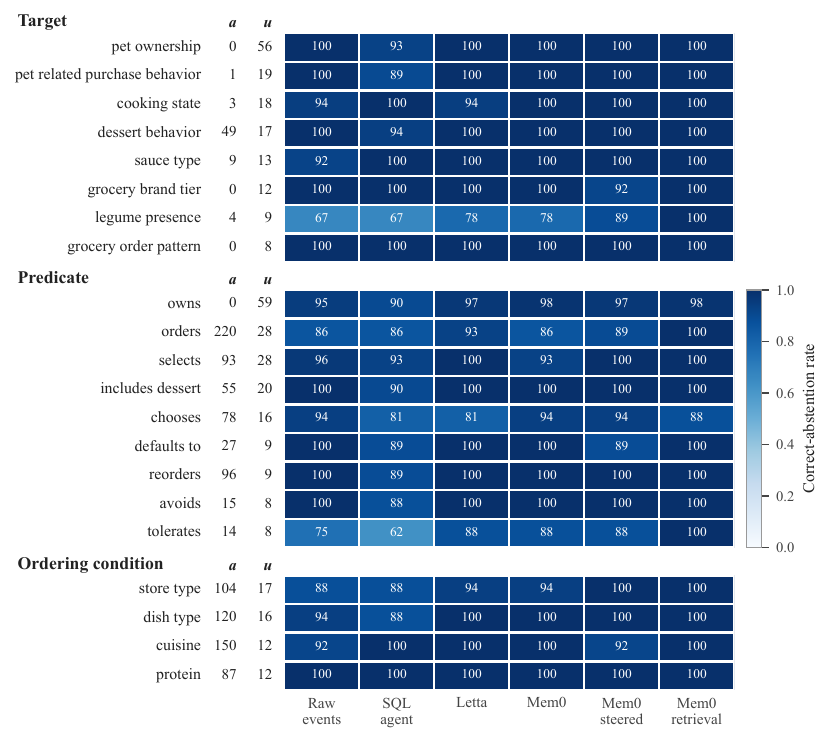}
	\caption{Correct-abstention rate of the six public-system configurations on unanswerable questions by realized target (top, $u{\ge}8$), predicate (middle, $u{\ge}8$), and ordering condition (bottom, $u{\ge}10$).
		The adjacent $a$ and $u$ columns give the numbers of answerable and unanswerable questions.
		Inclusion thresholds use $u$ only.
		This is the public counterpart of Figure~\ref{fig:axes-unanswerable}.
	}
	\label{fig:ps-axes-unanswerable}
\end{figure}

This subsection reports the full results of the public-system study (\S\ref{sec:publicsystems}).
Figure~\ref{fig:ps-heatmap} reports class-separated performance by memory function and memory demand.
Figures~\ref{fig:ps-axes} and~\ref{fig:ps-axes-unanswerable} report the fine-grained axes.
The three figures are the public counterparts of Figures~\ref{fig:heatmap}, \ref{fig:axes}, and~\ref{fig:axes-unanswerable}, rendered with the same code, scale, and inclusion thresholds.
The slices show where each representation loses accuracy.
The SQL agent is weakest on delivery-location questions.
The steered and retrieval configurations lose most on change-over-time predicates.
The SQL agent leads on spend aggregates, which it computes with a query instead of reading them from context.

\clearpage

\section{Limitations and ethics}
\label{app:limitations}

\textbf{Private data and reproducibility.}
The benchmark is generated from real customer order histories and cannot be publicly released.
We describe the framework, aggregate statistics, and methodology in this paper.
The exact empirical results depend on private customer histories and are not currently externally reproducible.
Which parts of the data, tasks, and registries can be shared is pending legal and privacy review.
Until that review concludes, the paper reports aggregate results and methodology only and reveals no customer-level details.
We accept the same criticism we direct at LocalSearchBench's missing retrieval components (Appendix~\ref{app:related}): grounded-but-private benchmarks trade external reproducibility for validity.
The mitigations here are determinism (byte-identical reports, hashed provenance, resumable runs) and full internal archival of every run and evaluation.
Any published number is therefore reproducible by the data owner.
The DHRD replication (Appendix~\ref{app:dhrd}) removes the private-data barrier for the generation-side findings.
Its released question set passes a license and privacy review before publication.
The comparison of the three proprietary systems still rests on the private cohort.
The six public configurations of \S\ref{sec:publicsystems} are compared on the DHRD run.

\textbf{Snapshot scope.}
All memory-approach numbers are component diagnostics over exported content snapshots evaluated with one shared answer model.
They measure what a fixed reader can answer from each representation, a question of information sufficiency rather than end-to-end product quality.
Production retrieval, ranking, tool use, and answer agents are not exercised, and each artifact carries an explicit no-system-score contract.
The SQL agent is the one exception: it is a query control over the raw history with a read-only tool and a fixed call budget, not a memory system (\S\ref{sec:experiments-setup}).
Readers should not cite Table~\ref{tab:complete} as a ranking of production systems.
The snapshot is also static.
Selective forgetting, continual updating, and conflict resolution across interactions are outside the measured scope.

\textbf{Judge dependence.}
Support judging, answer grading, and axis classification are LLM-based and inherit known judge biases \citep{zheng2023mtbench,koo2024biases,panickssery2024selfpreference}.
The mitigations are dual blind judges from different model families and a deterministic numeric audit.
Appendix~\ref{app:results} quantifies the residual risk.
Three same-family couplings remain unmitigated.
On the private cohort, the model family that drafts the questions and authors the gold answers (GPT-5.6) also produces every candidate answer.
The secondary support judge is an economy tier of the same family.
On the DHRD run, one family covers most stages.
Claude Opus~5 drafts the questions, and Claude Sonnet~5 is the primary support judge.
Claude Sonnet~4.5 classifies the axes and both reads and grades for every public configuration.
Each coupling may favor the family's conventions and interpretations.
Prior work finds this bias small in settings like ours.
Once answer quality is controlled, self-preference is small for strong judges \citep{spiliopoulou2025playfavorites}, shrinks with judge capability \citep{chen2025beyondsurface}, and is weak or absent on verifiably checkable tasks \citep{guey2026verifiable}.
The proposed familiarity mechanism \citep{wataoka2024selfpreference} predicts that the bias concentrates in open-ended stylistic grading, not in evidence-anchored verdicts.
Severe amplification is documented mainly where judge output feeds training \citep{li2025preferenceleakage,xu2024prideprejudice}.
Here no judge output feeds a training loop, and one of the two support judges is always outside the authoring family.
Verdicts are anchored to evidence-grounded contracts and a deterministic numeric audit, not to free-form preference.
Appendix~\ref{app:dhrd-models} varies the authoring family under the fixed judge pair.
Both judges then correct the family outside their own more often than their own.
Between the two kin families, the averaged own-family effect is \dhJudgeOwnFamilyPts{} points (95\% interval \dhJudgeOwnFamilyLo{} to \dhJudgeOwnFamilyHi{}), assuming both judges see the same author gap (Appendix~\ref{app:dhrd-scope}).

\textbf{Human review.}
All exported contracts pass the automated gates described above.
Humans reviewed the \psRevSelected{} Stockholm questions of \S\ref{sec:experiments-setup}, of which \psRevExcluded{} are unanswerable, and spot-checked the private export during curation.
The reviewed subset was selected for clarity, consistent grading, and power to separate systems, so it does not estimate how often gold answers are wrong.
The semantic-alignment rate, answerability labels, gold answers, and absolute accuracies are therefore automatically validated estimates, not human-verified ground truth.

\textbf{Domain and language.}
The taxonomy spans food and grocery commerce, realized in English.
The grammar, evidence regimes, and flywheel are domain-agnostic by construction.
The DHRD replication (Appendix~\ref{app:dhrd}) shows the generation machinery transfers to a second food-delivery platform with multilingual catalogs.
Transfer beyond food commerce remains untested until the registries cover other domains.

\textbf{Cohort.}
The cohort is 100 accounts drawn at random from those covered by the evaluated memory-system exports, with no further selection control.
History density varies widely across accounts (drafted-unanswerable fractions of 5--90\%).
Geographic or demographic representativeness is neither controlled nor claimed.
The confidence intervals account for differences among accounts in this cohort.
Because we evaluated only one cohort, we cannot measure how results vary across cohorts.
Controlling and varying cohort composition becomes relevant when absolute rates, rather than the framework, are the claim.

\textbf{Privacy.}
Accounts appear only under digest pseudonyms.
Prompts carry aliased row identifiers.
Raw identifiers never appear in questions, answers, reasoning, or judge prose, and export validators reject leaks.
In this run, 71 questions were rejected for a history alias appearing in prose.
Person-level inference is scored as an error unless explicitly evidenced, which aligns the benchmark's incentives with data minimization.
Governance follows documented-evaluation practice \citep{nist2023airmf,gebru2021datasheets}.

\end{document}